\pdfoutput=1
\documentclass{sepia}
\usepackage{booktabs}
\usepackage{fontawesome5}
\usepackage{multirow}
\usepackage{colortbl}
\usepackage{nicematrix}
\usepackage{longtable}
\usepackage{listings}
\providecommand{\doi}[1]{}
\renewcommand{\doi}[1]{\href{https://doi.org/#1}{doi:~\nolinkurl{#1}}}
\lstdefinestyle{runrecord}{
  basicstyle=\ttfamily,columns=fullflexible,keepspaces=true,
  showstringspaces=false,frame=l,framerule=1.3pt,rulecolor=\color[gray]{0.60},
  backgroundcolor=\color[gray]{0.97},framesep=5pt,xleftmargin=7pt
}
\AtBeginDocument{\setlength{\LTcapwidth}{\linewidth}}
\newcommand{\sepia}{\textsc{Sepia}}
\newcommand{\hfdataset}[1]{\href{https://huggingface.co/datasets/#1}{\raisebox{-0.15em}{\includegraphics[height=1.15em]{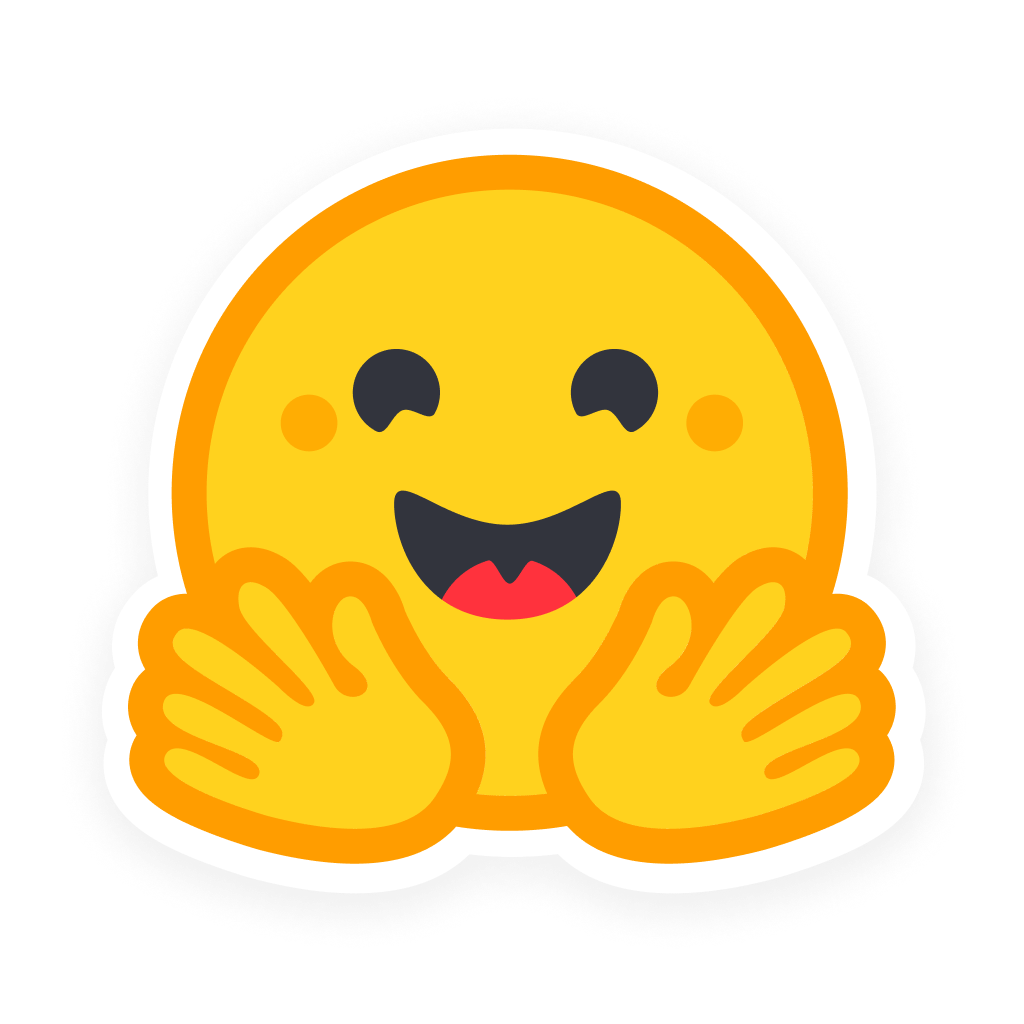}}}}
\newcommand{\splitmanifest}[1]{\href{https://github.com/wearewaiv/sepia/blob/\boardsepiacommitfull/#1}{\raisebox{-0.15em}{\includegraphics[height=1.15em]{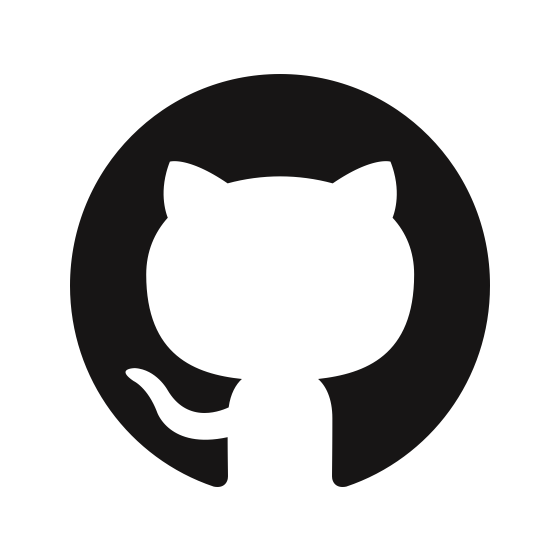}}}}
\newcommand{\projectlinks}{\par\begingroup\centering\color{black}\hypersetup{urlcolor=black}
  \href{https://wearewaiv.github.io/sepia/leaderboard/}{\raisebox{-0.35em}{\includegraphics[height=1.6em]{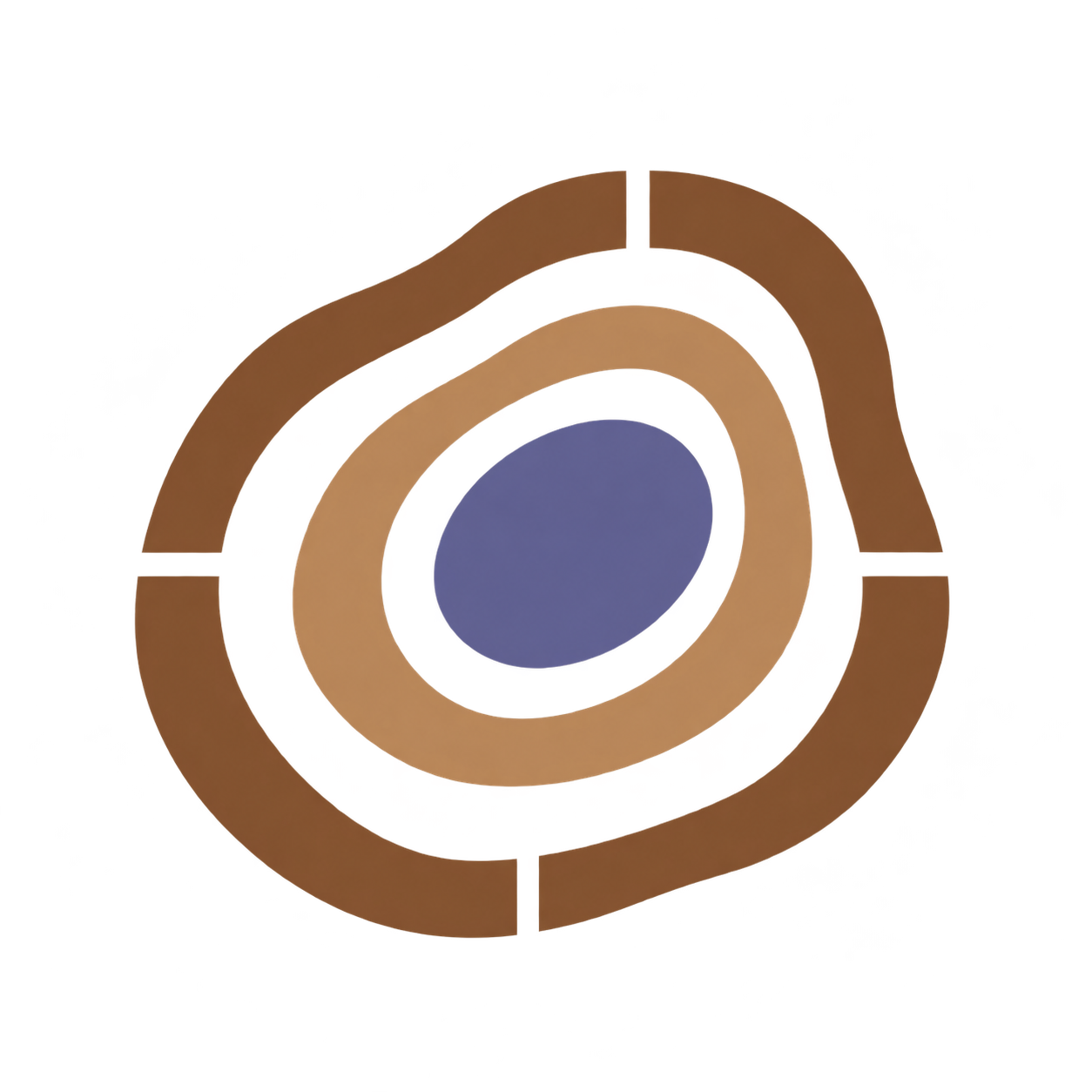}}\enspace Leaderboard}\qquad
  \href{https://github.com/wearewaiv/sepia}{\faGithub\enspace GitHub}\qquad
  \href{https://huggingface.co/collections/wearewaiv/sepia-datasets}{\raisebox{-0.15em}{\includegraphics[height=1.15em]{figures/huggingface-logo.png}}\enspace Datasets}\qquad
  \href{https://huggingface.co/datasets/SchuefflerLab/TUM-HER2-TwoScans}{\raisebox{-0.15em}{\includegraphics[height=1.15em]{figures/huggingface-logo.png}}\enspace TUM-HER2-TwoScans}\par\endgroup\vskip\aftermaketitskip
}
\newcommand{\um}{\,$\mu$m}
\newcommand{\umpx}{\,$\mu$m/px}
\usepackage{float}
\usepackage{wrapfig}
\makeatletter
\newcommand{\dstarget}[2]{\gdef\ds@current{#1}\hypertarget{ds-#1}{#2}}
\newcommand{\dslink}[2]{\raisebox{2\baselineskip}[0pt][0pt]{\hypertarget{dsrow-#1}{}}\hyperlink{ds-#1}{#2}}
\makeatother
\newsavebox{\dsarrowbox}
\newcommand{\dsarrow}{\sbox{\dsarrowbox}{\faArrowCircleUp}\raisebox{\dimexpr 0.425em-0.5\ht\dsarrowbox+0.5\dp\dsarrowbox\relax}{\usebox{\dsarrowbox}}}
\makeatletter
\newcommand{\backtotable}[1][]{\hyperlink{dsrow-\ds@current}{\dsarrow\if\relax\detokenize{#1}\relax\else\enspace #1\fi}}
\makeatother
\newcommand{\backtotablelabelled}{\backtotable[Back to Table~\ref*{tab:overview}]}
\makeatletter
\newif\ifbk@main \bk@maintrue
\newcommand{\mainanchorsoff}{\bk@mainfalse}
\newcommand{\bk@anchor}[1]{\ifbk@main\@for\bk@l:=#1\do{\bk@one{\bk@l}}\fi}
\newcommand{\bk@one}[1]{\@ifundefined{bk@n@#1}{\global\@namedef{bk@n@#1}{0}}{}\count@=\csname bk@n@#1\endcsname\relax\advance\count@\@ne
\expandafter\xdef\csname bk@n@#1\endcsname{\the\count@}\raisebox{2\baselineskip}[0pt][0pt]{\hypertarget{back-#1-\the\count@}{}}\immediate\write\@auxout{\string\bk@record{#1}{\the\count@}{\ifnum\c@subsection>\z@\thesubsection\else\thesection\fi}}}
\newcommand{\bk@record}[3]{\@ifundefined{bk@seen@#1@#3}{\global\@namedef{bk@seen@#1@#3}{}\@ifundefined{bk@list@#1}{\global\@namedef{bk@list@#1}{}\global\@namedef{bk@many@#1}{0}}{\global\@namedef{bk@many@#1}{1}}\expandafter\g@addto@macro\csname bk@list@#1\endcsname{\bk@item{#1}{#2}{#3}}}{}}
\newcommand{\bk@item}[3]{\bk@sep\hyperlink{back-#1-#2}{\S#3}\gdef\bk@sep{, }}
\newcommand{\backtomain}[1]{\hyperlink{back-#1-1}{\mbox{\dsarrow\enspace Back to main text}}\@ifundefined{bk@many@#1}{}{\ifnum\csname bk@many@#1\endcsname=\@ne
\enspace(\gdef\bk@sep{}\csname bk@list@#1\endcsname)\fi}}
\newcommand{\backtomainhead}[1]{\unskip\nobreak\hfil\penalty50\hskip1em\hbox{}\nobreak\hfill\mbox{\normalfont\normalsize\backtomain{#1}}}
\let\bk@appendixref\appendixref
\let\bk@figureref\figureref
\let\bk@tableref\tableref
\DeclareRobustCommand*{\appendixref}[1]{\bk@anchor{#1}\bk@appendixref{#1}}
\DeclareRobustCommand*{\figureref}[1]{\bk@anchor{#1}\bk@figureref{#1}}
\DeclareRobustCommand*{\tableref}[1]{\bk@anchor{#1}\bk@tableref{#1}}
\DeclareRobustCommand*{\appendixat}[2]{\bk@anchor{#1}\appendixrefname~\@ifundefined{r@#2}{\hyperlink{#2}{\ref*{#1}}}{\hyperref[#2]{\ref*{#1}}}}
\g@addto@macro\@floatboxreset{\bk@mainfalse}
\makeatother
\title[Sepia: evaluating pathology foundation models on IHC]{Sepia: A Public Framework for Evaluating Pathology Foundation Models on Immunohistochemistry}
\author{\parbox{\textwidth}{\centering
\mbox{\Name{Alexandre Filiot\jointauthortext{Contributed equally}\nametag{$^{1}$}}\,\orcid{0000-0001-7860-2245}}\quad
\mbox{\Name{Oskar Thaeter\otherjointauthor\corrauthor\nametag{$^{2,3,4}$}}\,\orcid{0009-0009-7164-136X}}\quad
\mbox{\Name{Valentin Gaury\nametag{$^{1}$}}\,\orcid{0000-0003-3605-3027}}\quad
\mbox{\Name{Jean-François Reboud\nametag{$^{1}$}}\,\orcid{0009-0008-7651-9681}}\quad
\mbox{\Name{Elin Samuelsson\nametag{$^{1}$}}\,\orcid{0009-0003-8675-6705}}\quad
\mbox{\Name{Debora Castel\nametag{$^{1}$}}\,\orcid{0009-0006-8902-048X}}\quad
\mbox{\Name{Axel Boulet\nametag{$^{1}$}}\,\orcid{0009-0007-9295-3683}}\quad
\mbox{\Name{Julia Mestl\nametag{$^{2,5}$}}\,\orcid{0009-0006-6860-7804}}\quad
\mbox{\Name{Fabian Stögbauer\nametag{$^{2}$}}\,\orcid{0000-0002-8897-5165}}\quad
\mbox{\Name{Mélanie Lubrano\nametag{$^{1}$}}\,\orcid{0000-0003-1128-8049}}\quad
\mbox{\Name{Benoît Schmauch\corrauthor\nametag{$^{1}$}}\,\orcid{0000-0002-9478-6395}}\quad
\mbox{\Name{Lionel Guillou\nametag{$^{1}$}}\,\orcid{0009-0007-6266-432X}}\quad
\mbox{\Name{Peter Schüffler\nametag{$^{2,3,4,6}$}}\,\orcid{0000-0002-1353-8921}}}\\[0.7em]
\parbox{\textwidth}{\centering\addr\footnotesize $^{1}$ Waiv\\
$^{2}$ Institute of Pathology, TUM School of Medicine and Health, Technical University of Munich\\
$^{3}$ TUM School of Computation, Information and Technology, Technical University of Munich\\
$^{4}$ Munich Center for Machine Learning\\
$^{5}$ Comparative Experimental Pathology, TUM School of Medicine and Health,\\ Technical University of Munich\\
$^{6}$ Munich Data Science Institute, Technical University of Munich}}
\begin{document}
\newcommand{\boarddraws}{2{,}000}
\newcommand{\impressdefined}{1{,}900}
\newcommand{\linkedrankrho}{0.990}
\newcommand{\linkedrankleader}{4.43}
\newcommand{\linkedranksecond}{4.97}
\newcommand{\boardrudolfrank}{4.68}
\newcommand{\boardwinningmodels}{8}
\newcommand{\boardrudolfwins}{7}
\newcommand{\boardsquallwins}{6}
\newcommand{\boardotherwinners}{6}
\newcommand{\boardotherwins}{9}
\newcommand{\mskhoptimus}{0.852}
\newcommand{\msksquall}{0.784}
\newcommand{\mskdifference}{0.068}
\newcommand{\hancockbest}{0.636}
\newcommand{\hancocklo}{0.519}
\newcommand{\hancockhi}{0.742}
\newcommand{\boardintervals}{484}
\newcommand{\boardmissingintervals}{0}
\newcommand{\boardleader}{Squall}
\newcommand{\boardmodels}{22}
\newcommand{\boardmodelsminusone}{21}
\newcommand{\boardcolumns}{22}
\newcommand{\boardcolumnsminusone}{21}
\newcommand{\boardtrainedtasks}{18}
\newcommand{\boardexternalcolumns}{4}
\newcommand{\boardtrainingresources}{17}
\newcommand{\boardcells}{484}
\newcommand{\boardleaderrank}{4.45}
\newcommand{\boardsecondname}{RudolfV-2}
\newcommand{\boardsecondrank}{4.68}
\newcommand{\boardthirdname}{UNI2-h}
\newcommand{\boardthirdrank}{6.77}
\newcommand{\boardbcdeepsourcemean}{0.364}
\newcommand{\boardbcdeepexternalmean}{0.368}
\newcommand{\boardtopcount}{8}
\newcommand{\boardsigncount}{7}
\newcommand{\boardfriedmanstat}{148.81}
\newcommand{\boardfriedmanp}{3.0\times10^{-21}}
\newcommand{\boardtilerho}{0.74}
\newcommand{\boardrobustrho}{0.72}
\newcommand{\boardrobustrhoexcl}{0.67}
\newcommand{\boardunverified}{11}
\newcommand{\boardfewunits}{6}
\newcommand{\boardsquallrecall}{0.867}
\newcommand{\boardrudolfrecall}{0.843}
\newcommand{\boardmettlerecall}{0.857}
\newcommand{\boardhzerorecall}{0.421}
\newcommand{\boardmettlebetter}{14}
\newcommand{\boardparamsrho}{0.40}
\newcommand{\boardcorpussensitivityrho}{0.52}
\newcommand{\boardcorpussensitivityn}{21}
\newcommand{\boardcorpusdocumented}{22}
\newcommand{\boardhemedian}{13.4}
\newcommand{\boardwithihcmedian}{8.6}
\newcommand{\boardhemedianrecall}{0.27}
\newcommand{\boardwithihcmedianrecall}{0.41}
\newcommand{\boardstainp}{0.023}
\newcommand{\boardwithihcn}{10}
\newcommand{\boardhen}{12}
\newcommand{\boardstainrecallp}{0.37}
\newcommand{\boardpatcheightmedian}{4.7}
\newcommand{\boardpatchothermedian}{12.1}
\newcommand{\boardpatchp}{0.108}
\newcommand{\boardpatcheightn}{3}
\newcommand{\boardihccorpusn}{9}
\newcommand{\boardihccorpusrho}{0.63}
\newcommand{\boardcorpusrecallrho}{0.21}
\newcommand{\boardwithihcrobustrho}{0.56}
\newcommand{\boardherobustrho}{0.29}
\newcommand{\boardcelltilerho}{0.61}
\newcommand{\boardcelltileheihcrho}{0.83}
\newcommand{\boardcelltissuerho}{0.58}
\newcommand{\boardcelltissueheihcrho}{0.72}
\newcommand{\boardcellsliderho}{0.10}
\newcommand{\boardcellslideheihcrho}{-0.15}
\newcommand{\boardtiletissuerho}{0.70}
\newcommand{\boardtiletissueheihcrho}{0.79}
\newcommand{\boardslidetilerho}{0.39}
\newcommand{\boardslidetileheihcrho}{0.03}
\newcommand{\boardslidetissuerho}{0.61}
\newcommand{\boardslidetissueheihcrho}{-0.02}
\newcommand{\boardcellrestrho}{0.40}
\newcommand{\boardcellrestn}{14}
\newcommand{\boardtilerestrho}{0.73}
\newcommand{\boardtilerestn}{19}
\newcommand{\boardtissuerestrho}{0.81}
\newcommand{\boardtissuerestn}{19}
\newcommand{\boardsliderestrho}{0.28}
\newcommand{\boardsliderestn}{14}
\newcommand{\boardcellrobustrho}{0.41}
\newcommand{\boardtilerobustrho}{0.52}
\newcommand{\boardtissuerobustrho}{0.75}
\newcommand{\boardsliderobustrho}{0.73}
\newcommand{\boardcellleader}{RudolfV-2}
\newcommand{\boardcellleaderrank}{1.62}
\newcommand{\boardtileleader}{Squall}
\newcommand{\boardtileleaderrank}{1.67}
\newcommand{\boardtissueleader}{RudolfV-2}
\newcommand{\boardtissueleaderrank}{2.33}
\newcommand{\boardslideleader}{Virchow2}
\newcommand{\boardslideleaderrank}{5.25}
\newcommand{\boardherrobustrho}{0.05}
\newcommand{\boardherchangerobustrho}{0.08}
\newcommand{\boardbcdeeprobustrho}{0.37}
\newcommand{\boardbcdeepchangerobustrho}{0.24}
\newcommand{\boardherrho}{0.62}
\newcommand{\boardherdrop}{0.127}
\newcommand{\boardbcdeeprho}{0.71}
\newcommand{\boardbcdeepdrop}{-0.004}
\newcommand{\resultsoverall}{\begin{table}[h!]
\floatconts{tab:overall}{\caption{Overall ranks across 22 equally weighted evaluation columns (Rank) and HER2 cross-scanner robustness ranks (Robustness: equal-weight mean of the GT450 QWK, AT2 QWK, agreement QWK and Global R@1 ranks on 200 paired TUM-HER2-TwoScans cases; Section~\ref{sec:robustness}). Models tied on mean rank are ordered by mean raw score rounded to four decimals (higher first). Bold marks the top group, comprising the leader and models for which the Holm-adjusted Wilcoxon tests detected no difference from the leader.}}{
\begin{tabular}{@{}lrrlrr@{}}
\toprule
Model $\downarrow$& Rank $\downarrow$ & Robustness $\downarrow$ & Model $\downarrow$ & Rank $\downarrow$ & Robustness $\downarrow$ \\
\midrule
\textbf{Squall} & 4.45 & 6.50 & Mettle & 12.09 & 10.75 \\
\textbf{RudolfV-2} & 4.68 & 4.50 & GPFM & 12.82 & 17.25 \\
\textbf{UNI2-h} & 6.77 & 9.75 & kaiko ViT-B/8 & 13.32 & 18.75 \\
\textbf{Virchow2} & 8.00 & 5.50 & Virchow & 13.45 & 16.25 \\
\textbf{GenBio-PathFM} & 8.55 & 3.50 & H-optimus-0 & 13.73 & 16.00 \\
\textbf{Nemo-Open} & 8.73 & 6.50 & Phikon-v2 & 14.59 & 12.75 \\
\textbf{Hibou-L} & 8.77 & 11.25 & UNI & 14.64 & 15.75 \\
\textbf{Pathryoshka-B} & 9.73 & 7.00 & CONCH v1.5 & 14.68 & 7.75 \\
H-optimus-1 & 10.73 & 13.25 & H0-mini & 15.27 & 14.75 \\
OMNI-L & 11.41 & 14.25 & Midnight-12k & 17.18 & 15.00 \\
Prov-GigaPath & 11.86 & 9.25 & StainNet-B & 17.55 & 16.75 \\
\bottomrule
\end{tabular}}
\end{table}}
\newcommand{\resultslevelcaption}{Leaders by prediction level (score: mean rank over the level's columns) and by HER2 cross-scanner robustness (score: equal-weight mean of four component ranks). Cell: instance segmentation and cell detection; tile: tile classification and regression; tissue: semantic segmentation; slide: slide classification and regression. External test sets count with their source task.}
\newcommand{\resultsleveltabular}{\begin{tabular}{@{}lrlr@{}}
\toprule
Level & Cols. & Leader & Score \\
\midrule
Cell-level & 8 & RudolfV-2 & 1.62 \\
Tile-level & 3 & Squall & 1.67 \\
Tissue-level & 3 & RudolfV-2 & 2.33 \\
Slide-level & 8 & Virchow2 & 5.25 \\
\midrule
HER2 cross-scanner robustness & 4 & GenBio-PathFM & 3.50 \\
\bottomrule
\end{tabular}}
\newcommand{\resultsfamilywinners}{\begin{table}[t]
\floatconts{tab:families}{\caption{\resultslevelcaption}}{\resultsleveltabular}
\end{table}}
\newcommand{\testunits}[1]{\csname testunits@#1\endcsname}
\expandafter\def\csname testunits@mihic\endcsname{697}
\expandafter\def\csname testunits@her2_ihc_40x\endcsname{1{,}847}
\expandafter\def\csname testunits@lysto_256\endcsname{12}
\expandafter\def\csname testunits@adel\endcsname{416}
\expandafter\def\csname testunits@impress_her2_pcr\endcsname{61}
\expandafter\def\csname testunits@hancock\endcsname{89}
\expandafter\def\csname testunits@msk_lung_pdl1\endcsname{155}
\expandafter\def\csname testunits@dlbcl_bcl2\endcsname{184}
\expandafter\def\csname testunits@cish\endcsname{19}
\expandafter\def\csname testunits@ftu_256_mpp1_hpa\endcsname{66}
\expandafter\def\csname testunits@precise_256_20X\endcsname{5}
\expandafter\def\csname testunits@lynsec_256_20X\endcsname{5}
\expandafter\def\csname testunits@deepliif_256_20X\endcsname{31}
\expandafter\def\csname testunits@endonuke\endcsname{353}
\expandafter\def\csname testunits@rumc_nuclei\endcsname{10}
\expandafter\def\csname testunits@rumc_pdl1\endcsname{21}
\expandafter\def\csname testunits@pan_tumor_tlymph\endcsname{20}
\expandafter\def\csname testunits@patherea\endcsname{24}
\expandafter\def\csname testunits@her2match\endcsname{17}
\expandafter\def\csname testunits@deepliif_bc_256_20X\endcsname{41}
\expandafter\def\csname testunits@her2_scanner_gt450\endcsname{200}
\expandafter\def\csname testunits@her2_scanner_at2\endcsname{200}
\newcommand{\resultsboard}{\begin{table}
\floatconts{tab:board0}{\caption{Mean scores [95\% test-set bootstrap intervals], tile-level tasks. Models follow overall rank. Bold marks the best observed score per dataset. \textsuperscript{S}Fewer than 20 resampling units. \textsuperscript{U}Unverified grouping.}}{
\begin{tabular*}{\linewidth}{@{\extracolsep{\fill}}lrrr@{}}
\toprule
Model & MIHIC\textsuperscript{U} & HER2-IHC-40x\textsuperscript{U} & LYSTO\textsuperscript{S} \\
\midrule
Squall & 0.857 [0.841, 0.870] & \textbf{0.984} [0.980, 0.987] & \textbf{0.852} [0.792, 0.894] \\
RudolfV-2 & \textbf{0.860} [0.843, 0.875] & 0.974 [0.969, 0.978] & 0.849 [0.796, 0.888] \\
UNI2-h & 0.855 [0.838, 0.870] & 0.982 [0.978, 0.985] & 0.838 [0.786, 0.875] \\
Virchow2 & 0.859 [0.844, 0.873] & 0.972 [0.968, 0.977] & 0.848 [0.805, 0.881] \\
GenBio-PathFM & 0.836 [0.818, 0.852] & 0.977 [0.974, 0.981] & 0.815 [0.772, 0.851] \\
Nemo-Open & 0.833 [0.815, 0.847] & 0.982 [0.978, 0.986] & 0.818 [0.763, 0.859] \\
Hibou-L & 0.845 [0.828, 0.861] & 0.979 [0.975, 0.983] & 0.803 [0.734, 0.852] \\
Pathryoshka-B & 0.845 [0.829, 0.859] & 0.975 [0.971, 0.979] & 0.831 [0.780, 0.869] \\
H-optimus-1 & 0.846 [0.828, 0.862] & 0.981 [0.978, 0.984] & 0.812 [0.749, 0.858] \\
OMNI-L & 0.844 [0.826, 0.859] & 0.977 [0.972, 0.981] & 0.837 [0.785, 0.880] \\
Prov-GigaPath & 0.838 [0.820, 0.854] & 0.976 [0.972, 0.980] & 0.807 [0.750, 0.844] \\
Mettle & 0.840 [0.821, 0.856] & 0.974 [0.969, 0.978] & 0.808 [0.750, 0.849] \\
GPFM & 0.842 [0.825, 0.858] & 0.974 [0.969, 0.978] & 0.834 [0.776, 0.874] \\
kaiko ViT-B/8 & 0.824 [0.806, 0.840] & 0.976 [0.972, 0.980] & 0.802 [0.744, 0.845] \\
Virchow & 0.845 [0.827, 0.862] & 0.967 [0.962, 0.972] & 0.830 [0.772, 0.874] \\
H-optimus-0 & 0.841 [0.822, 0.858] & 0.969 [0.964, 0.974] & 0.827 [0.771, 0.869] \\
Phikon-v2 & 0.831 [0.813, 0.847] & 0.977 [0.973, 0.981] & 0.819 [0.757, 0.860] \\
UNI & 0.833 [0.815, 0.849] & 0.975 [0.971, 0.979] & 0.807 [0.744, 0.856] \\
CONCH v1.5 & 0.788 [0.767, 0.805] & 0.970 [0.965, 0.974] & 0.776 [0.725, 0.815] \\
H0-mini & 0.834 [0.815, 0.850] & 0.976 [0.971, 0.980] & 0.816 [0.765, 0.854] \\
Midnight-12k & 0.818 [0.796, 0.836] & 0.981 [0.977, 0.985] & 0.816 [0.759, 0.862] \\
StainNet-B & 0.823 [0.805, 0.839] & 0.979 [0.975, 0.982] & 0.791 [0.711, 0.842] \\
\bottomrule
\end{tabular*}}
\end{table}
\begin{table}
\floatconts{tab:board1}{\caption{Mean scores [95\% test-set bootstrap intervals], slide-level tasks, panel 1 of 3. Models follow overall rank. Bold marks the best observed score per dataset. External test sets are marked (ext). \textsuperscript{S}Fewer than 20 resampling units. \textsuperscript{U}Unverified grouping.}}{
\begin{tabular*}{\linewidth}{@{\extracolsep{\fill}}lrrr@{}}
\toprule
Model & ADEL\textsuperscript{U} & HER2match (ext)\textsuperscript{S,U} & \shortstack{TUM-HER2-\\TwoScans\\GT450 (ext)} \\
\midrule
Squall & 0.900 [0.865, 0.925] & 0.850 [0.606, 0.961] & 0.738 [0.681, 0.788] \\
RudolfV-2 & 0.894 [0.861, 0.921] & \textbf{0.859} [0.598, 0.977] & 0.743 [0.684, 0.795] \\
UNI2-h & 0.899 [0.865, 0.923] & 0.767 [0.446, 0.939] & 0.728 [0.674, 0.781] \\
Virchow2 & 0.894 [0.861, 0.919] & 0.849 [0.578, 0.973] & \textbf{0.805} [0.753, 0.848] \\
GenBio-PathFM & 0.887 [0.853, 0.914] & 0.823 [0.548, 0.948] & 0.770 [0.718, 0.814] \\
Nemo-Open & 0.890 [0.853, 0.917] & 0.846 [0.585, 0.967] & 0.754 [0.697, 0.803] \\
Hibou-L & \textbf{0.905} [0.869, 0.931] & 0.772 [0.490, 0.914] & 0.748 [0.693, 0.795] \\
Pathryoshka-B & 0.891 [0.858, 0.915] & 0.841 [0.583, 0.958] & 0.765 [0.709, 0.812] \\
H-optimus-1 & 0.878 [0.842, 0.905] & 0.709 [0.352, 0.916] & 0.547 [0.468, 0.625] \\
OMNI-L & 0.880 [0.842, 0.908] & 0.647 [0.297, 0.882] & 0.631 [0.567, 0.691] \\
Prov-GigaPath & 0.891 [0.856, 0.916] & 0.826 [0.564, 0.957] & 0.702 [0.641, 0.756] \\
Mettle & 0.854 [0.815, 0.883] & 0.699 [0.398, 0.872] & 0.540 [0.479, 0.600] \\
GPFM & 0.893 [0.859, 0.920] & 0.715 [0.324, 0.941] & 0.606 [0.532, 0.675] \\
kaiko ViT-B/8 & 0.875 [0.838, 0.904] & 0.792 [0.505, 0.942] & 0.544 [0.487, 0.599] \\
Virchow & 0.873 [0.837, 0.900] & 0.735 [0.429, 0.923] & 0.592 [0.526, 0.654] \\
H-optimus-0 & 0.879 [0.843, 0.907] & 0.712 [0.357, 0.921] & 0.301 [0.211, 0.389] \\
Phikon-v2 & 0.888 [0.853, 0.914] & 0.738 [0.361, 0.949] & 0.737 [0.675, 0.789] \\
UNI & 0.882 [0.845, 0.910] & 0.734 [0.330, 0.966] & 0.597 [0.531, 0.660] \\
CONCH v1.5 & 0.897 [0.863, 0.922] & 0.815 [0.559, 0.955] & 0.770 [0.713, 0.815] \\
H0-mini & 0.879 [0.845, 0.904] & 0.526 [0.223, 0.799] & 0.252 [0.155, 0.350] \\
Midnight-12k & 0.880 [0.845, 0.907] & 0.632 [0.274, 0.849] & 0.704 [0.642, 0.757] \\
StainNet-B & 0.880 [0.843, 0.908] & 0.803 [0.543, 0.930] & 0.513 [0.457, 0.569] \\
\bottomrule
\end{tabular*}}
\end{table}
\begin{table}
\floatconts{tab:board2}{\caption{Mean scores [95\% test-set bootstrap intervals], slide-level tasks, panel 2 of 3. Models follow overall rank. Bold marks the best observed score per dataset. External test sets are marked (ext).}}{
\begin{tabular*}{\linewidth}{@{\extracolsep{\fill}}lrrr@{}}
\toprule
Model & \shortstack{TUM-HER2-\\TwoScans\\AT2 (ext)} & IMPRESS-pCR & HANCOCK \\
\midrule
Squall & 0.698 [0.639, 0.754] & 0.719 [0.611, 0.806] & \textbf{0.636} [0.519, 0.742] \\
RudolfV-2 & 0.739 [0.678, 0.794] & 0.746 [0.628, 0.849] & 0.625 [0.497, 0.739] \\
UNI2-h & \textbf{0.780} [0.730, 0.822] & 0.703 [0.595, 0.799] & 0.583 [0.465, 0.692] \\
Virchow2 & 0.769 [0.713, 0.815] & 0.668 [0.561, 0.755] & 0.589 [0.479, 0.694] \\
GenBio-PathFM & 0.752 [0.699, 0.797] & 0.603 [0.496, 0.701] & 0.623 [0.503, 0.731] \\
Nemo-Open & 0.756 [0.698, 0.808] & 0.669 [0.565, 0.762] & 0.566 [0.453, 0.672] \\
Hibou-L & 0.724 [0.668, 0.773] & 0.629 [0.524, 0.723] & 0.589 [0.492, 0.686] \\
Pathryoshka-B & 0.746 [0.690, 0.794] & 0.586 [0.516, 0.652] & 0.622 [0.511, 0.716] \\
H-optimus-1 & 0.542 [0.465, 0.617] & 0.601 [0.527, 0.668] & 0.607 [0.527, 0.687] \\
OMNI-L & 0.482 [0.407, 0.554] & 0.708 [0.597, 0.806] & 0.555 [0.453, 0.649] \\
Prov-GigaPath & 0.676 [0.613, 0.733] & 0.626 [0.543, 0.706] & 0.587 [0.500, 0.672] \\
Mettle & 0.535 [0.475, 0.596] & 0.597 [0.504, 0.686] & 0.598 [0.479, 0.709] \\
GPFM & 0.502 [0.417, 0.584] & 0.741 [0.626, 0.836] & 0.527 [0.441, 0.609] \\
kaiko ViT-B/8 & 0.605 [0.551, 0.656] & 0.648 [0.561, 0.720] & 0.494 [0.400, 0.583] \\
Virchow & 0.611 [0.548, 0.672] & 0.702 [0.601, 0.783] & 0.522 [0.419, 0.615] \\
H-optimus-0 & 0.250 [0.166, 0.333] & 0.605 [0.517, 0.688] & 0.552 [0.443, 0.648] \\
Phikon-v2 & 0.691 [0.630, 0.745] & \textbf{0.814} [0.701, 0.906] & 0.565 [0.456, 0.667] \\
UNI & 0.529 [0.455, 0.603] & 0.717 [0.611, 0.808] & 0.575 [0.459, 0.678] \\
CONCH v1.5 & 0.743 [0.687, 0.791] & 0.675 [0.575, 0.762] & 0.596 [0.485, 0.706] \\
H0-mini & 0.232 [0.138, 0.329] & 0.616 [0.538, 0.687] & 0.582 [0.499, 0.661] \\
Midnight-12k & 0.597 [0.536, 0.653] & 0.637 [0.510, 0.749] & 0.537 [0.421, 0.649] \\
StainNet-B & 0.606 [0.548, 0.657] & 0.664 [0.577, 0.746] & 0.517 [0.414, 0.614] \\
\bottomrule
\end{tabular*}}
\end{table}
\begin{table}
\floatconts{tab:board3}{\caption{Mean scores [95\% test-set bootstrap intervals], slide-level tasks, panel 3 of 3. Models follow overall rank. Bold marks the best observed score per dataset.}}{
\begin{tabular*}{\linewidth}{@{\extracolsep{\fill}}lrr@{}}
\toprule
Model & MSK-Lung-PDL1 & DLBCL-BCL2 \\
\midrule
Squall & 0.784 [0.708, 0.823] & 0.791 [0.701, 0.848] \\
RudolfV-2 & 0.767 [0.686, 0.806] & 0.795 [0.707, 0.852] \\
UNI2-h & 0.773 [0.702, 0.809] & 0.802 [0.717, 0.854] \\
Virchow2 & 0.811 [0.747, 0.837] & 0.827 [0.749, 0.872] \\
GenBio-PathFM & 0.822 [0.762, 0.847] & 0.817 [0.736, 0.865] \\
Nemo-Open & 0.774 [0.701, 0.808] & 0.805 [0.715, 0.856] \\
Hibou-L & 0.777 [0.710, 0.806] & \textbf{0.842} [0.771, 0.881] \\
Pathryoshka-B & 0.825 [0.763, 0.847] & 0.820 [0.747, 0.859] \\
H-optimus-1 & \textbf{0.852} [0.793, 0.875] & 0.808 [0.721, 0.864] \\
OMNI-L & 0.301 [0.218, 0.365] & 0.809 [0.721, 0.863] \\
Prov-GigaPath & 0.816 [0.749, 0.842] & 0.814 [0.731, 0.864] \\
Mettle & 0.815 [0.745, 0.842] & 0.789 [0.704, 0.839] \\
GPFM & 0.776 [0.689, 0.814] & 0.821 [0.732, 0.875] \\
kaiko ViT-B/8 & 0.774 [0.696, 0.810] & 0.817 [0.737, 0.864] \\
Virchow & 0.832 [0.762, 0.862] & 0.822 [0.730, 0.879] \\
H-optimus-0 & 0.809 [0.748, 0.836] & 0.820 [0.735, 0.871] \\
Phikon-v2 & 0.791 [0.714, 0.828] & 0.804 [0.719, 0.858] \\
UNI & 0.817 [0.756, 0.839] & 0.822 [0.742, 0.872] \\
CONCH v1.5 & 0.798 [0.724, 0.826] & 0.818 [0.746, 0.858] \\
H0-mini & 0.773 [0.703, 0.810] & 0.815 [0.727, 0.870] \\
Midnight-12k & 0.754 [0.670, 0.797] & 0.801 [0.721, 0.853] \\
StainNet-B & 0.812 [0.746, 0.838] & 0.821 [0.738, 0.869] \\
\bottomrule
\end{tabular*}}
\end{table}
\begin{table}
\floatconts{tab:board4}{\caption{Mean scores [95\% test-set bootstrap intervals], semantic segmentation. Models follow overall rank. Bold marks the best observed score per dataset. \textsuperscript{S}Fewer than 20 resampling units. \textsuperscript{U}Unverified grouping.}}{
\begin{tabular*}{\linewidth}{@{\extracolsep{\fill}}lrrr@{}}
\toprule
Model & CISH\textsuperscript{S} & FTU-HPA\textsuperscript{U} & PRECISE\textsuperscript{S} \\
\midrule
Squall & 0.954 [0.939, 0.963] & 0.862 [0.840, 0.880] & 0.892 [0.742, 0.928] \\
RudolfV-2 & 0.953 [0.938, 0.963] & 0.867 [0.847, 0.884] & \textbf{0.896} [0.775, 0.931] \\
UNI2-h & 0.951 [0.936, 0.961] & 0.868 [0.847, 0.884] & 0.896 [0.768, 0.930] \\
Virchow2 & 0.949 [0.932, 0.961] & \textbf{0.868} [0.849, 0.885] & 0.893 [0.744, 0.930] \\
GenBio-PathFM & 0.952 [0.937, 0.962] & 0.858 [0.835, 0.876] & 0.893 [0.752, 0.928] \\
Nemo-Open & 0.950 [0.935, 0.961] & 0.858 [0.834, 0.876] & 0.888 [0.719, 0.925] \\
Hibou-L & 0.953 [0.938, 0.962] & 0.861 [0.837, 0.879] & 0.888 [0.725, 0.925] \\
Pathryoshka-B & 0.952 [0.937, 0.962] & 0.867 [0.847, 0.883] & 0.889 [0.720, 0.929] \\
H-optimus-1 & 0.953 [0.938, 0.962] & 0.851 [0.828, 0.869] & 0.893 [0.755, 0.927] \\
OMNI-L & 0.951 [0.936, 0.962] & 0.859 [0.838, 0.876] & 0.888 [0.721, 0.924] \\
Prov-GigaPath & \textbf{0.954} [0.939, 0.963] & 0.851 [0.828, 0.869] & 0.890 [0.735, 0.925] \\
Mettle & 0.951 [0.935, 0.962] & 0.860 [0.836, 0.877] & 0.892 [0.744, 0.929] \\
GPFM & 0.947 [0.928, 0.960] & 0.841 [0.810, 0.865] & 0.889 [0.713, 0.927] \\
kaiko ViT-B/8 & 0.945 [0.928, 0.957] & 0.843 [0.819, 0.861] & 0.874 [0.664, 0.919] \\
Virchow & 0.949 [0.933, 0.960] & 0.847 [0.824, 0.866] & 0.889 [0.715, 0.928] \\
H-optimus-0 & 0.949 [0.932, 0.960] & 0.852 [0.829, 0.871] & 0.887 [0.722, 0.925] \\
Phikon-v2 & 0.947 [0.930, 0.958] & 0.814 [0.774, 0.845] & 0.885 [0.697, 0.925] \\
UNI & 0.952 [0.936, 0.962] & 0.845 [0.816, 0.868] & 0.890 [0.735, 0.924] \\
CONCH v1.5 & 0.949 [0.935, 0.959] & 0.848 [0.828, 0.864] & 0.885 [0.705, 0.926] \\
H0-mini & 0.951 [0.935, 0.961] & 0.837 [0.809, 0.859] & 0.882 [0.707, 0.922] \\
Midnight-12k & 0.944 [0.927, 0.956] & 0.832 [0.808, 0.852] & 0.880 [0.679, 0.922] \\
StainNet-B & 0.943 [0.926, 0.955] & 0.836 [0.815, 0.853] & 0.878 [0.680, 0.919] \\
\bottomrule
\end{tabular*}}
\end{table}
\begin{table}
\floatconts{tab:board5}{\caption{Mean scores [95\% test-set bootstrap intervals], instance segmentation. Models follow overall rank. Bold marks the best observed score per dataset. External test sets are marked (ext). \textsuperscript{S}Fewer than 20 resampling units. \textsuperscript{U}Unverified grouping.}}{
\begin{tabular*}{\linewidth}{@{\extracolsep{\fill}}lrrr@{}}
\toprule
Model & LyNSeC\textsuperscript{S,U} & DeepLIIF\textsuperscript{U} & BC-DeepLIIF (ext)\textsuperscript{U} \\
\midrule
Squall & 0.715 [0.700, 0.733] & 0.377 [0.350, 0.405] & 0.381 [0.356, 0.404] \\
RudolfV-2 & \textbf{0.720} [0.704, 0.740] & \textbf{0.386} [0.360, 0.414] & 0.403 [0.377, 0.427] \\
UNI2-h & 0.665 [0.645, 0.690] & 0.373 [0.347, 0.399] & \textbf{0.421} [0.395, 0.445] \\
Virchow2 & 0.655 [0.634, 0.681] & 0.363 [0.338, 0.389] & 0.351 [0.325, 0.375] \\
GenBio-PathFM & 0.653 [0.634, 0.675] & 0.368 [0.343, 0.395] & 0.408 [0.379, 0.435] \\
Nemo-Open & 0.663 [0.642, 0.689] & 0.377 [0.351, 0.404] & 0.401 [0.373, 0.427] \\
Hibou-L & 0.658 [0.636, 0.684] & 0.360 [0.335, 0.387] & 0.385 [0.357, 0.409] \\
Pathryoshka-B & 0.643 [0.619, 0.671] & 0.373 [0.348, 0.398] & 0.370 [0.338, 0.398] \\
H-optimus-1 & 0.662 [0.643, 0.685] & 0.369 [0.343, 0.396] & 0.366 [0.338, 0.392] \\
OMNI-L & 0.657 [0.636, 0.682] & 0.383 [0.357, 0.410] & 0.399 [0.371, 0.426] \\
Prov-GigaPath & 0.639 [0.620, 0.663] & 0.364 [0.339, 0.392] & 0.350 [0.323, 0.376] \\
Mettle & 0.663 [0.642, 0.687] & 0.367 [0.341, 0.394] & 0.402 [0.374, 0.427] \\
GPFM & 0.656 [0.633, 0.682] & 0.358 [0.333, 0.383] & 0.372 [0.344, 0.398] \\
kaiko ViT-B/8 & 0.688 [0.666, 0.714] & 0.360 [0.335, 0.385] & 0.371 [0.343, 0.397] \\
Virchow & 0.652 [0.630, 0.677] & 0.361 [0.336, 0.387] & 0.347 [0.318, 0.373] \\
H-optimus-0 & 0.662 [0.641, 0.687] & 0.370 [0.344, 0.398] & 0.370 [0.342, 0.396] \\
Phikon-v2 & 0.639 [0.616, 0.666] & 0.360 [0.335, 0.385] & 0.353 [0.324, 0.381] \\
UNI & 0.636 [0.614, 0.663] & 0.355 [0.331, 0.380] & 0.340 [0.313, 0.364] \\
CONCH v1.5 & 0.622 [0.599, 0.650] & 0.348 [0.324, 0.373] & 0.316 [0.287, 0.343] \\
H0-mini & 0.652 [0.631, 0.677] & 0.367 [0.342, 0.393] & 0.351 [0.319, 0.380] \\
Midnight-12k & 0.639 [0.617, 0.665] & 0.343 [0.318, 0.368] & 0.326 [0.296, 0.355] \\
StainNet-B & 0.615 [0.591, 0.645] & 0.337 [0.314, 0.362] & 0.322 [0.299, 0.343] \\
\bottomrule
\end{tabular*}}
\end{table}
\begin{table}
\floatconts{tab:board6}{\caption{Mean scores [95\% test-set bootstrap intervals], cell detection, panel 1 of 2. Models follow overall rank. Bold marks the best observed score per dataset. \textsuperscript{S}Fewer than 20 resampling units. \textsuperscript{U}Unverified grouping.}}{
\begin{tabular*}{\linewidth}{@{\extracolsep{\fill}}lrrr@{}}
\toprule
Model & EndoNuke\textsuperscript{U} & RUMC-Nuclei\textsuperscript{S} & RUMC-PDL1 \\
\midrule
Squall & 0.862 [0.854, 0.869] & \textbf{0.634} [0.396, 0.844] & 0.726 [0.678, 0.764] \\
RudolfV-2 & \textbf{0.864} [0.855, 0.872] & 0.624 [0.395, 0.830] & \textbf{0.731} [0.694, 0.760] \\
UNI2-h & 0.799 [0.790, 0.808] & 0.616 [0.388, 0.816] & 0.714 [0.678, 0.743] \\
Virchow2 & 0.804 [0.795, 0.812] & 0.600 [0.380, 0.801] & 0.690 [0.651, 0.723] \\
GenBio-PathFM & 0.805 [0.796, 0.813] & 0.592 [0.374, 0.787] & 0.704 [0.677, 0.725] \\
Nemo-Open & 0.799 [0.790, 0.807] & 0.614 [0.387, 0.816] & 0.710 [0.676, 0.738] \\
Hibou-L & 0.802 [0.793, 0.810] & 0.602 [0.382, 0.802] & 0.708 [0.675, 0.735] \\
Pathryoshka-B & 0.784 [0.775, 0.793] & 0.577 [0.365, 0.770] & 0.698 [0.659, 0.728] \\
H-optimus-1 & 0.804 [0.795, 0.813] & 0.606 [0.381, 0.802] & 0.712 [0.674, 0.739] \\
OMNI-L & 0.815 [0.806, 0.823] & 0.591 [0.377, 0.786] & 0.701 [0.668, 0.729] \\
Prov-GigaPath & 0.794 [0.784, 0.802] & 0.595 [0.371, 0.792] & 0.708 [0.668, 0.739] \\
Mettle & 0.810 [0.801, 0.818] & 0.607 [0.384, 0.802] & 0.703 [0.673, 0.726] \\
GPFM & 0.805 [0.797, 0.814] & 0.582 [0.371, 0.777] & 0.690 [0.647, 0.726] \\
kaiko ViT-B/8 & 0.828 [0.818, 0.837] & 0.624 [0.391, 0.829] & 0.687 [0.655, 0.713] \\
Virchow & 0.801 [0.792, 0.810] & 0.588 [0.372, 0.783] & 0.679 [0.638, 0.711] \\
H-optimus-0 & 0.804 [0.794, 0.813] & 0.609 [0.387, 0.807] & 0.692 [0.655, 0.723] \\
Phikon-v2 & 0.789 [0.780, 0.798] & 0.585 [0.371, 0.784] & 0.675 [0.635, 0.709] \\
UNI & 0.789 [0.780, 0.798] & 0.550 [0.347, 0.746] & 0.686 [0.657, 0.712] \\
CONCH v1.5 & 0.771 [0.762, 0.780] & 0.569 [0.363, 0.765] & 0.689 [0.654, 0.718] \\
H0-mini & 0.788 [0.779, 0.797] & 0.578 [0.365, 0.774] & 0.700 [0.668, 0.725] \\
Midnight-12k & 0.758 [0.747, 0.767] & 0.571 [0.361, 0.767] & 0.668 [0.636, 0.694] \\
StainNet-B & 0.774 [0.764, 0.784] & 0.567 [0.358, 0.757] & 0.657 [0.616, 0.691] \\
\bottomrule
\end{tabular*}}
\end{table}
\begin{table}
\floatconts{tab:board7}{\caption{Mean scores [95\% test-set bootstrap intervals], cell detection, panel 2 of 2. Models follow overall rank. Bold marks the best observed score per dataset. \textsuperscript{U}Unverified grouping.}}{
\begin{tabular*}{\linewidth}{@{\extracolsep{\fill}}lrr@{}}
\toprule
Model & Pan-Tumor\textsuperscript{U} & Patherea\textsuperscript{U} \\
\midrule
Squall & \textbf{0.750} [0.736, 0.764] & \textbf{0.766} [0.727, 0.795] \\
RudolfV-2 & 0.741 [0.728, 0.755] & 0.751 [0.708, 0.782] \\
UNI2-h & 0.734 [0.722, 0.747] & 0.731 [0.691, 0.757] \\
Virchow2 & 0.726 [0.713, 0.740] & 0.737 [0.703, 0.758] \\
GenBio-PathFM & 0.729 [0.717, 0.741] & 0.729 [0.688, 0.756] \\
Nemo-Open & 0.736 [0.725, 0.749] & 0.738 [0.702, 0.762] \\
Hibou-L & 0.731 [0.719, 0.743] & 0.727 [0.688, 0.753] \\
Pathryoshka-B & 0.729 [0.715, 0.742] & 0.725 [0.685, 0.752] \\
H-optimus-1 & 0.724 [0.710, 0.739] & 0.726 [0.685, 0.755] \\
OMNI-L & 0.722 [0.709, 0.735] & 0.734 [0.697, 0.758] \\
Prov-GigaPath & 0.711 [0.697, 0.725] & 0.723 [0.689, 0.750] \\
Mettle & 0.727 [0.712, 0.741] & 0.727 [0.691, 0.752] \\
GPFM & 0.724 [0.709, 0.737] & 0.727 [0.690, 0.751] \\
kaiko ViT-B/8 & 0.736 [0.721, 0.749] & 0.743 [0.706, 0.773] \\
Virchow & 0.726 [0.712, 0.740] & 0.726 [0.688, 0.754] \\
H-optimus-0 & 0.710 [0.695, 0.725] & 0.726 [0.686, 0.754] \\
Phikon-v2 & 0.716 [0.703, 0.729] & 0.713 [0.675, 0.741] \\
UNI & 0.714 [0.702, 0.727] & 0.711 [0.672, 0.737] \\
CONCH v1.5 & 0.715 [0.699, 0.730] & 0.718 [0.680, 0.743] \\
H0-mini & 0.726 [0.713, 0.740] & 0.737 [0.700, 0.760] \\
Midnight-12k & 0.705 [0.689, 0.720] & 0.739 [0.698, 0.765] \\
StainNet-B & 0.693 [0.670, 0.712] & 0.692 [0.657, 0.714] \\
\bottomrule
\end{tabular*}}
\end{table}
}
\newcommand{\boardslidexcellrho}{0.24}
\newcommand{\boardslidextilerho}{0.53}
\newcommand{\boardslidextissuerho}{0.61}
\newcommand{\boardslidexrestrho}{0.39}
\newcommand{\boardslidexmeanrho}{0.65}
\newcommand{\boardmskrudolfrank}{20th}
\newcommand{\boardmskleader}{H-optimus-1}
\newcommand{\boardpatchcelleight}{2.5}
\newcommand{\boardpatchcellother}{12.8}
\newcommand{\boardpatchcellp}{=0.013}
\newcommand{\boardpatchtileeight}{6.3}
\newcommand{\boardpatchtileother}{12.3}
\newcommand{\boardpatchtilep}{=0.39}
\newcommand{\boardpatchtissueeight}{4.3}
\newcommand{\boardpatchtissueother}{11.0}
\newcommand{\boardpatchtissuep}{=0.29}
\newcommand{\boardpatchslideeight}{8.0}
\newcommand{\boardpatchslideother}{11.0}
\newcommand{\boardpatchslidep}{=0.50}
\newcommand{\boardpatchsweeps}{LyNSeC, EndoNuke, RUMC-Nuclei and Patherea}
\newcommand{\boardpatchsweepcount}{4}
\newcommand{\boardmultiscanners}{PRECISE, RUMC-Nuclei and RUMC-PDL1}
\newcommand{\boardmultiscannerrho}{0.62}
\newcommand{\boardmultiscannermax}{0.63}
\newcommand{\boardmultiscannermaxname}{PRECISE}
\newcommand{\boardotherscannerrho}{0.71}
\newcommand{\boardotherscannermedianrho}{0.42}
\newcommand{\boardleadingheihc}{7}
\newcommand{\boardnemoposition}{6th}
\newcommand{\boardnemorecall}{0.40}
\newcommand{\boardunitworecall}{0.41}
\newcommand{\boardunitwoposition}{3rd}
\newcommand{\boardkaikobeightoverall}{14th}
\newcommand{\boardkaikobeightcell}{5th}
\newcommand{\boardsepiacommit}{e55ce59d}
\newcommand{\boardsepiacommitfull}{e55ce59db55403289630d6d84881303feb6f0d9d}
\newcommand{\boardcorpusallrho}{0.38}
\newcommand{\boardparamsallrho}{0.44}
\newcommand{\boardzerorecallcount}{0}
\newcommand{\boardherscoresource}{0.886}
\newcommand{\boardherscoreexternal}{0.759}
\newcommand{\boardherunits}{17}
\newcommand{\boarddlbclrestrho}{-0.27}
\newcommand{\boardstainnetslides}{20k}
\newcommand{\boardsquallcorpus}{29k}
\newcommand{\boardrudolfslides}{300k}
\newcommand{\boardtopgroupothers}{RudolfV-2, UNI2-h, Virchow2, GenBio-PathFM, Nemo-Open, Hibou-L and Pathryoshka-B}
\newcommand{\boardtopgroupotherscount}{7}
\newcommand{\boarddlbclrange}{0.053}
\newcommand{\boardcorpusallp}{=0.08}
\newcommand{\boardparamsallp}{=0.039}
\newcommand{\boardcorpussensitivityp}{=0.017}
\newcommand{\boardcomputep}{=0.006}
\newcommand{\boardcomputexpatchp}{=0.07}
\newcommand{\boardcelltilep}{=0.003}
\newcommand{\boardtiletissuep}{<0.001}
\newcommand{\boardslidetilep}{=0.08}
\newcommand{\boardcellslidep}{=0.65}
\newcommand{\boardsliderestp}{=0.20}
\newcommand{\boarddlbclrestp}{=0.23}
\newcommand{\boardslidexcellp}{=0.27}
\newcommand{\boardslidexrestp}{=0.07}
\newcommand{\boardrobustp}{<0.001}
\newcommand{\boardrobustexclp}{<0.001}
\newcommand{\boardagreementmainp}{=0.009}
\newcommand{\boardrecallmainp}{=0.09}
\newcommand{\boardscannerviewsp}{<0.001}
\newcommand{\boardagreementgtp}{=0.006}
\newcommand{\boardagreementatp}{=0.024}
\newcommand{\boardrecallgtp}{=0.68}
\newcommand{\boardrecallatp}{=0.62}
\newcommand{\boardrecallagreementp}{=0.07}
\newcommand{\boardheragreementdropp}{=0.007}
\newcommand{\boardherrecalldropp}{=0.73}
\newcommand{\boardbcagreementdropp}{=0.35}
\newcommand{\boardbcrecalldropp}{=0.29}

\maketitle
\corrauthorfootnote
\makeatletter\def\@shortauthor{\@firstsurname\space et al.}\makeatother
\projectlinks
\begin{abstract}
Immunohistochemistry (IHC) provides essential information for diagnosis and treatment selection, yet pathology foundation models (FMs) are predominantly evaluated on haematoxylin and eosin (H\&E) images in current public benchmarks. Their generalisation to IHC therefore remains largely unknown, especially on cellular and tissue-level tasks. We introduce \sepia{}, an open evaluation framework for FMs on IHC. It brings together 17 public datasets and 4 external test sets spanning 33 markers and 11 organ and tissue groups, organised into 22 evaluation columns across seven task families, from cell detection and segmentation to slide-level clinical endpoints. The framework provides standardised splits, training seeds and bootstrap confidence intervals. Additionally, we introduce a unique paired HER2 dataset for assessing cross-scanner robustness on IHC, evaluating both grading agreement and feature similarity between images scanned using two scanners (AT2 and GT450). We compare 22 FMs and find that the 7 highest-ranked models, and 7 of the 8 most robust, were pretrained on both H\&E and IHC. A scanner change alone shifts predicted HER2 grades upward in 16 of 22 models and moves a median 8\% of predictions across the HER2-0 vs.\ HER2-low boundary. Smaller (8-pixel) patches are associated with higher cell-level rankings ($p = 0.013$). Code, data resources and leaderboard are publicly available at \url{https://github.com/wearewaiv/sepia}.
\end{abstract}
\begin{keywords}
Immunohistochemistry, foundation models, benchmark, digital pathology.
\end{keywords}

\clearpage
\section{Introduction}
\label{sec:intro}

Immunohistochemistry (IHC) is an essential component of diagnostic pathology, providing information about protein expression that directly informs patient management. For example, HER2 scoring determines eligibility for anti-HER2 therapies in breast cancer \citep{wolff2023her2}, while the tumour proportion score (TPS) for PD-L1 guides immunotherapy selection in non-small-cell lung cancer (NSCLC) \citep{reck2016pembrolizumab}. The clinical expansion of antibody--drug conjugates (ADCs), which can be effective even in tumours with low target expression \citep{modi2022tdxd}, is calling for computational methods that capture subtle, cell-specific staining patterns rather than only strongly positive regions.

Automating IHC interpretation involves identifying relevant cells, distinguishing positive from negative staining, quantifying expression at the cellular level and aggregating these measurements into tissue- and slide-level scores. These tasks require representations that capture both tissue morphology and stain-specific information, such as subcellular staining patterns, which models trained on haematoxylin and eosin (H\&E) images may not learn.

Whether current pathology foundation models (FMs) provide such representations remains an empirical question. Although many now pretrain on both H\&E and IHC whole-slide images (WSIs) \citep{rudolfv2,zimmermann2024virchow2,chen2024uni,genbio2026pathfm,xu2024gigapath}, FMs are still evaluated mostly on H\&E tasks. StainNet \citep{stainnet2025} reports ROI- and slide-level classification but does not assess performance on cell segmentation or quantification. Nemo-Open\footnote{\url{https://huggingface.co/octopath-ai/Nemo-Open}} reports cell detection and PD-L1 scoring without a complete reproducible evaluation suite. ImmunoBench\footnote{\url{https://github.com/yanfang-research/ImmunoBench}} focuses on classification and survival
rather than dense cell-level prediction. Beyond accuracy, cross-laboratory use requires robustness to staining protocols and scanners \citep{komen2024batcheffects,thiringer2026scanner}, which no existing IHC benchmark of pathology FMs assesses to date.

In this work, we introduce \sepia{}, an open benchmark of pathology FMs on IHC. It spans seven task families, from cell detection and segmentation to slide-level clinical endpoints, with \boardtrainedtasks{} tasks trained on \boardtrainingresources{} public datasets and \boardexternalcolumns{} external test sets. The external sets include a new paired HER2 dataset in which the same cases are scanned on two scanners (AT2 and GT450), allowing us to measure grading performance, agreement between scanners and feature similarity on registered WSIs. To our knowledge, \sepia{} is the first IHC benchmark to combine cell-, tissue- and slide-level prediction with a dedicated assessment of cross-scanner robustness. Comparing \boardmodels{} FMs, we find that the 7 highest-ranked models, and 7 of the 8 most robust, are pretrained on both H\&E and IHC. Higher-ranked models also tend to be more robust, yet a scanner change alone still shifts HER2 grades upward in most models, moving a median 8\% of predictions across the HER2-0 vs.\ HER2-low boundary. \sepia{} is intended as a living benchmark: its efficient implementation, reproducibility, documentation and dedicated agent skills are meant to ease community contributions and the integration of new models and datasets.

\section{Related work}
\label{sec:related}
General-purpose H\&E benchmarks cover tile classification, dense
prediction, slide endpoints and gene-expression regression
\citep{kaiko2024eva,thunder2025,pathobench2025,ma2025pathbench,hest2024} while
institutional comparisons broaden clinical coverage
\citep{campanella2025clinical,neidlinger2025benchmarking,bareja2026pathbench}. Specific studies evaluate foundation models on cell-level tasks such as segmentation, phenotyping and mitotic detection
\citep{kang2023benchmarking,vadori2025mindthegap,luscher2025pathocellbench,banerjee2026mfdetection,chen2026pfmdensebench}. Some of those benchmarks leverage IHC-derived labels but do not constitute an evaluation of FMs on IHC images directly.

ImmunoHistoBench evaluates autoimmune slide classification
\citep{gallaghersyed2024immunohistobench}. Other studies evaluate individual tasks \citep{kasireddy2026kidney,vitoria2026segbench} or include them in broader benchmarks \citep{stegeman2026unicorn}. ImmunoBench compares 14 FMs across 71
endpoints, including patch-level staining and tissue classification,
slide-level prediction and survival under IHC, H\&E or multi-stain settings. It provides code, pre-extracted features and a
leaderboard with evaluation inputs still stated as forthcoming.

Recent studies have investigated how acquisition-related features still persist in pathology FMs
\citep{komen2024batcheffects,thiringer2026scanner,ryu2025scorpion}.
PathoROB and CRoMa evaluate centre information \citep{pathorob2025,grisi2026distributional}, while
Plismbench measures retrieval across staining conditions and scanners
\citep{ochi2024plism,filiot2025h0mini}.
\sepia{} brings HER2 cross-scanner robustness into the same IHC model comparison: it measures HER2 grading on the same paired cases scanned by two devices, agreement between paired predictions and feature similarity across scanners.

\section{Benchmark design}
\label{sec:design}
\subsection{Datasets and tasks}
\label{sec:datasets}

\begin{table}[tbp]
\floatconts{tab:overview}{\caption{\sepia{} tasks and datasets. \textsuperscript{*}External test sets: BC-DeepLIIF (training: DeepLIIF), HER2match (training: ADEL), GT450 and AT2 scans of TUM-HER2-TwoScans (training: ADEL). \textsuperscript{\textdagger}Includes tissue microarray (TMA) material. BA: balanced accuracy; QWK: quadratic-weighted kappa (binned counts for LYSTO); mDice/mPQ/mF1: class-mean Dice/panoptic quality/F1; $\rho$: Spearman correlation.}}{\begin{NiceTabular}{@{}>{\raggedright\arraybackslash}p{\dimexpr 0.18\linewidth-1.44\tabcolsep\relax}>{\raggedright\arraybackslash}p{\dimexpr 0.29\linewidth-2.32\tabcolsep\relax}>{\raggedright\arraybackslash}p{\dimexpr 0.20\linewidth-1.60\tabcolsep\relax}>{\raggedright\arraybackslash}p{\dimexpr 0.20\linewidth-1.60\tabcolsep\relax}>{\raggedright\arraybackslash}p{\dimexpr 0.13\linewidth-1.04\tabcolsep\relax}@{}}
\CodeBefore
  \rectanglecolor[gray]{0.93}{2-1}{3-5}
  \rectanglecolor[gray]{0.93}{5-1}{7-5}
  \rectanglecolor[gray]{0.93}{11-1}{15-5}
  \rectanglecolor[gray]{0.93}{22-1}{23-5}
\Body
\toprule
Task & Dataset & Organ & Markers & Metric \\
\midrule
\Block[l,t]{2-1}{Tile\\classification} & \dslink{mihic}{MIHIC}\textsuperscript{\textdagger} & Lung & 12 markers & BA \\
 & \dslink{her2-ihc-40x}{HER2-IHC-40x} & Breast & HER2 & QWK \\
\Block[l,t]{1-1}{Tile\\regression} & \dslink{lysto}{LYSTO} & Breast, colon, prostate & CD3, CD8 & QWK \\
\Block[l,t]{3-1}{Semantic\\segmentation} & \dslink{cish}{CISH}\textsuperscript{\textdagger} & Colorectal & 13 markers & Dice \\
 & \dslink{ftu-hpa}{FTU-HPA} & Kidney, large intestine, prostate, spleen & Unknown \newline (DAB IHC) & Dice \\
 & \dslink{precise}{PRECISE} & Prostate & HMWCK, AMACR & mDice \\
\Block[l,t]{3-1}{Instance\\segmentation} & \dslink{lynsec}{LyNSeC} & Lymphoma & CD3, Ki-67, ERG & mPQ \\
 & \dslink{deepliif}{DeepLIIF} & Lung, bladder & Ki-67 & mPQ \\
 & \dslink{bc-deepliif}{BC-DeepLIIF}\textsuperscript{*} & Breast & Ki-67 & mPQ \\
\Block[l,t]{5-1}{Cell\\detection} & \dslink{endonuke}{EndoNuke} & Endometrium & ER, PR & mF1 \\
 & \dslink{rumc-nuclei}{RUMC-Nuclei}\textsuperscript{\textdagger} & Lung & PD-L1 & F1 \\
 & \dslink{rumc-pdl1}{RUMC-PDL1}\textsuperscript{\textdagger} & Lung & PD-L1 & mF1 \\
 & \dslink{pan-tumor}{Pan-Tumor} & Head and neck, lung, breast, stomach & CD3 & mF1 \\
 & \dslink{patherea}{Patherea} & Breast, larynx, pharynx, lung, \newline GI tract & Ki-67 & mF1 \\
\Block[l,t]{6-1}{Slide\\classification} & \dslink{adel}{ADEL} & Breast & HER2 & QWK \\
 & \dslink{her2match}{HER2match}\textsuperscript{*} & Breast & HER2 & QWK \\
 & \dslink{her2-scanner-gt450}{\mbox{TUM-HER2-TwoScans}\newline GT450}\textsuperscript{*} & Breast & HER2 & QWK \\
 & \dslink{her2-scanner-at2}{\mbox{TUM-HER2-TwoScans}\newline AT2}\textsuperscript{*} & Breast & HER2 & QWK \\
 & \dslink{impress-pcr}{IMPRESS-pCR} & Breast & PD-L1, CD163, CD8 & AUROC \\
 & \dslink{hancock}{HANCOCK}\textsuperscript{\textdagger} & Head and neck & PD-L1 & AUROC \\
\Block[l,t]{2-1}{Slide\\regression} & \dslink{msk-lung-pdl1}{MSK-Lung-PDL1} & Lung & PD-L1 & $\rho$ \\
 & \dslink{dlbcl-bcl2}{DLBCL-BCL2}\textsuperscript{\textdagger} & Lymphoma & BCL2 & $\rho$ \\
\bottomrule
\end{NiceTabular}}
\end{table}

\paragraph*{Datasets.} For each foundation model, \sepia{} trains task-specific prediction heads
while keeping the encoder weights frozen. Each of the 22 evaluation columns contributes one entry to the overall
ranking. The datasets cover 11 organ and tissue
groups, 33 IHC markers and at least nine scanner models from
five manufacturers. \tableref{tab:overview} maps the datasets to their
tasks, organs, markers and metrics; \appendixat{app:cohorts}{app:cohorts-descriptions} describes each dataset with examples, and \appendixref{app:qualitative-layouts} shows dense predictions of UNI2-h and Virchow2. Following common FM pretraining, \sepia{} uses $256\times256$-pixel tiles at 0.5\umpx{} where possible (exceptions in \tableref{table:mpp}, \appendixat{app:cohorts}{app:cohorts-inputs}).

\paragraph*{Tile classification and regression.} HER2-IHC-40x predicts
four HER2 score classes: 0, 1+, 2+ and 3+ \citep{nabi2025her2ihc40x}.
MIHIC predicts seven tissue classes: immune cells, necrosis, other,
stroma, tumour, alveoli and background \citep{wang2024mihic}.
LYSTO regresses CD3/CD8-positive lymphocyte counts, scored in six count
bins: 0, 1--5, 6--10, 11--20, 21--50 and $\geq$51 \citep{jiao2024lysto}. \textbf{Segmentation and cell detection.} Semantic segmentation
predicts epithelium in CISH \citep{pettersen2025cish},
functional tissue units in FTU-HPA \citep{jain2023ftu} and
four prostate classes in PRECISE: background, benign gland, stroma and malignant tissue \citep{calapaqui2026precise}.
Instance segmentation detects, segments and classifies individual nuclei into
marker-negative and marker-positive labels in LyNSeC \citep{naji2024holynet}, DeepLIIF
and BC-DeepLIIF (external) \citep{ghahremani2022deepliif}.
Cell detection predicts stromal and epithelial nuclei in ER/PR-stained
EndoNuke \citep{naumov2022endonuke}; in the two IGNITE tasks
\citep{spronck2025ignite}, a single nucleus class (RUMC-Nuclei) and
PD-L1-negative tumour, PD-L1-positive tumour and non-tumour cells
(RUMC-PDL1); CD3-positive immune cells, tumour cells and other cells in Pan-Tumor
\citep{wilm2023pantumor,wilm2023pantumordata}; and Ki-67-positive tumour,
Ki-67-negative tumour and other cells in Patherea
\citep{stepec2024patherea,stepec2024pathereadata}. \textbf{Slide classification and regression.} Slide-level
classification predicts four HER2 score classes (0, 1+, 2+, 3+) in ADEL
\citep{dunenova2025adel}, HER2match (external) \citep{klockner2025her2match}, TUM-HER2-TwoScans (external), pathological complete response in IMPRESS-pCR \citep{huang2023impress} and recurrence within
three years in HANCOCK
\citep{doerrich2025hancock}. On a 0--100 scale, slide regression estimates continuous
PD-L1 tumour proportion scores in MSK-Lung-PDL1 \citep{vanguri2022msklungpdl1}
and BCL2-positive percentages in DLBCL-BCL2 \citep{vrabac2021dlbclmorph}.

\subsection{Encoders, heads and image scale}
\label{sec:tasks}\label{sec:protocol}\label{sec:models}\label{sec:resolution}
\paragraph*{Encoders.}  \sepia{} evaluates \boardmodels{} frozen pathology encoders, all based on
the Vision Transformer (ViT) architecture \citep{dosovitskiy2021vit}. They range from
ViT-B with 86 million parameters to ViT-g with 1.1 billion,
with patch sizes of 8, 14 or 16 pixels. The selection includes
self-supervised encoders trained with DINO \citep{caron2021dino},
DINOv2 \citep{oquab2024dinov2} or JEPA \citep{assran2023ijepa}; image-text models such as CONCH v1.5
\citep{ding2025conch15}; distilled models such as H0-mini \citep{filiot2025h0mini}, Pathryoshka \citep{pathryoshka2025}, GPFM \citep{ma2025gpfm} and OMNI-L \citep{boutaj2026omni}; and models
further adapted by fine-tuning, such as Mettle\footnote{\url{https://huggingface.co/slideflow-labs/Mettle}}
and Nemo-Open. \tableref{tab:models} in \appendixref{app:models}
summarises their architectures, computational costs, pretraining methods and stains.

\paragraph*{Heads and losses.} For each task, the same head architecture is trained on every frozen encoder. Tile and slide
embeddings are precomputed and cached for the tile- and slide-level tasks (offline tasks). For dense prediction, image
features are recomputed during training with rotations, flips,
colour jitter and Gaussian blur (online tasks). Four evenly spaced transformer
layers feed a trainable DPT-style
adapter \citep{ranftl2021dpt}, which projects and resamples patch tokens
into spatial feature maps. \textbf{Tile-level.} A linear head predicts class logits with
weighted cross-entropy for classification, or a non-negative count with
a softplus output and mean squared error (MSE) for regression.
\textbf{Slide-level.} ABMIL \citep{ilse2018abmil} learns attention weights over tile embeddings and
pools them into one representation per slide or patient. Classification uses weighted
cross-entropy and regression uses a softplus output and MSE.
\textbf{Semantic segmentation.} A U-Net-style decoder
\citep{ronneberger2015unet} progressively upsamples the spatial feature
maps and combines them through skip connections to predict tissue
labels. Binary tasks use a foreground logit while PRECISE uses four class
logits. The decoder logits are bilinearly resized to the resolution of the annotation mask so that every model is trained and scored against the same labels regardless of its patch size. We use a combined loss function where cross-entropy and soft Dice losses receive equal weight.
\textbf{Instance segmentation.} A CellViT-style head
\citep{horst2024cellvit,graham2019hovernet} uses three independent U-Net
decoders over spatial features. They predict nuclear
foreground probability (NP), horizontal and vertical offsets (HV) from
each nucleus's centre to separate touching nuclei, and pixel-level cell classes (NC). The NP and NC branches combine cross-entropy and Dice
losses; offsets use MSE and a gradient loss. HoVer-Net's
watershed converts foreground and offset predictions into individual nuclei, each
assigned the majority class of its pixels. This jointly evaluates cell
separation and marker classification.
\textbf{Cell detection.} We use point-supervised cell localisation and typing without instance masks \citep{jin2024cellregnet,sultan2025immunet}. A U-Net-style decoder predicts one heatmap per scored cell class. Training targets are constructed by placing a Gaussian peak at each annotated cell centre, with its spatial spread determined by the dataset-specific matching radius $r$. Training minimises the MSE between predicted sigmoid heatmaps and these targets. At inference, local maxima are extracted using $3\times3$ non-maximum suppression and per-class thresholds selected on validation data. Predictions are matched one-to-one to annotated centres within 2.8\um{} for EndoNuke, 4\um{} for RUMC-Nuclei and Pan-Tumor, 10\um{} for RUMC-PDL1 and 16 pixels for Patherea. \appendixref{app:impl} provides the loss weights, augmentations and hyperparameters for each head.

\paragraph*{Image scale and sampling.} Each dataset has one target tile size $T$ (e.g. 256 pixels), which overrides the models' preferred input sizes so that all encoders see the same spatial detail. For an image of original side length $L$ and a ViT encoder with patch size $p$, the actual input size is
$ S = p\left\lfloor\min(L,T)/p\right\rfloor$.
Images are resized bilinearly to $S\times S$, ensuring integer patch grids without cropping or padding. For example, HER2-IHC-40x tiles ($L=1024$, $T=256$) are resized to 256 ($p \in \{8, 16\}$) or 252 ($p=14$) pixels, so models see the same field of view at slightly different pixel scales. For slide-level tasks, each slide holds at most 1,000 tiles, selected independently of the encoder. This subset is fixed when the dataset is built,
except for TUM-HER2-TwoScans: their slides keep all matched tiles, and each slide is scored as ten bags of up to 1,000 randomly drawn tiles (\appendixref{app:impl}).

\subsection{Partitions, training and evaluation strategy}
\label{sec:splits}\label{sec:training}\label{sec:metrics}\label{sec:aggregation}
\paragraph*{Data partitioning.}
We use official dataset splits where available and define our own if absent or incomplete. Our defined partitions group samples at the highest known identifier
(e.g. patient, case, slide or source region). Due to missing clinical metadata or small sample size, patient independence is not guaranteed. All tasks use a single
training/validation/test split, except for four slide-level tasks (ADEL, IMPRESS-pCR, MSK-Lung-PDL1 and
DLBCL-BCL2) that use nested five-fold cross-validation in the absence of official splits. For each dataset, \appendixat{app:cohorts}{app:cohorts-descriptions} provides the split policy, counts and any known data leakage.

\paragraph*{Training and validation strategy.}
All heads are trained with AdamW \citep{loshchilov2019adamw} and cosine
learning-rate decay under a step or epoch budget (\appendixref{app:budgets}).
For each training/validation split, training is repeated with three random
seeds. The learning rate is selected first: five candidates are trained under
seed~0 for 20\% of the step budget each, with identical initialisation, sampling and augmentations, and the selected rate is then used for all three
seeds. For nested tasks, this search runs once per outer fold, each candidate
being trained on the fold's four inner splits and scored by its mean
inner-validation score. Learning rates and checkpoints are selected on the validation split, by the validation loss except for regression (MAE), instance segmentation (mPQ) and cell detection (mF1). Early stopping is used (\textit{patience} in \tableref{tab:budgets}, \appendixref{app:budgets}) and the best validation checkpoint of each seed and split is tested. \figureref{fig:training-protocol} (\appendixref{app:training-protocol}) summarises the procedure.

\subsection{Statistical analysis}
\label{sec:pairwise}

\paragraph*{Task scores and confidence intervals.}
Each reported metric is the mean score across the trained heads, evaluated either on the internal test set, outer test folds, or external test set depending on the data partitioning. We estimate 95\% confidence intervals (CIs) using \boarddraws{} bootstrap replicates, obtained by resampling the test set with replacement. Within each task, all heads and encoders share the same bootstrap replicates, so comparisons are paired \citep{bareja2026pathbench}; the resampling unit depends on the task (see \appendixat{app:cohorts}{app:cohorts-descriptions}).

\paragraph*{Overall comparison.}
Within each evaluation column, we rank the \boardmodels{} encoders from best
(rank 1) to worst. The unweighted mean rank across columns gives the final
ranking. We also average ranks within four prediction levels: cell
(instance segmentation, detection), tile (classification, regression),
tissue (semantic segmentation) and slide (classification and regression).
A Friedman test on the per-column ranks \citep{demsar2006comparisons} checks whether the encoders differ at all. If significant at $\alpha=0.05$,
the encoder with the best mean rank (the \emph{leader}) is compared with each
of the others by a two-sided Wilcoxon signed-rank test on their 22 paired
score differences with Holm's correction
\citep{benavoli2016posthoc,holm1979simple}. The \emph{top group} is the leader plus every
encoder whose adjusted $p$-value is at least 0.05. Further two-sided tests use Mann--Whitney for groups and Spearman's $\rho$ for associations.

\subsection{HER2 cross-scanner robustness}\label{sec:robustness}
We assess HER2 cross-scanner robustness and feature retrieval on
\dslink{tum-her2-twoscans}{TUM-HER2-TwoScans}, a set of 200 paired breast
HER2 slides (50 per routine-report grade: 0, 1+, 2+ and 3+). Each slide was
scanned using a Leica Aperio GT450 DX (40$\times$, 0.263\umpx{}) and a Leica Aperio AT2 (20$\times$, 0.503\umpx{}).
AT2 rescans were registered to GT450 original scans and resampled to 0.5\umpx{}.

For each slide, we sample ten bags of up to 1,000 tiles at identical
locations across scanners. For each encoder, the 60 ADEL heads are evaluated
independently on each bag. We report reference-grading QWK for each scanner (grading performance) and
cross-scanner QWK between paired-bag predictions (scanner
agreement). We also evaluate feature retrieval on paired-slide tiles. Each tile
is queried once per scanner, with its registered counterpart as the target.
The candidate pool comprises all other tiles from the same slide across
both scanners, including spatial neighbours. Global R@1 is averaged across
slides.

\begingroup\emergencystretch=1em
The overall HER2 cross-scanner robustness is the mean rank across
four metrics: reference-grading QWK on each scanner, cross-scanner
agreement QWK and Global R@1. Thus, grading accounts for half
the score, with agreement and retrieval contributing the other half.
Acquisition, registration and bootstrap details are provided in
\appendixat{app:cohorts}{ds-tum-her2-twoscans}.\par\endgroup

\subsection{Reproducibility}\label{sec:repro}
\sepia{}'s official results were generated on NVIDIA A100, H100 and GH200 GPUs.\footnote{H-optimus-1 and RudolfV-2 were evaluated at the Technical University of Munich.} For every encoder and task, we release the training and validation curves,
the held-out scores for each trained head, and the configuration, split identifiers
and software versions. Users can thus trace a reported score
back to its seeds and folds and rebuild the rankings (\appendixref{app:run-records}).

\begin{figure}[t]
\floatconts{fig:rank-robustness}{\caption{(a) Normalised main-board performance mean rank against normalised HER2 cross-scanner robustness mean rank; (b) performance rank against compute per tile. Ranks map as $(22-r)/21$ (first is 1). Marker size shows ViT size; bold labels mark the top group. Lines are least-squares fits, on $\log_{10}$ GFLOPs in (b).}}{\includegraphics[width=0.94\linewidth]{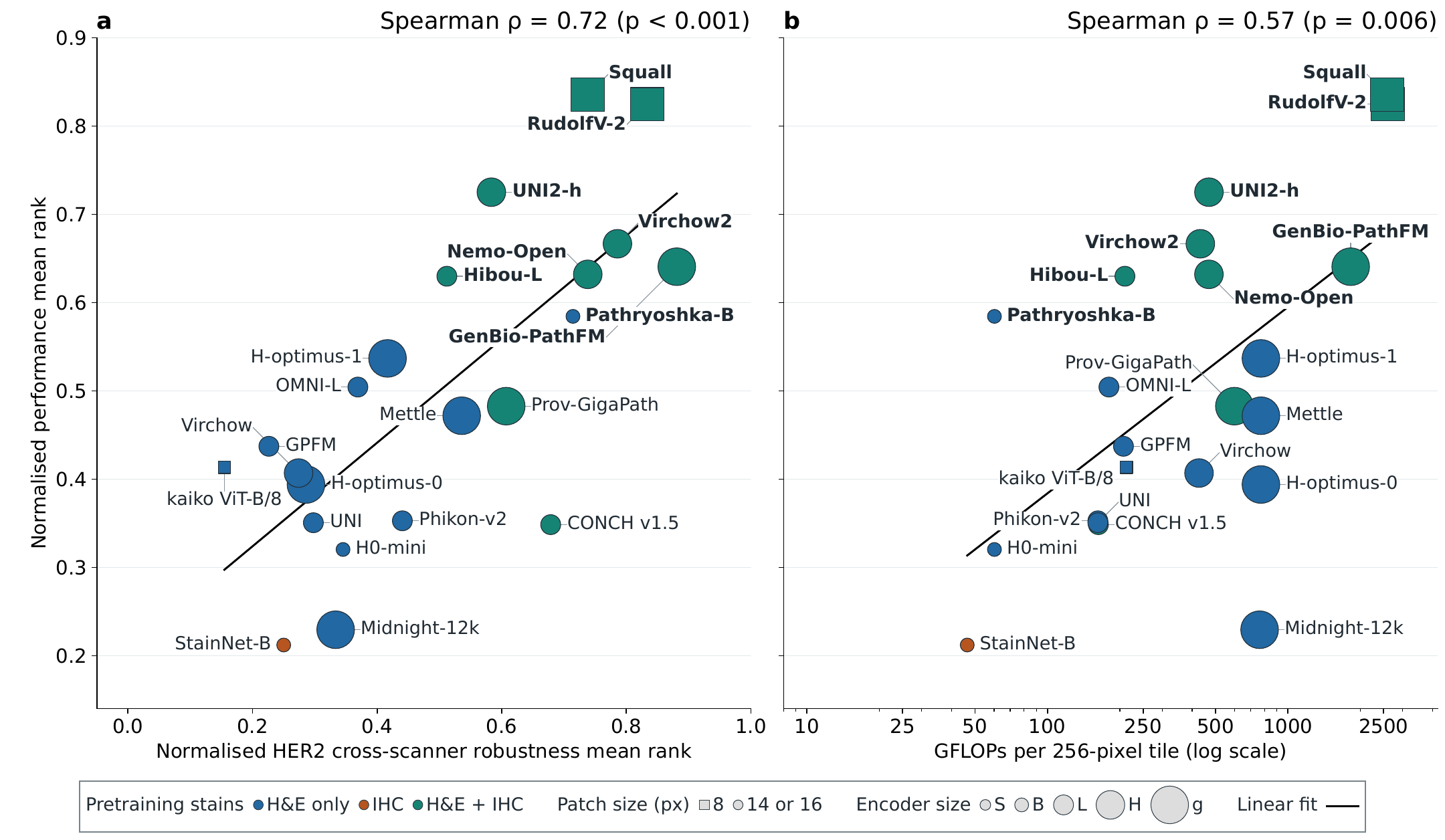}}
\end{figure}

\section{Results}
\label{sec:results}
\subsection{Overall ranking and model characteristics}
\label{sec:f1}
\boardleader{} (Waiv's internal ViT-g/8, see \appendixref{app:models}) has the best mean rank (\boardleaderrank{}), followed by
\boardsecondname{} (\boardsecondrank{}) and \boardthirdname{}
(\boardthirdrank{}; \figureref{fig:rank-robustness},
\tableref{tab:overall}). Models differ overall (Friedman $\chi^2_{\boardmodelsminusone}=\boardfriedmanstat$, $p=\boardfriedmanp$), but the leader is not clearly ahead: Holm-adjusted Wilcoxon tests find no difference between \boardleader{} and \boardtopgroupotherscount{} other models (\boardtopgroupothers{}) forming the top group (in bold). Squall and RudolfV-2 win
\boardsquallwins{} and \boardrudolfwins{} of the \boardcolumns{} columns; \boardotherwinners{} others share the
remaining \boardotherwins{} (\appendixref{app:results}). HER2 cross-scanner robustness is ranked separately (Section~\ref{sec:robustness}).

\paragraph*{Patch size.} The \boardpatcheightn{} patch-8 models have a
median mean rank of \boardpatcheightmedian{}, against
\boardpatchothermedian{} for the others (Mann--Whitney $p=\boardpatchp$).
The gap is widest at the cell level: they take the \boardpatcheightn{} best
places on \boardpatchsweeps{}, and their median cell-level mean rank is
\boardpatchcelleight{} against \boardpatchcellother{}
($p\boardpatchcellp$). The differences at the tissue (\boardpatchtissueeight{}
against \boardpatchtissueother{}, $p\boardpatchtissuep$), tile and slide levels
($p\boardpatchtilep$ and $p\boardpatchslidep$) are not significant.
A likely reason is spatial resolution: at 0.5\umpx{}, an 8-pixel token covers 4\um{} (less than a typical nucleus) against 7--8\um{} for 14- and 16-pixel tokens.
As most patch-8 models are also IHC-pretrained (RudolfV-2 and Squall),
patch size is confounded with stain. Yet kaiko ViT-B/8, the only H\&E-only patch-8 model, ranks \boardkaikobeightcell{} at the cell level, best among H\&E-only models.

\paragraph*{Pretraining stains.} Models pretrained on IHC rank higher: the \boardwithihcn{} models whose corpus includes IHC have a median mean rank of \boardwithihcmedian{}, against \boardhemedian{} for the \boardhen{} H\&E-only models ($p=\boardstainp$). The \boardleadingheihc{} highest-ranked models all combine H\&E and IHC. H\&E is likely to provide morphological and tissue diversity while IHC adds chromogen-specific patterns.
StainNet-B, the only model pretrained without H\&E, ranks last overall (mean rank 17.55), but its recipe may matter as much as its stains (DINO without a patch-level objective; only 1.4M pretraining tiles; 16-pixel ViT patches).
Nemo-Open, fine-tuned from UNI2-h for IHC cell detection, scores below its base model on 14 of 22 columns, though not significantly (Wilcoxon $p=0.15$); its cell-level mean rank is nearly unchanged (5.75 vs.\ 5.50).

\paragraph*{Corpus and model size.} Across all \boardmodels{} models, corpus
size ($\rho=\boardcorpusallrho$, $p\boardcorpusallp$) and parameter count
($\rho=\boardparamsallrho$, $p\boardparamsallp$) are modestly associated with mean rank, the latter more so (\figureref{fig:rank-corpus-total} in
\appendixref{app:corpus}). Squall is the main exception to corpus scaling: it
leads with \boardsquallcorpus{} slides. Excluding it raises the corpus association to $\rho=\boardcorpussensitivityrho$ ($p\boardcorpussensitivityp$). Compute per tile correlates most strongly with rank ($\rho=0.57$, $p\boardcomputep$; \figureref{fig:rank-robustness}b), although patch size also contributes: excluding the \boardpatcheightn{} patch-8 models reduces it to $\rho=0.42$ ($p\boardcomputexpatchp$).

\subsection{Agreement across prediction levels}
\label{sec:f2}\label{sec:f3}
The cell, tile and tissue levels give broadly consistent rankings (\figureref{fig:taskcorr} in \appendixref{app:taskcorr}), but the leader varies: \boardcellleader{} leads at the cell and tissue levels (mean ranks \boardcellleaderrank{} and \boardtissueleaderrank{}), \boardtileleader{} at the tile level (\boardtileleaderrank{}), and \boardslideleader{} at the slide level (\boardslideleaderrank{}). Tile-level rankings agree moderately with the cell and tissue levels ($\rho=\boardcelltilerho$, $p\boardcelltilep$; $\rho=\boardtiletissuerho$, $p\boardtiletissuep$), through the two tile tasks whose labels summarise dense content: MIHIC, a tissue classification, follows the tissue-level columns (mean $\rho=0.71$), and LYSTO, a lymphocyte count, the cell-level columns ($0.44$). They agree only weakly with the slide level ($\rho=\boardslidetilerho$, $p\boardslidetilep$). The eight slide-level columns agree little with one another (mean pairwise $\rho=0.24$, against $0.67$ and $0.70$ within the cell and tissue levels), and the slide level agrees least with the other \boardsliderestn{} columns ($\rho=\boardsliderestrho$, $p\boardsliderestp$; cell level: $\rho=\boardcellsliderho{}$, $p\boardcellslidep$). Two columns stand out (\figureref{fig:taskcorr}): DLBCL-BCL2 ranks models weakly inversely to the others ($\rho=\boarddlbclrestrho$, $p\boarddlbclrestp$), while MSK-Lung-PDL1 places RudolfV-2 \boardmskrudolfrank{} and \boardmskleader{} first. Excluding both leaves modest agreement (cell level: $\rho=\boardslidexcellrho{}$, $p\boardslidexcellp$; rest: $\rho=\boardslidexrestrho{}$, $p\boardslidexrestp$). Hence tile-level probes such as MIHIC and LYSTO can shortlist encoders for dense prediction, but slide-level endpoints need dedicated evaluation.

\subsection{HER2 cross-scanner robustness and external transfer}
\label{sec:f6}\label{sec:f4}
\paragraph*{Robustness and performance.} \tableref{tab:her2-robustness}
(\appendixref{app:her2-robustness}) reports the four robustness components. Models
ranking well on the main leaderboard tend to be more robust ($\rho=\boardrobustrho{}$, $p\boardrobustp$;
\figureref{fig:rank-robustness}a). Because GT450 and AT2 QWK enter both rankings, we
removed them from the main rank; the association
remains strong ($\rho=\boardrobustrhoexcl{}$, $p\boardrobustexclp$). Scanner
agreement follows the main ranking most closely ($\rho=0.54$, $p\boardagreementmainp$; Global R@1: $\rho=0.37$,
$p\boardrecallmainp$): 6 of the 8 top-group models are among the 8
highest in agreement.

\paragraph*{Grading, agreement and retrieval.} The two views rank models similarly ($\rho=0.84$, $p\boardscannerviewsp$), although 17 of 22 have a higher GT450 QWK. Grading accuracy and agreement are only moderately related ($\rho=0.57$ and $0.48$ with GT450 and AT2; $p\boardagreementgtp$ and $p\boardagreementatp$). UNI2-h has the best AT2 QWK but ranks 18th in agreement, and CONCH v1.5, third on GT450, ranks 11th, while Mettle ranks 5th despite a QWK of only $0.54$ on both.
Feature retrieval is an even weaker proxy: Global R@1 is unrelated to grading ($\rho=-0.09$ and $-0.11$; $p\boardrecallgtp$ and $p\boardrecallatp$) and only weakly to agreement ($\rho=0.40$, $p\boardrecallagreementp$). Retrieval needs each tile to stay closer to its counterpart than to similar neighbours; grading only needs grade-relevant features such as staining intensity to survive pooling.

\paragraph*{Clinical relevance.} Prediction changes concentrate at the low end of the scale: a scanner change alters the grade of a median 22.6\% of HER2-0 and 20.1\% of 1+ bags (4.6\% of 3+). It moves 8.0\% across the HER2-0 vs.\ HER2-low boundary (1.9--16.1\%) and 7.9\% across the 0/1+ vs.\ 2+/3+ boundary (2.8--16.7\%; \figureref{fig:her2-predictions}). Most models (16 of 22) grade higher on AT2, consistent with its darker DAB (\figureref{fig:example-atlas-tum-her2-twoscans}).

\paragraph*{External transfer.} From ADEL to HER2match, models with higher agreement lose less
QWK ($\rho=-0.55$ with the drop, $p\boardheragreementdropp$), unlike Global R@1
($\rho=-0.08$, $p\boardherrecalldropp$). On BC-DeepLIIF, both relate only weakly to transfer ($\rho=-0.21$ and $-0.24$; $p\boardbcagreementdropp$ and $p\boardbcrecalldropp$). The three multi-scanner datasets (RUMC-Nuclei, RUMC-PDL1 and PRECISE) follow Global R@1 more closely than the nine single-scanner ones (mean $\rho=0.46$ vs.\ $0.11$, $p=0.001$), and agreement only as a trend ($0.45$ vs.\ $0.23$, $p=0.10$). Agreement thus predicts transfer to a new cohort; varied acquisition favours scanner-invariant encoders.

\section{Conclusion}
\label{sec:limitations}\label{sec:conclusion}
We present \sepia{}, to our knowledge the first open benchmark to jointly evaluate pathology foundation models (FMs) on IHC across cell-, tissue- and slide-level tasks, while assessing cross-scanner robustness at both the prediction and feature levels using a new paired HER2 dataset. It encompasses \boardtrainingresources{} public datasets, \boardexternalcolumns{} external test sets, \boardcolumns{} evaluation columns and \boardmodels{} models, with fixed splits and seeds, bootstrap confidence intervals and paired statistical tests. Three findings emerge beyond the model rankings. First, models pretrained on both H\&E and IHC dominate the top of the ranking, suggesting that IHC exposure during pretraining benefits downstream IHC tasks. Second, tile-level probes can help shortlist encoders but do not reliably predict slide-level performance, so models should be evaluated at their intended level of use. Third, a scanner change alone shifts predicted HER2 grades upward in 16 of 22 models and moves a median 8\% (2--16\%) of predictions across the HER2-0 vs.\ HER2-low boundary, potentially affecting ADC eligibility. Scanner agreement should therefore be reported alongside predictive performance for biomarker assessment. By making these evaluations open and reproducible, \sepia{} provides a foundation for developing pathology FMs that account for IHC-specific challenges and scanner variability.

\paragraph*{Limitations.} Dataset heterogeneity limits some comparisons: clinical metadata are incomplete in some sources and annotation quality varies. Differences between models are not always statistically distinguishable. Cross-scanner robustness is assessed with two scanners from one manufacturer and slides stained at one institute. Future evaluations need broader clinical metadata, more consistent annotations and wider scanner and staining coverage.

\paragraph*{LLM usage.} AI tools assisted with coding, experiment tracking, documentation, figure drafting and reference checks.
\hypertarget{maintextend}{}\label{maintextend}
\clearpage
\acks{This work was granted access to the HPC resources of
IDRIS under GENCI allocation 2026-A0201012519. We thank the original dataset and model authors.}
\bibliography{refs}
\appendix\mainanchorsoff
\clearpage
\section[Per-dataset detail]{\mbox{Per-dataset detail}\backtomainhead{app:cohorts}}
\label{app:cohorts}\suppressfloats[t]

\newcommand{\splitcounts}[1]{\csname splitcounts@#1\endcsname}
\expandafter\def\csname splitcounts@mihic\endcsname{195{,}001 / 49{,}260 / 65{,}437 tiles}
\expandafter\def\csname splitcounts@her2_ihc_40x\endcsname{6{,}474 / 1{,}619 / 1{,}847 tiles}
\expandafter\def\csname splitcounts@lysto_256\endcsname{24 / 7 / 12 WSIs (12{,}517 / 2{,}503 / 4{,}980 tiles)}
\expandafter\def\csname splitcounts@cish\endcsname{56 / 19 / 19 patients (16{,}718 / 5{,}987 / 5{,}739 tiles)}
\expandafter\def\csname splitcounts@ftu_256_mpp1_hpa\endcsname{18 / 9 / 11 donors (3{,}261 / 1{,}141 / 958 tiles)}
\expandafter\def\csname splitcounts@precise_256_20X\endcsname{15 / 5 / 5 patients (6{,}919 / 2{,}338 / 2{,}308 tiles)}
\expandafter\def\csname splitcounts@lynsec_256_20X\endcsname{22 / 5 / 5 acquisition blocks (264 / 51 / 47 tiles)}
\expandafter\def\csname splitcounts@deepliif_256_20X\endcsname{17 / 4 / 31 source regions (532 / 134 / 394 tiles)}
\expandafter\def\csname splitcounts@deepliif_bc_256_20X\endcsname{451 test tiles from 41 source images}
\expandafter\def\csname splitcounts@endonuke\endcsname{6 / 2 / 4 cases (1{,}163 / 264 / 353 tiles)}
\expandafter\def\csname splitcounts@rumc_nuclei\endcsname{33 / 9 / 10 patients (1{,}530 / 261 / 219 tiles)}
\expandafter\def\csname splitcounts@rumc_pdl1\endcsname{43 / 11 / 21 patients (13{,}912 / 3{,}914 / 392 tiles)}
\expandafter\def\csname splitcounts@pan_tumor_tlymph\endcsname{58 / 14 / 20 WSIs (3{,}712 / 896 / 1{,}280 tiles)}
\expandafter\def\csname splitcounts@patherea\endcsname{35 / 10 / 24 cases (3{,}934 / 934 / 2{,}966 tiles)}
\expandafter\def\csname splitcounts@adel\endcsname{249--250 / 83--84 / 83--84 WSIs}
\expandafter\def\csname splitcounts@impress_her2_pcr\endcsname{36--37 / 12--13 / 12--13 patients}
\expandafter\def\csname splitcounts@hancock\endcsname{293 / 78 / 89 patients}
\expandafter\def\csname splitcounts@her2match\endcsname{17 test WSIs}
\expandafter\def\csname splitcounts@msk_lung_pdl1\endcsname{93 / 31 / 31 patients}
\expandafter\def\csname splitcounts@dlbcl_bcl2\endcsname{110--111 / 36--37 / 36--37 patients}

\subsection{Image inputs and acquisition}\label{app:cohorts-inputs}

\paragraph*{Definitions.} A \emph{whole-slide image} (WSI) is a digitised histology slide. A \emph{tissue microarray} (TMA) slide can contain multiple tissue cores, including cores from different patients. A \emph{tile} is one tissue patch fed to the encoder (the final inputs). A \emph{region of interest} (ROI) is a selected area of tissue on a slide and can yield several tiles. Some datasets also release individual fields of view as images, called \emph{frames}. A frame yields one tile in our preprocessed LyNSeC and DeepLIIF datasets. \emph{Patient} and \emph{donor} both identify an individual person, with donor referring to the person who provided the tissue (we keep the term used by the source dataset). A \emph{case} often represents one patient's contribution and may include several specimens or slides. We keep ``case'' when the source does not establish a one-to-one correspondence with patients, as in EndoNuke and Patherea.

\begin{longtable}{@{}l@{}}
\caption{Image inputs and scanners for the downstream tasks. Microns per pixel (MPP, $\mu$m/px) and tile size are the input image's resolution and size in pixels, respectively. Dataset order and task-group shading follow Table~\ref{tab:overview}; \textsuperscript{*} marks external test sets. For datasets acquired with multiple scanners, every scanner is represented in the training, validation and test splits, except Ventana iScan HT in RUMC-Nuclei (training only) and P250 Flash II in RUMC-PDL1 (training and validation only). P250/P1000: 3DHISTECH Pannoramic 250/1000; NZ: Hamamatsu NanoZoomer.}\label{tab:cohort-acquisition}\\
\endfirsthead
\multicolumn{1}{l}{\tablename~\thetable{} (continued)}\\
\endhead
\multicolumn{1}{r}{Continued on next page}\\
\endfoot
\endlastfoot
\begin{NiceTabular}{@{}>{\raggedright\arraybackslash}p{\dimexpr 0.29\linewidth-2.32\tabcolsep\relax}>{\raggedright\arraybackslash}p{\dimexpr 0.295\linewidth-2.36\tabcolsep\relax}>{\raggedright\arraybackslash}p{\dimexpr 0.115\linewidth-0.92\tabcolsep\relax}>{\raggedright\arraybackslash}p{\dimexpr 0.105\linewidth-0.84\tabcolsep\relax}>{\raggedright\arraybackslash}p{\dimexpr 0.195\linewidth-1.56\tabcolsep\relax}@{}}
\CodeBefore
  \rectanglecolor[gray]{0.93}{2-1}{3-5}
  \rectanglecolor[gray]{0.93}{5-1}{7-5}
\Body
\toprule
Dataset & Inputs & MPP \,\, ($\mu$m/px) & Tile size (pixel) & Scanner \\
\midrule
MIHIC & 309{,}698 tiles / 47 TMA slides / 114 patients & $0.2264$ & 128 & Unknown \\
HER2-IHC-40x & 9{,}940 tiles / 107 WSIs & $0.5$ & 256 & Pannoramic DESK \\
LYSTO & 20{,}000 tiles / 43 WSIs & $0.28$ & 256 & P250 Flash II \\
CISH & 28{,}444 tiles / 267 TMA cores / 94 patients & $0.5$ & 256 & Unknown \\
FTU-HPA & 5{,}360 tiles / 370 images / 38 donors & $1.0$ & 256 & Unknown \\
PRECISE & 11{,}565 tiles / 27 WSIs / 25 patients & $0.5$ & 256 & P250, P1000 \\
LyNSeC & 362 tiles / 4 cases & $0.5$ & 256 & Unknown \\
DeepLIIF & 1{,}060 tiles & $0.5$ & 256 & Unknown \\
BC-DeepLIIF\textsuperscript{*} & 451 tiles / 41 images & $0.5$ & 256 & Unknown \\
\bottomrule
\end{NiceTabular}\\
\newpage
\begin{NiceTabular}{@{}>{\raggedright\arraybackslash}p{\dimexpr 0.29\linewidth-2.32\tabcolsep\relax}>{\raggedright\arraybackslash}p{\dimexpr 0.295\linewidth-2.36\tabcolsep\relax}>{\raggedright\arraybackslash}p{\dimexpr 0.115\linewidth-0.92\tabcolsep\relax}>{\raggedright\arraybackslash}p{\dimexpr 0.105\linewidth-0.84\tabcolsep\relax}>{\raggedright\arraybackslash}p{\dimexpr 0.195\linewidth-1.56\tabcolsep\relax}@{}}
\CodeBefore
  \rectanglecolor[gray]{0.93}{2-1}{6-5}
  \rectanglecolor[gray]{0.93}{13-1}{14-5}
\Body
\toprule
Dataset & Inputs & MPP \,\, ($\mu$m/px) & Tile size (pixel) & Scanner \\
\midrule
EndoNuke & 1{,}780 tiles / 12 cases & $0.5$ & 200 & Leica Aperio AT2 \\
RUMC-Nuclei & 2{,}010 tiles / 52 patients & $0.485$ & 256 & P250 Flash II, P1000, Ventana iScan HT \\
RUMC-PDL1 & 18{,}218 tiles / 75 patients & $0.478$ & 256 & P250 Flash II, P1000, Ventana iScan HT \\
Pan-Tumor & 5{,}888 tiles / 92 WSIs & $0.23$ & 256 & NZ 2.0-HT \\
Patherea & 7{,}834 tiles / 69 cases & $0.23$ & 224 & NZ S360 \\
ADEL & 416 WSIs & $0.5$ & 256 & KFB PRO 120 \\
HER2match\textsuperscript{*} & 17 WSIs & $0.5$ & 256 & P1000 \\
\mbox{TUM-HER2-TwoScans}\newline GT450\textsuperscript{*} & 200 WSIs & $0.5$ & 224 & Leica Aperio GT450 DX \\
\mbox{TUM-HER2-TwoScans}\newline AT2\textsuperscript{*} & 200 WSIs & $0.5$ & 224 & Leica Aperio AT2 \\
IMPRESS-pCR & 61 WSIs / 61 patients & $0.488$ & 256 & Unknown \\
HANCOCK & 23 TMA slides, 1{,}442 cores / 722 patients, 460 labelled & $0.5$ & 256 & P1000 \\
MSK-Lung-PDL1 & 155 WSIs / 155 patients & $0.5$ & 256 & Leica Aperio GT450 \\
DLBCL-BCL2 & 7 TMA slides / 184 patients & $0.5$ & 256 & Leica Aperio AT2 \\
\bottomrule
\label{table:mpp}
\end{NiceTabular}\\
\end{longtable}

\subsection{Dataset descriptions}\label{app:cohorts-descriptions}

\paragraph*{Reading notes.} The following section provides a description of the datasets used in this study. Split counts are in training / validation / test order unless the dataset is used only for evaluation. For nested cross-validation, each triplet describes one inner training and validation split and its corresponding outer test fold. The Hugging Face icon links to the dataset repository, where available. The GitHub icon links to the split manifest or, for MIHIC, HER2-IHC-40x and LYSTO, to the script that prepares the dataset. Each description is followed by selected example images with their reference annotations (when applicable).

\begingroup
\emergencystretch=2em
\begin{description}
\clearpage
\item[\dstarget{mihic}{MIHIC}~\splitmanifest{leaderboard/datasets/mihic/generate_mihic.py}~\backtotablelabelled]\hfill\\*
MIHIC is a tile-level classification task over seven tissue classes: immune cells, necrosis, stroma, tumour, alveoli, other and background. The dataset comprises 47 TMA sections from 114 NSCLC patients, 28--48 tissue cores per section. Cores span 12 different IHC stains: CD3, CD20, CD34, CD38, CD68, CDK4, cyclin-D1, D2-40, FAP, Ki-67, p53 and SMA. There are a total of 309,698 RGB tiles, each 128\ensuremath{\times}128\,px, with a physical resolution of 0.2264\umpx{} read at their native size. We report balanced accuracy for each model \citep{wang2024mihic}.

\paragraph*{Splits. }We retain the authors' tile-level partition, \splitcounts{mihic}. All 46 test TMA section codes also appear in training. For 70.0\% of test tiles, the training set also contains the same section and group code. The release does not map those group codes to cores or patients. The bootstrap groups test tiles into \testunits{mihic} fictive cores using the block, stain and core fields in their identifiers.

\textbf{Task:} Tile classification. \textbf{Licence:} CC BY 4.0. \textbf{Source data:} \href{https://zenodo.org/records/10065510}{Zenodo}.

\begin{figure}[tbp]
\setlength{\linewidth}{\textwidth}{\centering\makebox[\linewidth][c]{\includegraphics[width=\linewidth,height=.92\textheight,keepaspectratio]{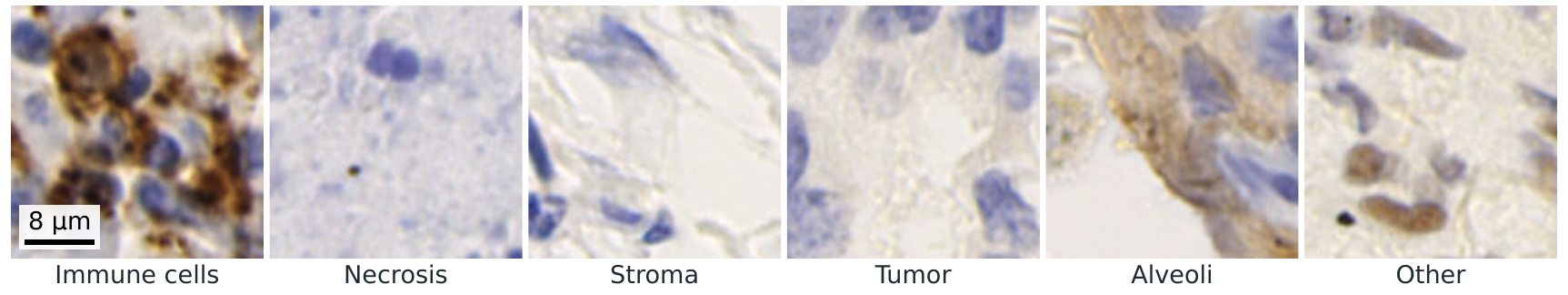}}\par}
\caption{MIHIC examples, one per tissue class; the background class is omitted.}\label{fig:example-atlas-mihic}
\end{figure}

\clearpage
\item[\dstarget{her2-ihc-40x}{HER2-IHC-40x}~\splitmanifest{leaderboard/datasets/her2_ihc_40x/generate_her2_ihc_40x.py}~\backtotable]\hfill\\*
HER2-IHC-40x is a four-class ordinal HER2 scoring task at tile level. The dataset comprises 107 HER2 IHC breast cancer WSIs from a single Malaysian institution, scanned on a 3DHISTECH Pannoramic DESK, from which 9,940 source tiles of 1024\ensuremath{\times}1024\,px were cropped within pathologist-annotated ROIs (0: 3,789 / 3+: 3,364 / 1+: 2,153 / 2+: 634). The measured resolution is \ensuremath{\sim}0.125\umpx{} (two times finer than the dataset name suggests, confirmed with the authors), and the target tile size for feature extraction is 256\ensuremath{\times}256\,px (nominally 0.5\umpx{}); the exact input size follows the patch-grid rule of Section~\ref{sec:resolution}. We report quadratic-weighted kappa (\texttt{qwk}) \citep{nabi2025her2ihc40x}.

\paragraph*{Splits. }We retain the authors' slide-disjoint 80/20 training/test split and reserve a class-stratified 20\% of the training tiles for validation, giving \splitcounts{her2_ihc_40x}. The release omits slide identifiers for individual tiles. Training and validation can therefore share slides, and the authors' slide separation for the test set cannot be independently verified. The bootstrap therefore resamples \testunits{her2_ihc_40x} individual test tiles.

\textbf{Task:} Tile classification. \textbf{Licence:} CC BY-SA 4.0. \textbf{Source data:} \href{https://zenodo.org/records/15179608}{Zenodo}.

\begin{figure}[tbp]
\setlength{\linewidth}{\textwidth}{\centering\makebox[\linewidth][c]{\includegraphics[width=\linewidth,height=.92\textheight,keepaspectratio]{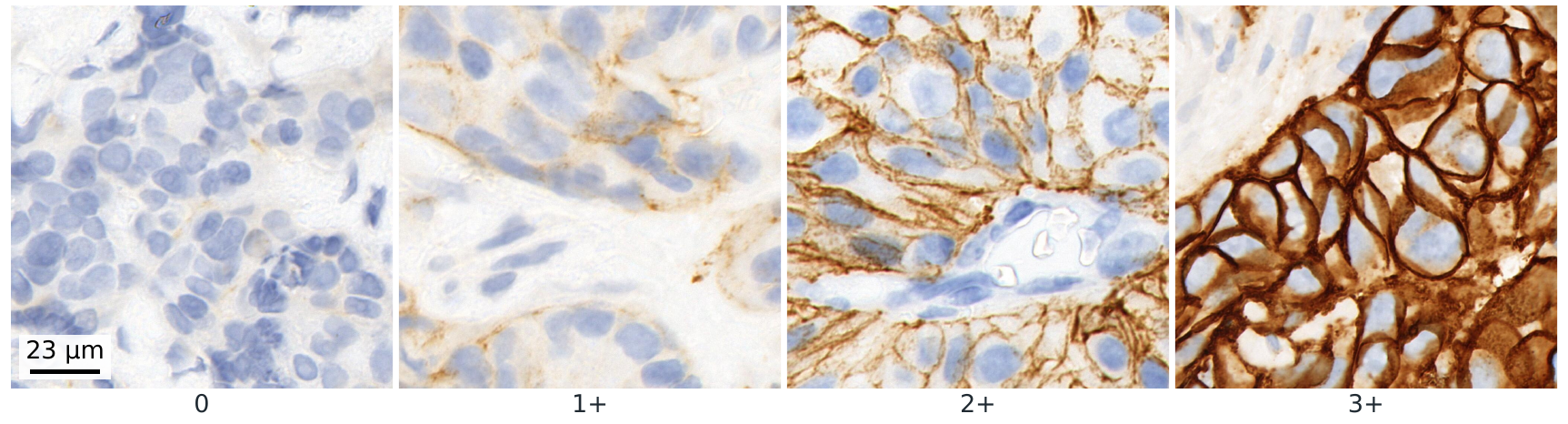}}\par}
\caption{HER2-IHC-40x examples, one per HER2 score.}\label{fig:example-atlas-her2-ihc-40x}
\end{figure}

\clearpage
\item[\dstarget{lysto}{LYSTO}~\hfdataset{wearewaiv/lysto_256}~\splitmanifest{scripts/download/lysto.py}~\backtotable]\hfill\\*
LYSTO is a lymphocyte counting task: a linear head with softplus output regresses the number of lymphocytes in the central 267\ensuremath{\times}267\,px of each tile. The dataset holds 20,000 tiles from 43 CD3/CD8 IHC WSIs (18 breast, 13 colon, 12 prostate) scanned on a 3DHISTECH Pannoramic 250 Flash II at 0.24\umpx{}. Counts range from 0 to 70 with a median of 1; 21\% of tiles are empty. Tiles are 299\ensuremath{\times}299\,px, resized to 256\ensuremath{\times}256\,px (\ensuremath{\sim}0.28\umpx{}). We report quadratic-weighted kappa over the challenge's count bins (0 / 1--5 / 6--10 / 11--20 / 21--50 / 51+) \citep{jiao2024lysto}.

\paragraph*{Splits. }The official challenge test set has no public labels. From the labelled slides we reserve all prostate slides for testing and stratify the remaining training and validation slides by organ. The resulting partition has \splitcounts{lysto_256}. Tiles from the same slide can overlap spatially, but all stay in one partition. Patient overlap cannot be checked from the available identifiers. The bootstrap resamples the \testunits{lysto_256} held-out prostate slides, keeping each slide's tiles together.

\textbf{Task:} Tile regression. \textbf{Licence:} CC BY 4.0. \textbf{Source data:} \href{https://zenodo.org/records/3513571}{Zenodo}.

\begin{figure}[tbp]
\setlength{\linewidth}{\textwidth}{\centering\makebox[\linewidth][c]{\includegraphics[width=\linewidth,height=.92\textheight,keepaspectratio]{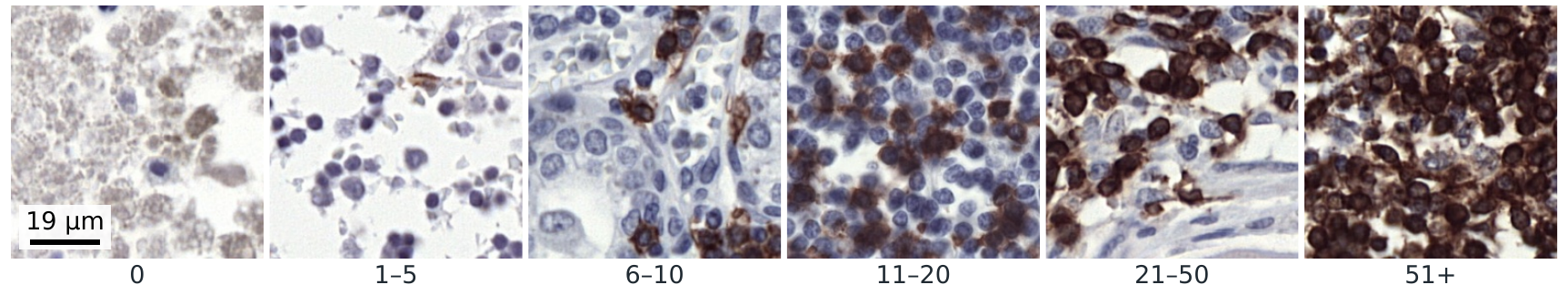}}\par}
\caption{LYSTO examples, one per lymphocyte-count bin.}\label{fig:example-atlas-lysto}
\end{figure}

\clearpage
\item[\dstarget{cish}{CISH}~\hfdataset{wearewaiv/cish}~\splitmanifest{data/in/cish/splits.json}~\backtotable]\hfill\\*
CISH is a binary epithelium segmentation task on IHC-stained colorectal cancer TMA cores. The dataset comprises 2,898 core images (267 physical cores) from 94 patients across 13 IHC protein markers: E-cadherin, vimentin, SMA, Ki-67, SMAD3, MACC1, LASP1, CD44, NAIP, KLF5, FSCN1, CTNND1 and KRAS. Only the cancer-tissue IHC subset of the parent collection is used, excluding its H\&E and ISH channels and normal mucosa. The 28,444 tiles are at a nominal 0.5\umpx{}. We report foreground Dice \citep{pettersen2025cish}.

\paragraph*{Splits. }We split patients 60/20/20, giving \splitcounts{cish}. All cores, marker-specific images and tiles from a patient stay together. No patient identifier occurs in more than one partition. The bootstrap resamples \testunits{cish} test patients, including all their tiles.

\textbf{Task:} Semantic segmentation. \textbf{Licence:} CC0 1.0. \textbf{Source data:} \href{https://doi.org/10.18710/DIGQGQ}{DOI}.

\begin{figure}[tbp]
\setlength{\linewidth}{\textwidth}{\centering\makebox[\linewidth][c]{\includegraphics[width=\linewidth,height=.92\textheight,keepaspectratio]{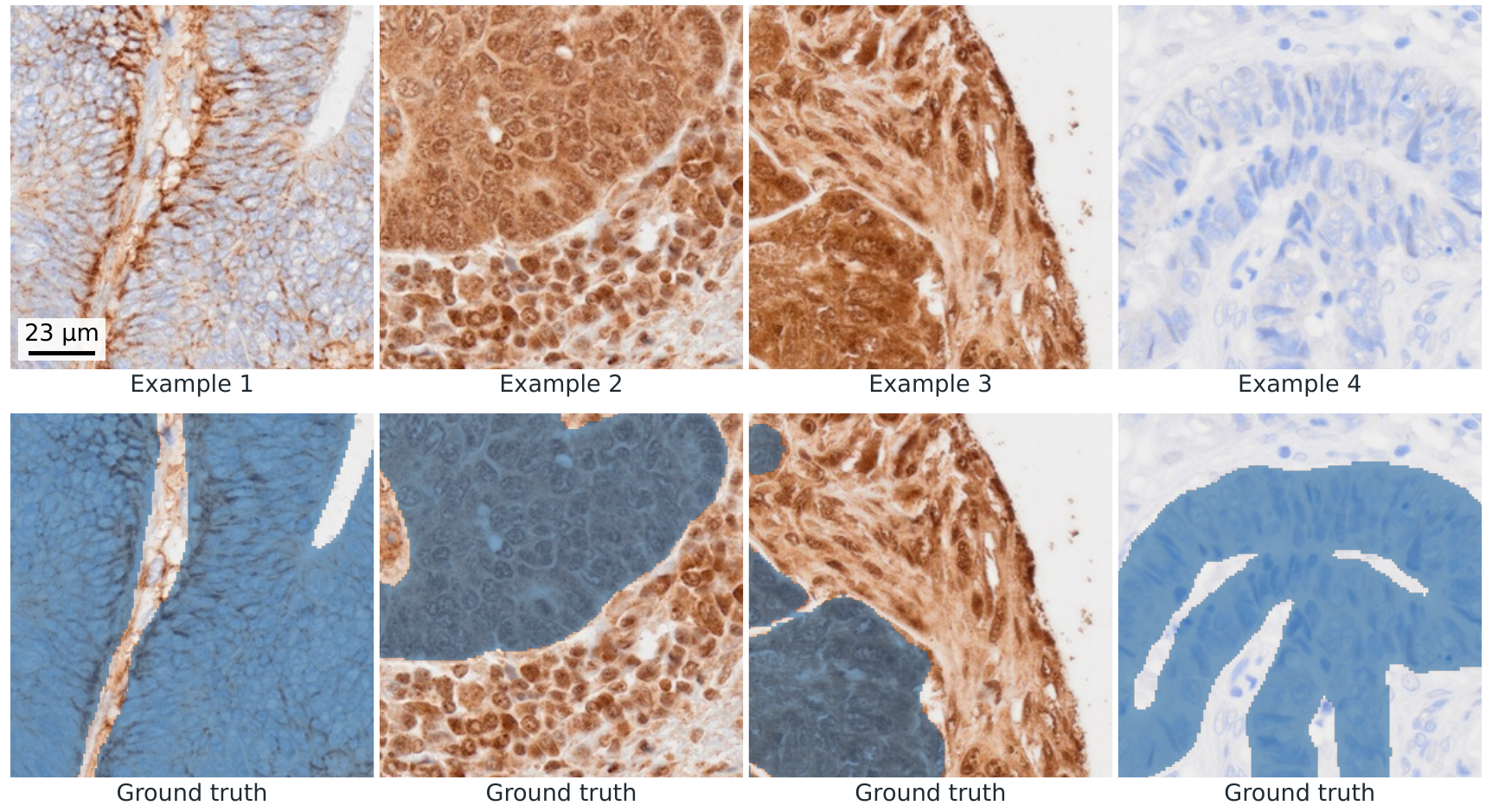}}\par}
\caption{CISH examples, four tiles and their binary reference masks.}\label{fig:example-atlas-cish}
\end{figure}

\clearpage
\item[\dstarget{ftu-hpa}{FTU-HPA}~\hfdataset{wearewaiv/ftu_256_mpp1_nolung}~\splitmanifest{data/in/ftu_256_mpp1_hpa/splits.json}~\backtotable]\hfill\\*
FTU-HPA is a binary segmentation task of functional tissue units (glomeruli, crypts, white pulp, glandular acini) in DAB IHC. From the HuBMAP + HPA ``Hacking the Human Body'' competition we retain only the 370 HPA images (38 donors) of kidney, large intestine, prostate and spleen, dropping lung (due to annotation inconsistencies\footnote{\url{https://www.kaggle.com/competitions/hubmap-organ-segmentation/discussion?sort=undefined&search=lung}}) and the HuBMAP PAS/H\&E images. The 5,360 tiles are resized from 0.4 to 1.0\umpx{}. We report foreground Dice \citep{jain2023ftu}.

\paragraph*{Splits. }We split by donor, stratifying by organ so that all four organs occur in each partition, giving \splitcounts{ftu_256_mpp1_hpa}. Donor identifiers are disjoint. Seven stained-slide identifiers nevertheless occur in both training and test, accounting for 108 of the 958 test tiles. Tissue from different donors can therefore share a staining or acquisition batch. The bootstrap resamples \testunits{ftu_256_mpp1_hpa} test source images. Donor identifiers were unavailable to the resampling procedure.

\textbf{Task:} Semantic segmentation. \textbf{Licence:} CC BY 4.0. \textbf{Source data:} \href{https://www.kaggle.com/competitions/hubmap-organ-segmentation}{source}.

\begin{figure}[tbp]
\setlength{\linewidth}{\textwidth}{\centering\makebox[\linewidth][c]{\includegraphics[width=\linewidth,height=.92\textheight,keepaspectratio]{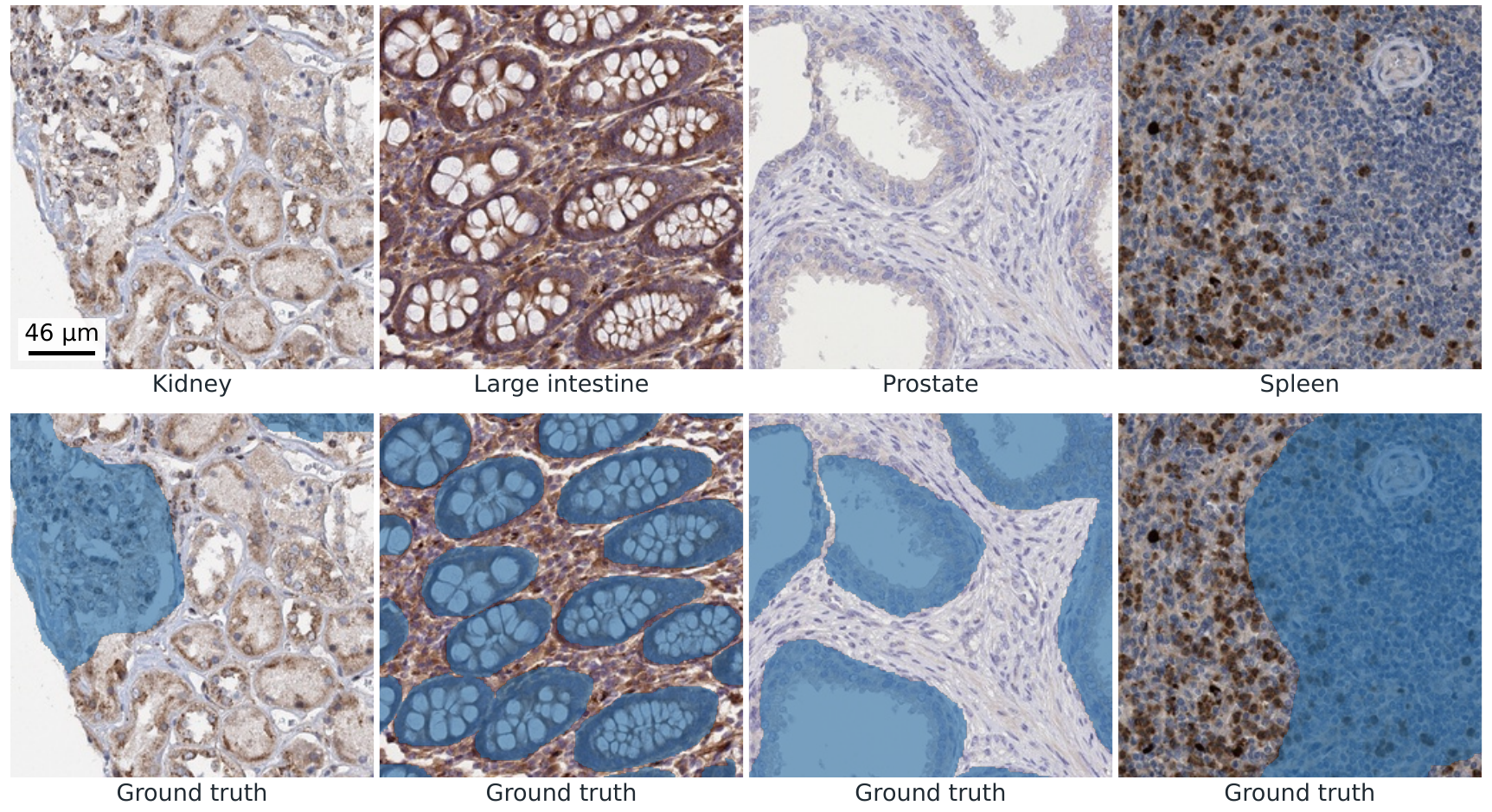}}\par}
\caption{FTU-HPA functional units, with raw tiles above their reference masks.}\label{fig:example-atlas-ftu-hpa}
\end{figure}

\clearpage
\item[\dstarget{precise}{PRECISE}~\hfdataset{wearewaiv/precise_256_20X}~\splitmanifest{data/in/precise_256_20X/splits.json}~\backtotable]\hfill\\*
PRECISE is a four-class tissue segmentation task on HMWCK-AMACR (high-molecular-weight cytokeratin + racemase) IHC of prostate needle biopsies; the paired H\&E sections of the release are not used. The dataset comprises 27 WSIs (37 cores) from 25 patients, scanned on 3DHISTECH Pannoramic 250 and 1000 scanners at 0.1766\umpx{}, and expert pixel annotations in seven classes, with pixels outside the annotated outlines left unlabelled. We merge them into background (unlabelled pixels and artefacts), malignant (tumour together with HGPIN, intraductal carcinoma and atypical intraductal proliferation, which each cover about 0.1\% of tissue in two or three patients), benign gland and stroma. Unannotated tissue is therefore trained and scored as background: the tissue filter keeps 107 tiles whose mask is entirely unlabelled (36 of them in the test set). The 11,565 tiles are resized to 0.5\umpx{}. We report Dice averaged over the three foreground classes, each pooled over the test set \citep{calapaqui2026precise}.

\paragraph*{Splits. }We group all biopsy cores and tiles from a patient, stratifying by diagnosis and scanner, for a single patient-disjoint split of \splitcounts{precise_256_20X}. Patients contribute unevenly to the test set. One supplies 52.1\% of the malignant pixels, and one benign patient supplies 79.1\% of the benign-gland pixels and 53.4\% of the stroma pixels. The bootstrap resamples \testunits{precise_256_20X} test patients.

\textbf{Task:} Semantic segmentation. \textbf{Licence:} CC BY 4.0. \textbf{Source data:} \href{https://doi.org/10.5281/zenodo.20721779}{DOI}.

\begin{figure}[tbp]
\setlength{\linewidth}{\textwidth}{\centering\makebox[\linewidth][c]{\includegraphics[width=\linewidth,height=.42\textheight,keepaspectratio]{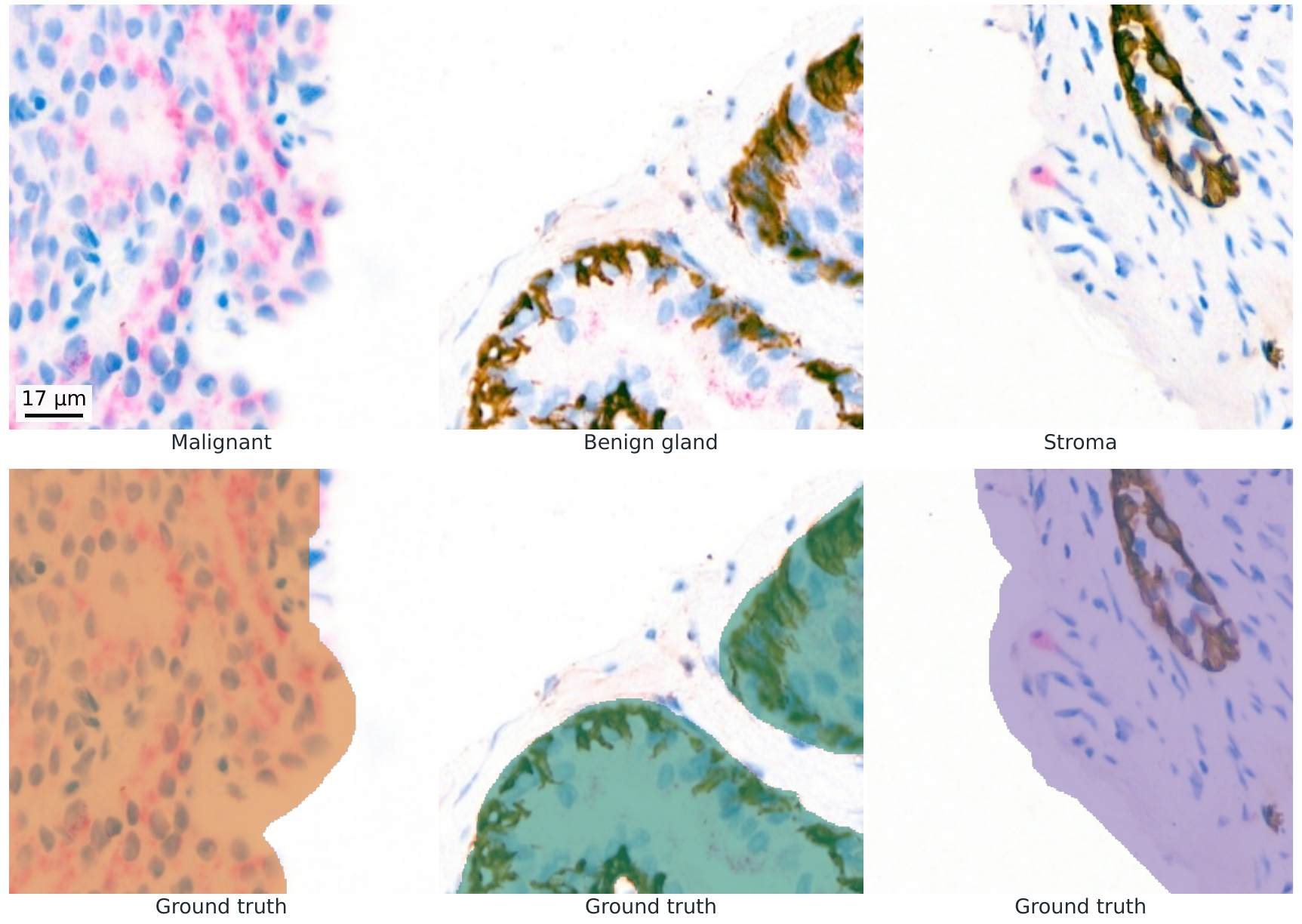}}\par}
\caption{PRECISE malignant, benign-gland and stromal examples with reference masks.}\label{fig:example-atlas-precise}
\end{figure}

\clearpage
\item[\dstarget{lynsec}{LyNSeC}~\hfdataset{wearewaiv/lynsec_256_20X}~\splitmanifest{data/in/lynsec_256_20X/splits.json}~\backtotable]\hfill\\*
LyNSeC is a nuclei instance segmentation and marker classification task on IHC of diffuse large B-cell lymphoma. It comprises 379 source images from four cases, covering CD3, Ki-67 and ERG. Two trained students traced 87,316 nuclei; of the 86,995 that remain after preprocessing, 44.8\% are marker-positive. Each 512\ensuremath{\times}512\,px frame is downsampled to one 256\ensuremath{\times}256\,px tile at a nominal 0.5\umpx{}. We report mean panoptic quality (mPQ) over the two classes \citep{naji2024holynet}.

\paragraph*{Splits. }We assign consecutive blocks of 12 source images in acquisition order, stratified by marker family and proportion of marker-positive nuclei. Splitting individual images would have put 93\% of test images immediately next to a training image. We exclude 17 boundary images so no held-out image immediately neighbours a training image, leaving \splitcounts{lynsec_256_20X}. The release supplies no case identifier per image, so the split does not establish generalisation to new cases. The bootstrap resamples the \testunits{lynsec_256_20X} held-out acquisition blocks.

\textbf{Task:} Instance segmentation. \textbf{Licence:} CC BY 4.0. \textbf{Source data:} \href{https://doi.org/10.5281/zenodo.8065174}{DOI}.

\begin{figure}[tbp]
\setlength{\linewidth}{\textwidth}{\centering\makebox[\linewidth][c]{\includegraphics[width=\linewidth,height=.92\textheight,keepaspectratio]{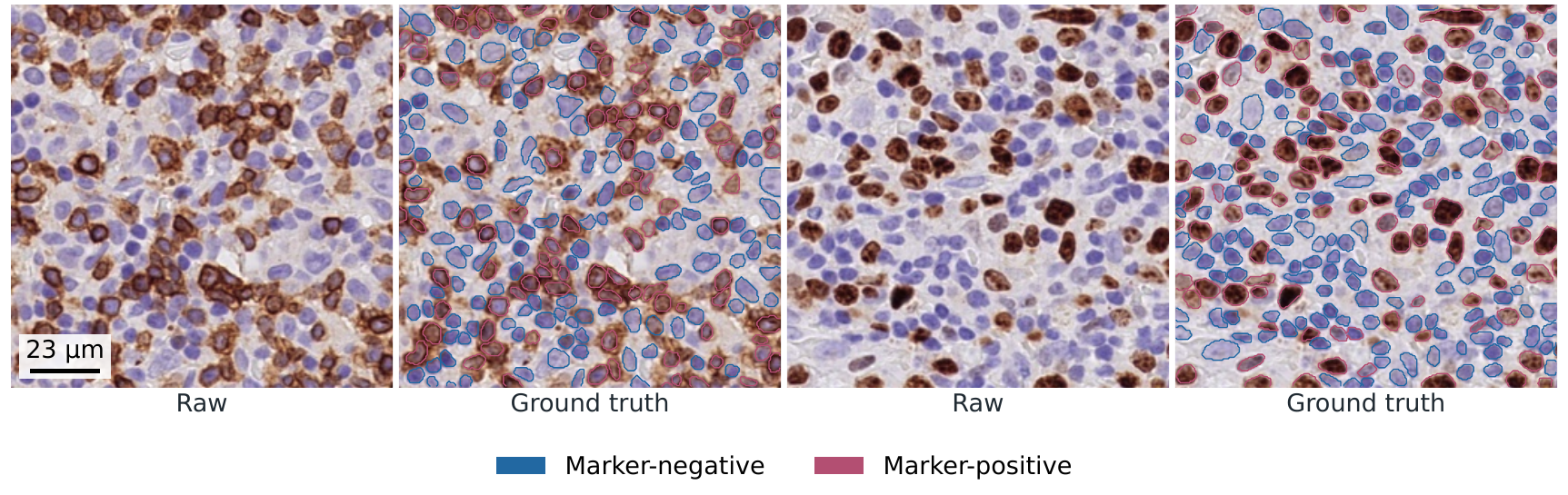}}\par}
\caption{LyNSeC: raw tiles alternate with class-coloured reference instance outlines.}\label{fig:example-atlas-lynsec}
\end{figure}

\clearpage
\item[\dstarget{deepliif}{DeepLIIF}~\hfdataset{wearewaiv/deepliif_256_20X}~\splitmanifest{data/in/deepliif_256_20X/splits.json}~\backtotable]\hfill\\*
DeepLIIF is a nuclei instance segmentation task with Ki-67-positive/negative classification on lung and bladder IHC. Ground-truth masks are automatically derived from co-registered multiplex immunofluorescence (DAPI, LAP2$\beta$, Ki-67) of the same section rather than drawn by hand; instances are reconstructed from the semantic mask by connected components. Each 512\ensuremath{\times}512\,px frame is downsampled to one 256\ensuremath{\times}256\,px tile at a nominal 0.5\umpx{}; the 1,060 tiles contain 111,191 labelled instances (35,169 positive / 76,022 negative). We report mPQ \citep{ghahremani2022deepliif}.

\paragraph*{Splits. }A source region is a larger area of a slide identified by its coordinates. It contains several image crops and can include augmented versions of the same crop. We retain the authors' test folder as deposited on Zenodo, which holds 394 of the 598 test images their paper reports. Every source region in their validation folder also occurs in training, so we pool their training and validation images and reassign whole regions, stratified by organ. This gives \splitcounts{deepliif_256_20X}. The partitions have distinct regions drawn from the same two source slides. Patient identifiers are unavailable. The bootstrap resamples \testunits{deepliif_256_20X} test source regions from the two slides.

\textbf{Task:} Instance segmentation. \textbf{Licence:} CC BY 4.0, the licence of the DeepLIIF release. \textbf{Source data:} \href{https://zenodo.org/records/4751737}{Zenodo}; code on \href{https://github.com/nadeemlab/DeepLIIF}{GitHub}.

\begin{figure}[tbp]
\setlength{\linewidth}{\textwidth}{\centering\makebox[\linewidth][c]{\includegraphics[width=\linewidth,height=.92\textheight,keepaspectratio]{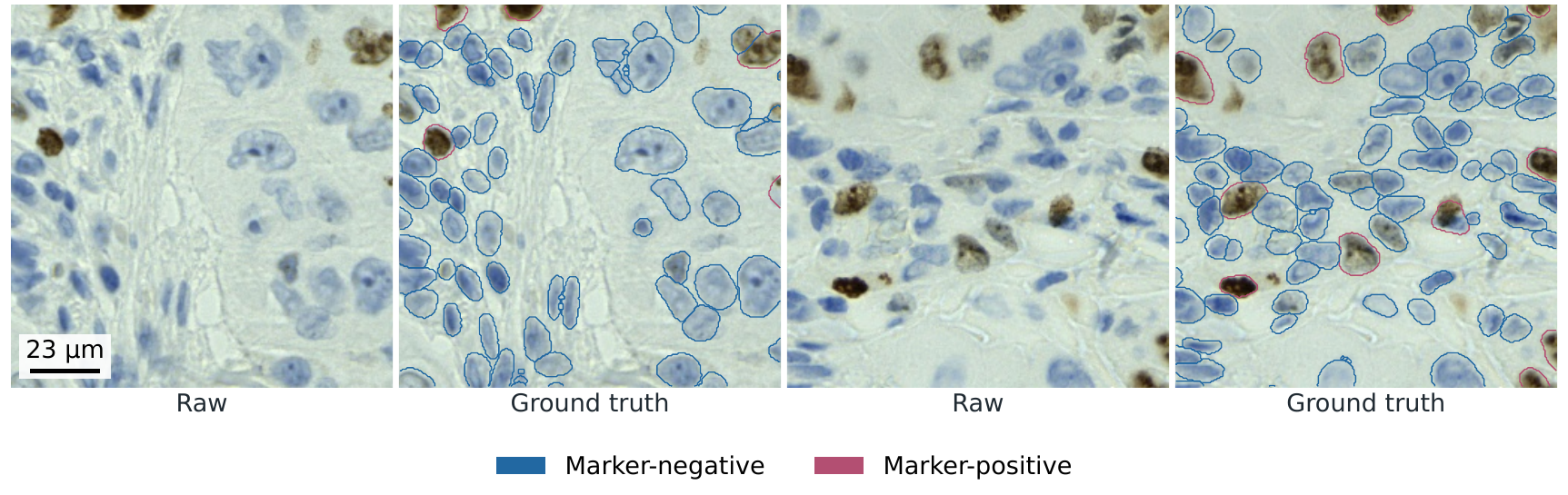}}\par}
\caption{DeepLIIF: raw tiles alternate with class-coloured reference instance outlines.}\label{fig:example-atlas-deepliif}
\end{figure}

\clearpage
\item[\dstarget{bc-deepliif}{BC-DeepLIIF}~\hfdataset{wearewaiv/deepliif_bc_256_20X}~\splitmanifest{data/in/deepliif_bc_256_20X/splits.json}~\backtotable]\hfill\\*
BC-DeepLIIF uses 41 breast-carcinoma Ki-67 IHC images (640\ensuremath{\times}640\,px), released by DeepLIIF's authors with their annotations in Zenodo record 4751737. The tiles contain 63,483 labelled cells (17,954 positive and 45,529 negative). We report mPQ \citep{ghahremani2021deepliif_data,ghahremani2022deepliif}.

\paragraph*{Splits. }We use BC-DeepLIIF only to test heads trained on lung and bladder DeepLIIF. The external set contains \splitcounts{deepliif_bc_256_20X}. Each source image contributes 11 crop or flip variants. All variants are scored, and the confidence interval resamples the \testunits{deepliif_bc_256_20X} source images to keep related tiles together. Independent patients cannot be counted from these identifiers.

\textbf{Task:} Instance segmentation. \textbf{Licence:} CC BY 4.0, the licence of the DeepLIIF release. \textbf{Source data:} \href{https://zenodo.org/records/4751737}{Zenodo}; code on \href{https://github.com/nadeemlab/DeepLIIF}{GitHub}.

\begin{figure}[tbp]
\setlength{\linewidth}{\textwidth}{\centering\makebox[\linewidth][c]{\includegraphics[width=\linewidth,height=.92\textheight,keepaspectratio]{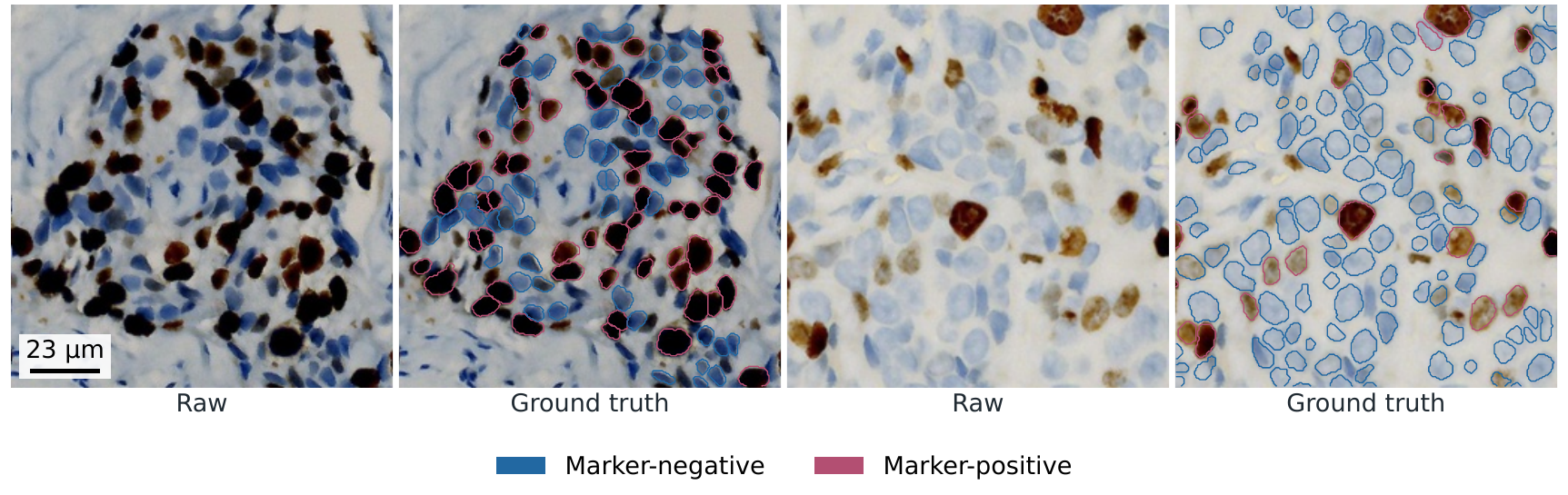}}\par}
\caption{BC-DeepLIIF (external test set): raw tiles alternate with class-coloured reference instance outlines.}\label{fig:example-atlas-bc-deepliif}
\end{figure}

\clearpage
\item[\dstarget{endonuke}{EndoNuke}~\hfdataset{wearewaiv/endonuke}~\splitmanifest{data/in/endonuke/splits.json}~\backtotable]\hfill\\*
EndoNuke is a nucleus detection and classification task over two scored classes, stroma and epithelium, on oestrogen- and progesterone-receptor IHC of endometrium. The 1,780 tiles from 12 cases, scanned on a Leica Aperio AT2, carry 215,586 point-annotated nuclei (175,276 stroma / 38,536 epithelium); the 0.8\% labelled ``other'' is ignored. Each tile is a fixed 100\ensuremath{\times}100\um{} field normalised to 200\ensuremath{\times}200\,px, giving exactly 0.5\umpx{}. Detections are matched within 2.8\um{}, the authors' measured mean nucleus radius. We report mean per-class F1 (mF1) for each model \citep{naumov2022endonuke}.

\paragraph*{Splits. }We assign whole cases, giving \splitcounts{endonuke}. Case identifiers never cross partitions, but their correspondence to individual patients is unverified. We chose validation cases 7 and 2 to approximate the test set's nucleus-class proportions. The bootstrap resamples \testunits{endonuke} individual test tiles. The prediction records used for resampling lack case identifiers.

\textbf{Task:} Cell detection. \textbf{Licence:} CC BY 4.0. \textbf{Source data:} \href{https://endonuke.ispras.ru/}{source}.

\begin{figure}[tbp]
\setlength{\linewidth}{\textwidth}{\centering\makebox[\linewidth][c]{\includegraphics[width=\linewidth,height=.92\textheight,keepaspectratio]{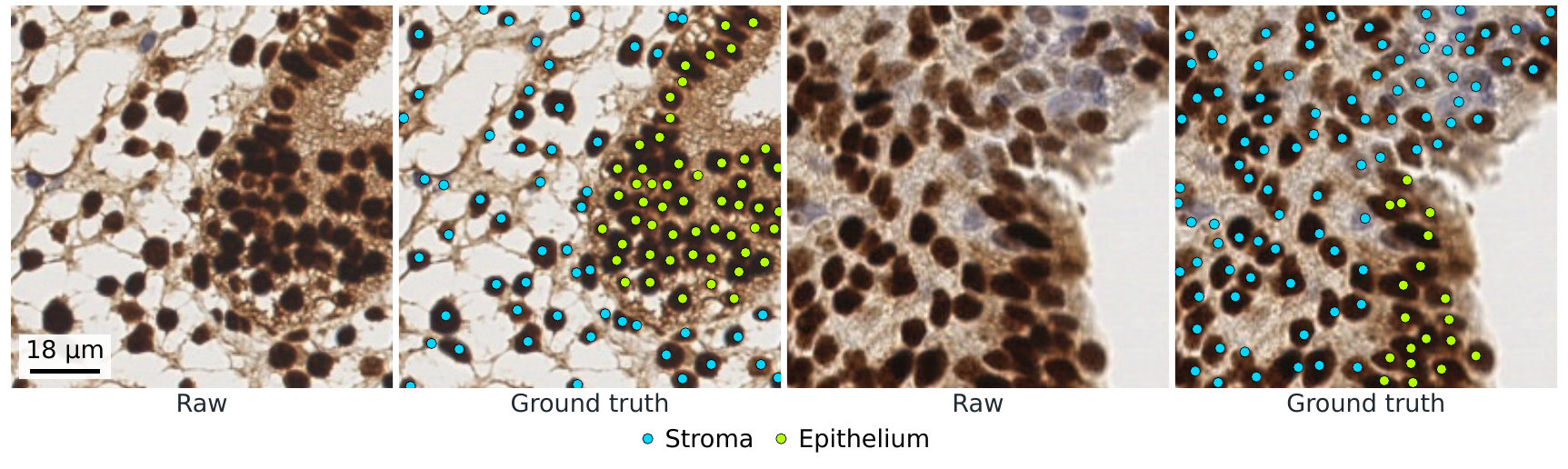}}\par}
\caption{EndoNuke: raw tiles and reference nucleus centres.}\label{fig:example-atlas-endonuke}
\end{figure}

\clearpage
\item[\dstarget{rumc-nuclei}{RUMC-Nuclei}~\hfdataset{wearewaiv/rumc_nuclei}~\splitmanifest{data/in/rumc_nuclei/splits.json}~\backtotable]\hfill\\*
RUMC-Nuclei is a single-class nucleus detection task on PD-L1 IHC of NSCLC from the IGNITE release. Its 135 ROIs from 52 patients span two centres (Radboud UMC, Sacro Cuore Don Calabria) and three scanners (3DHISTECH Pannoramic 250 Flash II, 85 ROIs; 3DHISTECH Pannoramic 1000, 45; Roche Ventana iScan HT, 5), with 83,498 point-annotated nuclei and a reader-reader F1 of 0.87. The 2,010 tiles are at a measured 0.4851\umpx{}. Detections are matched within 4.0\um{}. We report F1 \citep{spronck2025ignite}.

\paragraph*{Splits. }We retain the official patient test set and split the remaining patients 80/20 for training and validation, giving \splitcounts{rumc_nuclei}. All ROIs and tiles from a patient stay together. All 10 test patients also appear in the RUMC-PDL1 test set, so results for the two tasks are correlated. The bootstrap resamples \testunits{rumc_nuclei} test patients.

\textbf{Task:} Cell detection. \textbf{Licence:} CC BY-NC-SA 4.0. \textbf{Source data:} \href{https://doi.org/10.5281/zenodo.15674785}{DOI}.

\begin{figure}[tbp]
\setlength{\linewidth}{\textwidth}{\centering\makebox[\linewidth][c]{\includegraphics[width=\linewidth,height=.92\textheight,keepaspectratio]{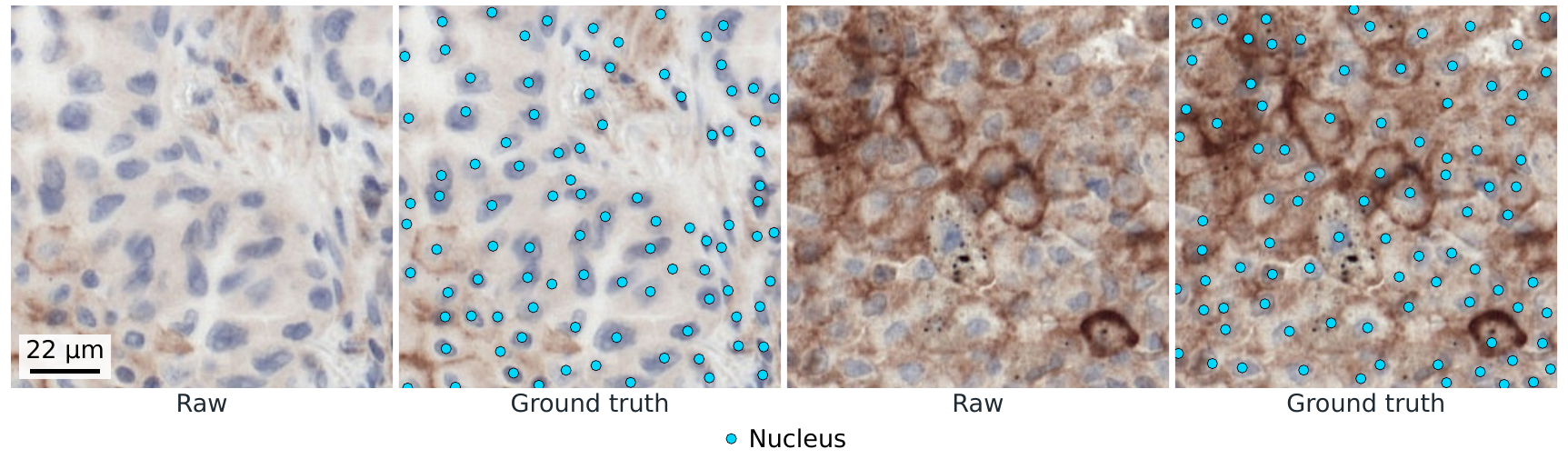}}\par}
\caption{RUMC-Nuclei: raw tiles and reference nucleus centres.}\label{fig:example-atlas-rumc-nuclei}
\end{figure}

\clearpage
\item[\dstarget{rumc-pdl1}{RUMC-PDL1}~\hfdataset{wearewaiv/rumc_pdl1}~\splitmanifest{data/in/rumc_pdl1/splits.json}~\backtotable]\hfill\\*
RUMC-PDL1 draws on the same release for a three-class task: PD-L1-negative tumour, PD-L1-positive tumour and non-tumour cells. It comprises 344 ROIs from 75 patients across the same two centres and three scanners (3DHISTECH Pannoramic 250 Flash II, 146 ROIs; Roche Ventana iScan HT, 125; 3DHISTECH Pannoramic 1000, 73), with 845,501 point-annotated cells. Training and validation annotations are AI-assisted, whereas the test set was annotated manually; reader-reader F1 averages 0.70 (0.62 between Radboud UMC readers, 0.75 between Sacro Cuore Don Calabria readers), which gives a reference for reading the reported mF1. The 18,218 tiles are at a measured 0.478\umpx{}. Detections are matched within 10.0\um{}. We report mF1 \citep{spronck2025ignite}.

\paragraph*{Splits. }We retain the official patient test set and split the remaining patients 80/20 for training and validation, giving \splitcounts{rumc_pdl1}. No patient crosses partitions within the task. Ten of the 21 test patients also contribute to the RUMC-Nuclei test set. The bootstrap resamples \testunits{rumc_pdl1} test patients.

\textbf{Task:} Cell detection. \textbf{Licence:} CC BY-NC-SA 4.0. \textbf{Source data:} \href{https://doi.org/10.5281/zenodo.15674785}{DOI}.

\begin{figure}[tbp]
\setlength{\linewidth}{\textwidth}{\centering\makebox[\linewidth][c]{\includegraphics[width=\linewidth,height=.92\textheight,keepaspectratio]{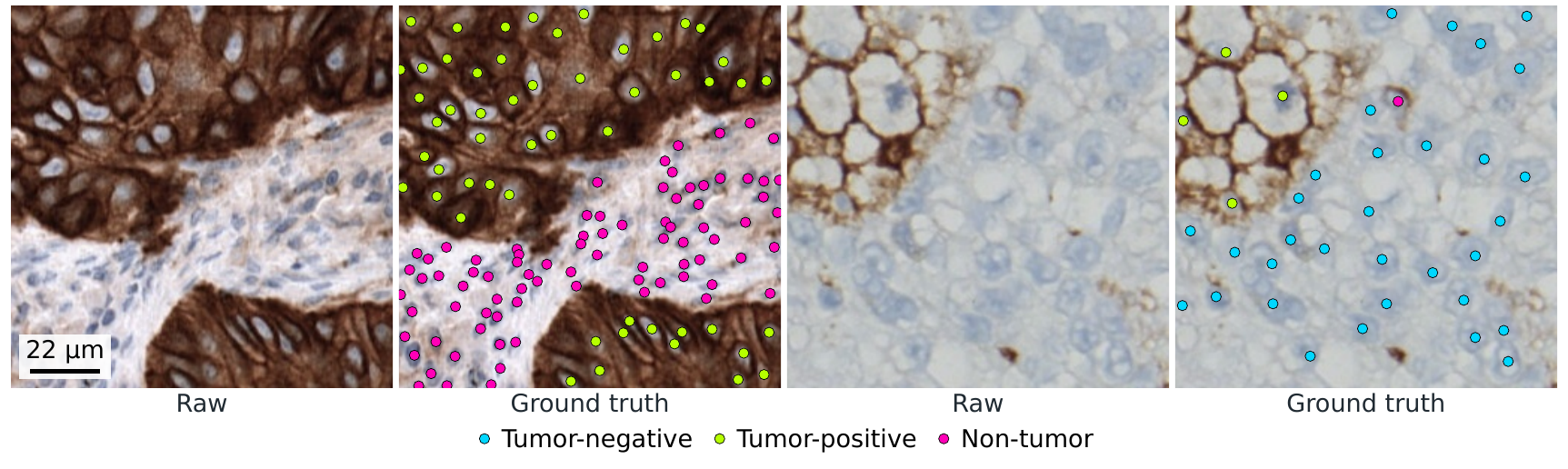}}\par}
\caption{RUMC-PDL1: raw tiles and reference cell centres.}\label{fig:example-atlas-rumc-pdl1}
\end{figure}

\clearpage
\item[\dstarget{pan-tumor}{Pan-Tumor}~\hfdataset{wearewaiv/pan_tumor_tlymph}~\splitmanifest{data/in/pan_tumor_tlymph/splits.json}~\backtotable]\hfill\\*
Pan-Tumor T-Lymphocyte is a three-class cell detection task: CD3-positive immune cells, tumour cells and other cells. The dataset comprises one ROI of about 0.5\ensuremath{\times}0.5\,mm (2,215\,px square, about 0.26\,mm\textsuperscript{2}) from each of 92 CD3 IHC WSIs (clone SP7) across head and neck squamous cell carcinoma, NSCLC, triple-negative breast cancer and gastric cancer (32 / 20 / 20 / 20), scanned on a Hamamatsu NanoZoomer 2.0-HT at 0.23\umpx{}, with 111,720 labelled cells. The 5,888 tiles are processed at their native 0.23\umpx{}. A fourth label, ``diverse'', marks cells that the three consensus raters agreed were present but whose type they did not agree on; it occurs only in the test ROIs (1,980 of 23,989 test points, 8.3\%) and is an ignore region: predictions within the match radius of such a cell are discarded rather than scored. Detections are matched within 4.0\um{}. We report mF1 \citep{wilm2023pantumor,wilm2023pantumordata}.

\paragraph*{Splits. }We hold out the 20 ROIs annotated by consensus of three pathologists (five per indication) and divide the remaining semi-automatically labelled ROIs between training and validation. There is one ROI per slide and 64 tiles per ROI, giving \splitcounts{pan_tumor_tlymph}. Slides are disjoint, although the release lacks patient identifiers. The annotation procedure also differs between training and test. The bootstrap resamples \testunits{pan_tumor_tlymph} test ROIs, one per slide.

\textbf{Task:} Cell detection. \textbf{Licence:} CC BY-NC 4.0. \textbf{Source data:} \href{https://zenodo.org/records/7500843}{Zenodo}.

\begin{figure}[tbp]
\setlength{\linewidth}{\textwidth}{\centering\makebox[\linewidth][c]{\includegraphics[width=\linewidth,height=.92\textheight,keepaspectratio]{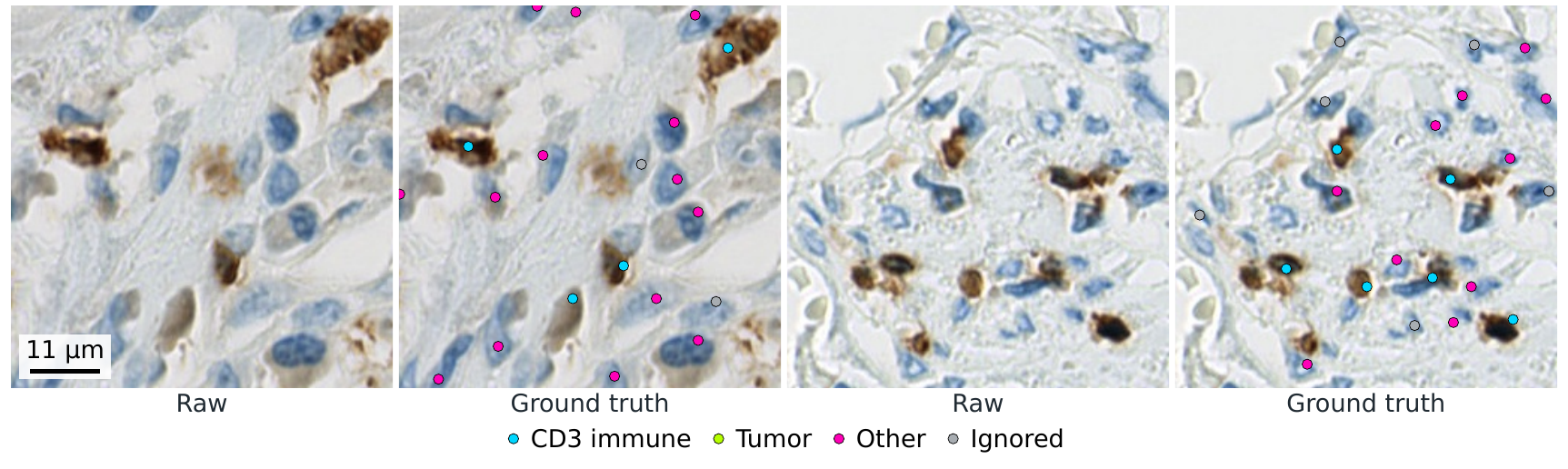}}\par}
\caption{Pan-Tumor: raw tiles and reference cell centres.}\label{fig:example-atlas-pantumor}
\end{figure}

\clearpage
\item[\dstarget{patherea}{Patherea}~\hfdataset{wearewaiv/patherea}~\splitmanifest{data/in/patherea/splits.json}~\backtotable]\hfill\\*
Patherea is a three-class cell detection task on Ki-67 IHC: Ki-67-positive tumour cells, Ki-67-negative tumour cells and other cells (the release's other-positive, other-negative and normal cells merged: the first is 1.3\% of all cells and its two annotators agree on it at F1 0.21, so on its own it would measure annotation noise). The dataset comprises 7,834 tiles of 224\ensuremath{\times}224\,px cut inside pathologist-drawn ROIs of Ki-67 WSIs from 29 breast carcinomas (1,330 tiles, labelled independently by two pathologists) and 40 neuroendocrine tumours (20 laryngeal, pharyngeal and lung, 3,657 tiles; 20 gastrointestinal, 2,847 tiles), scanned on a Hamamatsu NanoZoomer S360 at 40\ensuremath{\times}, with 132,811 labelled cells (32,037 Ki-67-positive tumour, 76,595 Ki-67-negative tumour, 24,179 other; 17 per tile on average, 56 at most). The source publishes no microns per pixel; the scanner's nominal 0.23\umpx{} serves only to express the authors' 16\,px matching radius as 3.68\um{}, and tiles are read at their native 224\,px. We report mF1 \citep{stepec2024patherea,stepec2024pathereadata}.

\paragraph*{Splits. }We use the release's fold 1 for testing and hold out whole training cases for validation within each tumour subset, giving \splitcounts{patherea}. All tiles from a case stay together. The release does not establish whether separate cases can belong to the same patient. The bootstrap resamples \testunits{patherea} test cases, assuming one patient per case.

\textbf{Task:} Cell detection. \textbf{Licence:} CC BY-NC 4.0. \textbf{Source data:} \href{https://huggingface.co/datasets/ds2268/patherea}{Hugging Face}.

\begin{figure}[tbp]
\setlength{\linewidth}{\textwidth}{\centering\makebox[\linewidth][c]{\includegraphics[width=\linewidth,height=.92\textheight,keepaspectratio]{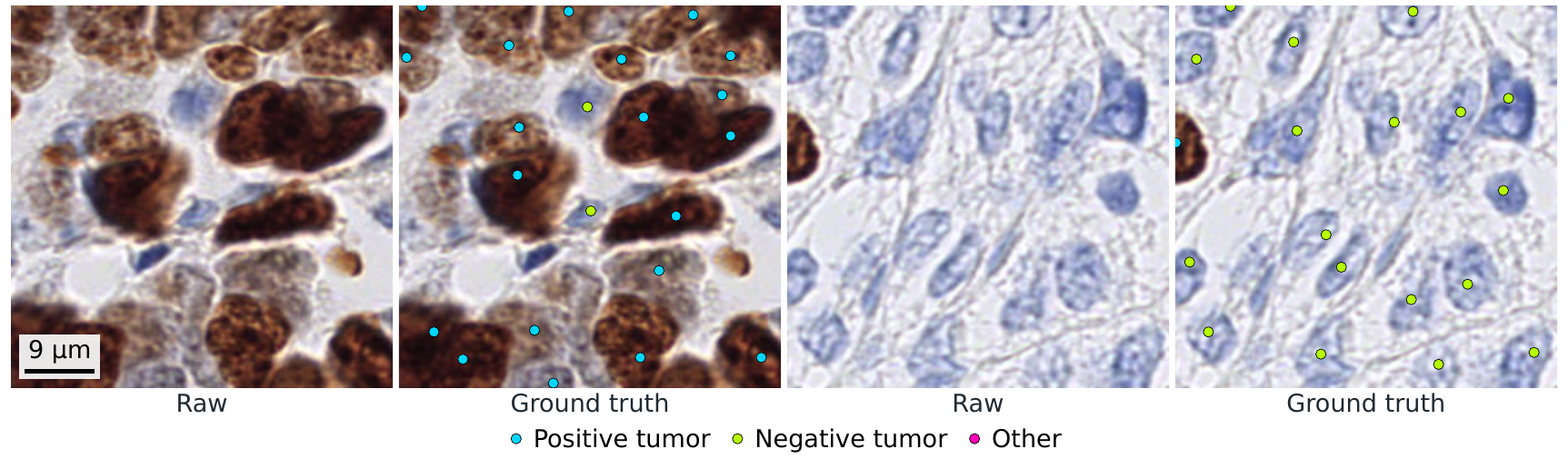}}\par}
\caption{Patherea: raw tiles and reference nucleus centres.}\label{fig:example-atlas-patherea}
\end{figure}

\clearpage
\item[\dstarget{adel}{ADEL}~\hfdataset{wearewaiv/adel-her2}~\splitmanifest{data/in/adel/splits_nested.json}~\backtotable]\hfill\\*
ADEL is a slide-level HER2 scoring task over the four ordinal classes (0/1+/2+/3+). The dataset comprises 416 HER2 IHC breast cancer WSIs (137 / 101 / 75 / 103 per class) from two Kazakhstani oncology centres, stained with the 4B5 clone and scanned on a KFB PRO 120 at 40\ensuremath{\times}, yielding 175,064 tiles at a nominal 0.5\umpx{}. We report quadratic-weighted kappa \citep{dunenova2025adel}.

\paragraph*{Splits. }We use nested cross-validation with five outer folds and four inner splits, grouping by slide and stratifying on HER2 score. Each training / validation / test partition contains \splitcounts{adel}. All tiles of a slide stay together. The release lacks patient identifiers, so different slides from one patient could enter different partitions. The bootstrap resamples \testunits{adel} slides across the five outer test folds.

\textbf{Task:} Slide classification. \textbf{Licence:} CC BY 4.0. \textbf{Source data:} \href{https://zenodo.org/records/15872690}{Zenodo}.

\begin{figure}[tbp]
\setlength{\linewidth}{\textwidth}{\centering\makebox[\linewidth][c]{\includegraphics[width=\linewidth,height=.92\textheight,keepaspectratio]{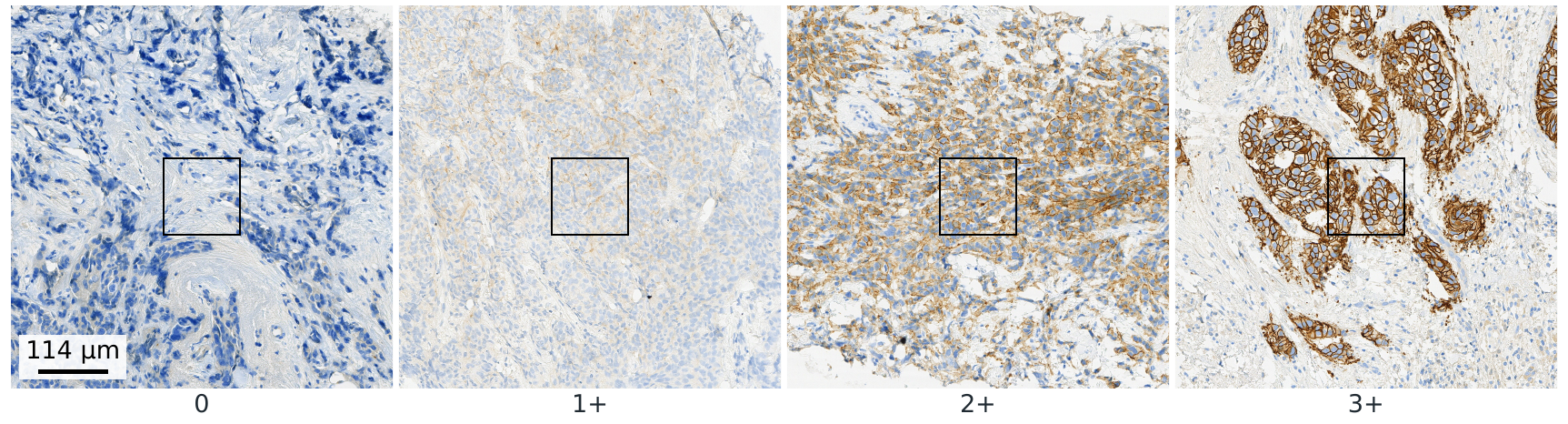}}\par}
\caption{ADEL: 5$\times$5 tile neighbourhoods from slides of each HER2 score, with their centres outlined.}\label{fig:example-atlas-adel}
\end{figure}

\clearpage
\item[\dstarget{impress-pcr}{IMPRESS-pCR}~\hfdataset{wearewaiv/impress_her2}~\splitmanifest{data/in/impress_her2/splits_pcr_nested.json}~\backtotable]\hfill\\*
IMPRESS-pCR is a patient-level binary task predicting pathological complete response to neoadjuvant chemotherapy from PD-L1/CD163/CD8 triplex IHC WSIs. The dataset is the HER2-positive arm of the IMPRESS study: 61 of its 62 breast cancer patients, one IHC slide each at 0.4934\umpx{}, of which 23 show residual disease and 38 pCR. The files use Aperio .svs format but the scanner model is not reported. Each of the 60,145 tiles is a 253-pixel read (about 125\um{} of tissue) resized to 256 pixels, i.e. \ensuremath{\sim}0.488\umpx{}. We report AUROC \citep{huang2023impress}.

\paragraph*{Splits. }We stratify five outer folds and four inner splits by pCR status, giving \splitcounts{impress_her2_pcr} per split. Each patient contributes one slide. Patients are disjoint within each split. The bootstrap resamples \testunits{impress_her2_pcr} patients across the five outer test folds.

\textbf{Task:} Slide classification. \textbf{Licence:} not established. \textbf{Source data:} \href{https://tinyurl.com/IMPRESS-DATA}{authors' link}.

\begin{figure}[tbp]
\setlength{\linewidth}{\textwidth}{\centering\makebox[\linewidth][c]{\includegraphics[width=\linewidth,height=.92\textheight,keepaspectratio]{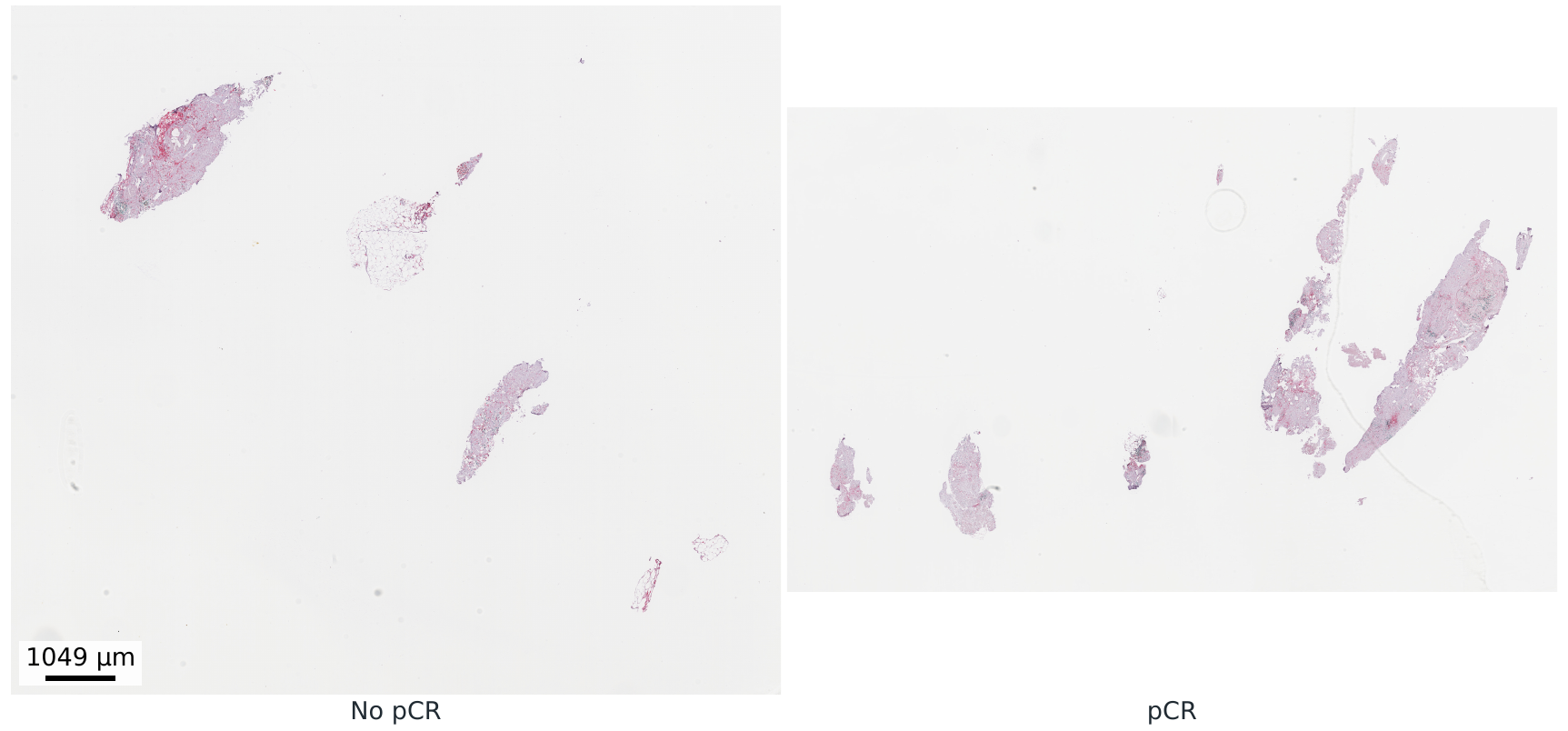}}\par}
\caption{IMPRESS-pCR: whole-slide overviews of cases without and with pathological complete response (pCR).}\label{fig:example-atlas-impress-pcr}
\end{figure}

\clearpage
\item[\dstarget{hancock}{HANCOCK}~\hfdataset{wearewaiv/hancock}~\splitmanifest{data/in/hancock/splits.json}~\backtotable]\hfill\\*
HANCOCK is a patient-level binary task predicting tumour recurrence within three years from PD-L1 IHC TMA cores of head and neck cancer. Of the 722 patients (1,442 cores scanned on a 3DHISTECH Pannoramic 1000, 199,997 tiles at 0.5\umpx{}) from a single centre (Erlangen), 460 carry a defined three-year label: 136 recurrences within three years and 324 recurrence-free patients with at least three years of follow-up. The other 262 are excluded: 235 without recurrence whose follow-up ends before three years, and 27 who recurred after three years (3 of them in the test partition). The latter were recurrence-free at the three-year landmark but are excluded rather than counted negative, which likely removes some of the harder negatives. We report AUROC \citep{doerrich2025hancock}.

\paragraph*{Splits. }We retain the official patient test set and reserve a stratified 20\% of the official training patients for validation. After restricting to patients with a defined three-year label, the split contains \splitcounts{hancock}. All cores from a patient stay in the same partition. A TMA slide can contain cores from several patients. The bootstrap resamples \testunits{hancock} test patients with a three-year recurrence label.

\textbf{Task:} Slide classification. \textbf{Licence:} CC BY 4.0. \textbf{Source data:} \href{https://hancock.research.fau.eu}{FAU portal}.

\begin{figure}[tbp]
\setlength{\linewidth}{\textwidth}{\centering\makebox[\linewidth][c]{\includegraphics[width=\linewidth,height=.92\textheight,keepaspectratio]{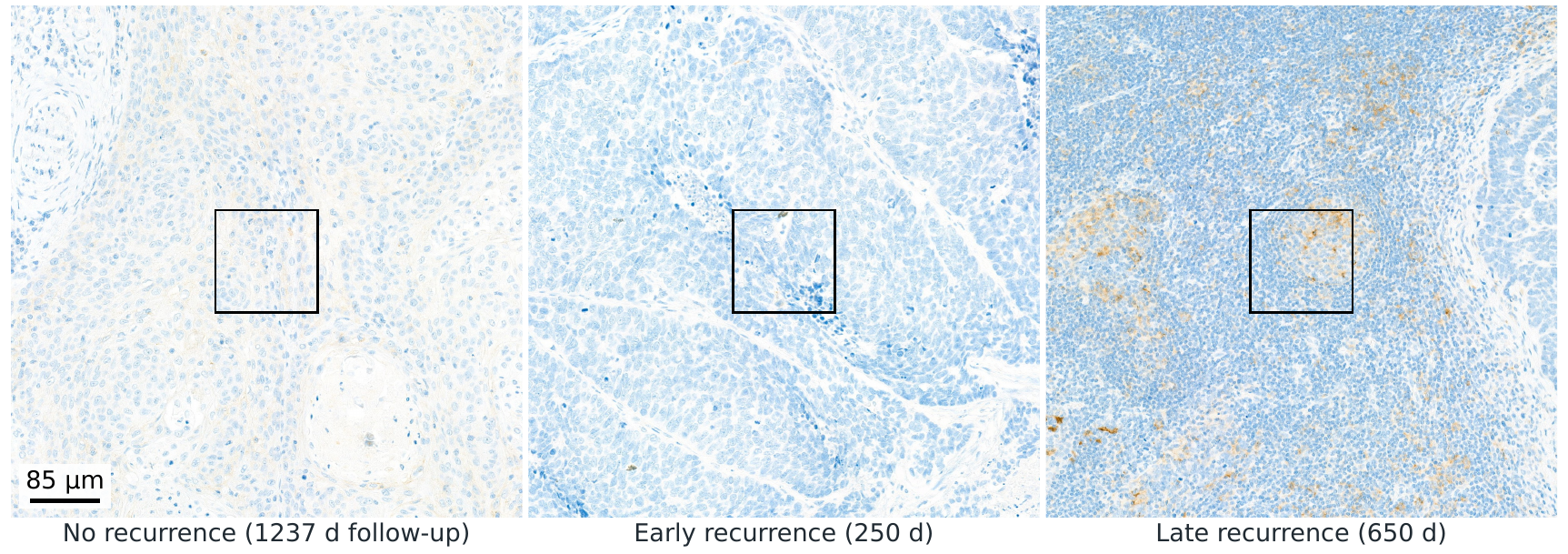}}\par}
\caption{HANCOCK: 5$\times$5 tile neighbourhoods with their centres outlined; labels give each patient's recurrence status.}\label{fig:example-atlas-hancock}
\end{figure}

\clearpage
\item[\dstarget{her2match}{HER2match}~\hfdataset{wearewaiv/her2match}~\splitmanifest{data/in/her2match/splits.json}~\backtotable]\hfill\\*
HER2match is an external test of HER2 scoring. It comprises 17 HER2 IHC breast cancer WSIs (6 / 4 / 3 / 4 per class) of the HER2match dataset from the Netherlands Cancer Institute \citep{klockner2025her2match}, scanned on a 3DHISTECH Pannoramic 1000 at 40\ensuremath{\times} as the Zenodo deposit reports, and therefore shares neither site nor scanner vendor with ADEL. The external test comprises \splitcounts{her2match}; the linked manifest records the source's 6 / 6 / 5 partition, which the benchmark does not use. The 12,943 tiles are read at a nominal 0.5\umpx{}. We report quadratic-weighted kappa \citep{klockner2025her2match}.

\paragraph*{Evaluation. }All 60 ADEL heads per model score the HER2match slides. We report mean QWK and a 95\% bootstrap interval from 2,000 replicates resampling slides. The release lacks patient identifiers, so the independence of slides is not established.

\textbf{Task:} Slide classification. \textbf{Licence:} CC BY-NC-SA 4.0. \textbf{Source data:} \href{https://zenodo.org/records/15797050}{Zenodo}.

\begin{figure}[tbp]
\setlength{\linewidth}{\textwidth}{\centering\makebox[\linewidth][c]{\includegraphics[width=\linewidth,height=.92\textheight,keepaspectratio]{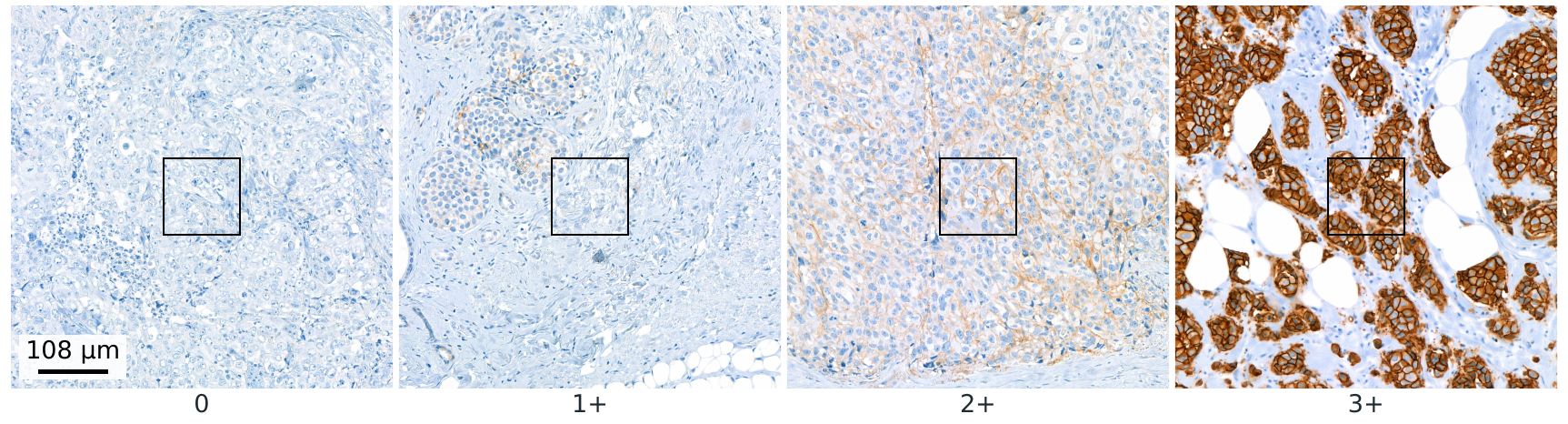}}\par}
\caption{HER2match: 5$\times$5 tile neighbourhoods from slides of each HER2 score, with their centres outlined.}\label{fig:example-atlas-her2match}
\end{figure}

\clearpage
\item[\dstarget{tum-her2-twoscans}{TUM-HER2-TwoScans}~\hfdataset{SchuefflerLab/TUM-HER2-TwoScans}~\backtotable]\hfill\\*
TUM-HER2-TwoScans is a paired external evaluation of HER2 scoring: 200 breast HER2 slides, one per case, with 50 reference cases in each score class (0, 1+, 2+, 3+), each scanned on two devices: a Leica Aperio GT450 DX (40$\times$) and a Leica Aperio AT2 (20$\times$).

\paragraph*{Cohort and acquisition. }We sampled routine breast HER2 slides from the TUM Institute of Pathology (accession years 2024--2026) at random within accession year for each score class, restricted to slides with a single HER2 score in the routine report and at least 3\,mm\textsuperscript{2} of patient tissue; no model output or stain statistic informed the selection. Scores were extracted from the reports by three runs of locally hosted language models (gpt-oss-120b twice, at temperatures 0 and 0.7, and Nemotron 3.5 Super once at temperature 0) and kept only when all three agreed; a manual check of 50 cases found no errors. The routine GT450 scans (0.263\umpx{}, JPEG) date from January 2024 to September 2026. In November 2026 we rescanned the same glass slides on one AT2 (0.503\umpx{}, JPEG 2000) without restaining or recutting, so the two scans differ only by scanner and storage time (median 549 days, up to 1,042).

\paragraph*{Registration and tiles. }Each AT2 scan is registered to its GT450 scan in three steps: an affine fit from SIFT keypoints with RANSAC on 4\umpx{} thumbnails, phase-correlation refinement, and a joint fit of an affine transform, each scanner's periodic stripe distortion and a thin-plate spline to about 1,500 phase-correlated 128-\ensuremath{\mu}m windows at full resolution (median per-slide residual 0.40\um{}; median per-slide 95th percentile 1.47\um{}). Tiles come from a grid of adjacent 112-\ensuremath{\mu}m tiles over the GT450 scan and are kept if they contain at least 60\% tissue, lie inside both scans and are at least 50\um{} from on-slide control tissue and artefacts. Each tile is then aligned to its partner by phase correlation and dropped if its shift deviates by more than 2\um{} from the median of its 5$\times$5 neighbourhood, or if the pair's normalised cross-correlation is below 0.5 or more than 0.2 below its neighbourhood median. Both scans are resampled to 224-pixel tiles at 0.5\umpx{} (JPEG quality 75), giving 2,609,197 tile pairs, 229--38,215 per slide (median 12,642).

\paragraph*{Evaluation. }The 60 ADEL heads score ten paired bags of up to 1,000 tiles per slide at the same locations on both scans. We report the mean QWK across heads for each view, and scanner agreement (the QWK between paired predictions). Reference-QWK intervals use 2{,}000 case draws and agreement intervals 1{,}000 case draws, with the ten bags of a slide resampled together. Models share draws within each metric, but the agreement and performance draws are not paired.

\textbf{Task:} External slide classification. \textbf{Reference:} HER2 grade, four classes. \textbf{Licence:} CC BY-NC-ND 4.0, gated access. \textbf{Source data:} \href{https://huggingface.co/datasets/SchuefflerLab/TUM-HER2-TwoScans}{Hugging Face}.

\begin{description}
\item[\dstarget{her2-scanner-gt450}{TUM-HER2-TwoScans, GT450}~\backtotable] The GT450 scans, the registration reference.
\item[\dstarget{her2-scanner-at2}{TUM-HER2-TwoScans, AT2}~\backtotable] The AT2 scans, with the same bags and case draws.
\end{description}

\begin{figure}[tbp]
\setlength{\linewidth}{\textwidth}{\centering\makebox[\linewidth][c]{\includegraphics[width=\linewidth,height=.92\textheight,keepaspectratio]{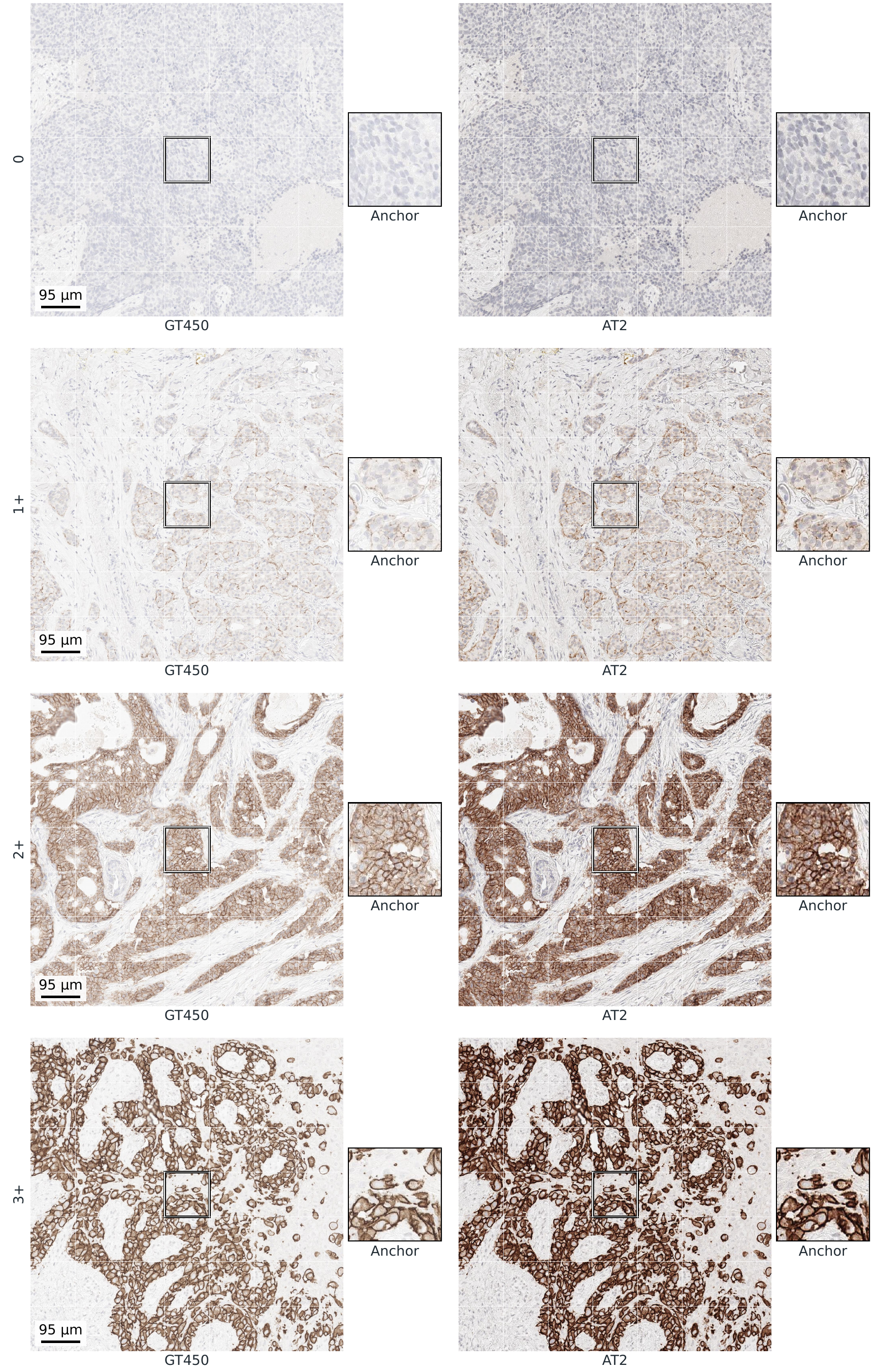}}\par}
\caption{TUM-HER2-TwoScans: 7$\times$7 neighbourhoods of adjacent 224-pixel tiles (0.5\umpx{}) at the same registered positions on the GT450 and AT2 scans, one slide per reference grade. The outlined centre tile (anchor) is enlarged beside each view.}\label{fig:example-atlas-tum-her2-twoscans}
\end{figure}

\clearpage
\item[\dstarget{msk-lung-pdl1}{MSK-Lung-PDL1}~\hfdataset{wearewaiv/msk_lung_pdl1}~\splitmanifest{data/in/msk_lung_pdl1/splits_nested.json}~\backtotable]\hfill\\*
MSK-Lung-PDL1 is a slide-level regression task predicting the PD-L1 TPS (0--100) in advanced NSCLC. The dataset comprises 155 PD-L1 IHC WSIs (clone E1L3N) from 155 patients at Memorial Sloan Kettering, scanned on a Leica Aperio GT450 and tiled at 0.5\umpx{} into 112,076 tiles after manual exclusion of control tissue. TPS is single-reader, takes only 13 distinct values and is zero for 38\% of WSIs. We report Spearman correlation \citep{vanguri2022msklungpdl1}.

\paragraph*{Splits. }We stratify nested cross-validation by tumour proportion score (0, 1--49 and $\geq$50). Each patient contributes one slide and stays in a single partition within each split, giving \splitcounts{msk_lung_pdl1}. The bootstrap resamples \testunits{msk_lung_pdl1} patients across the five outer test folds.

\textbf{Task:} Slide regression. \textbf{Licence:} CC BY 4.0. \textbf{Source data:} \href{https://www.synapse.org/Synapse:syn26642505}{Synapse}.

\begin{figure}[tbp]
\setlength{\linewidth}{\textwidth}{\centering\makebox[\linewidth][c]{\includegraphics[width=\linewidth,height=.92\textheight,keepaspectratio]{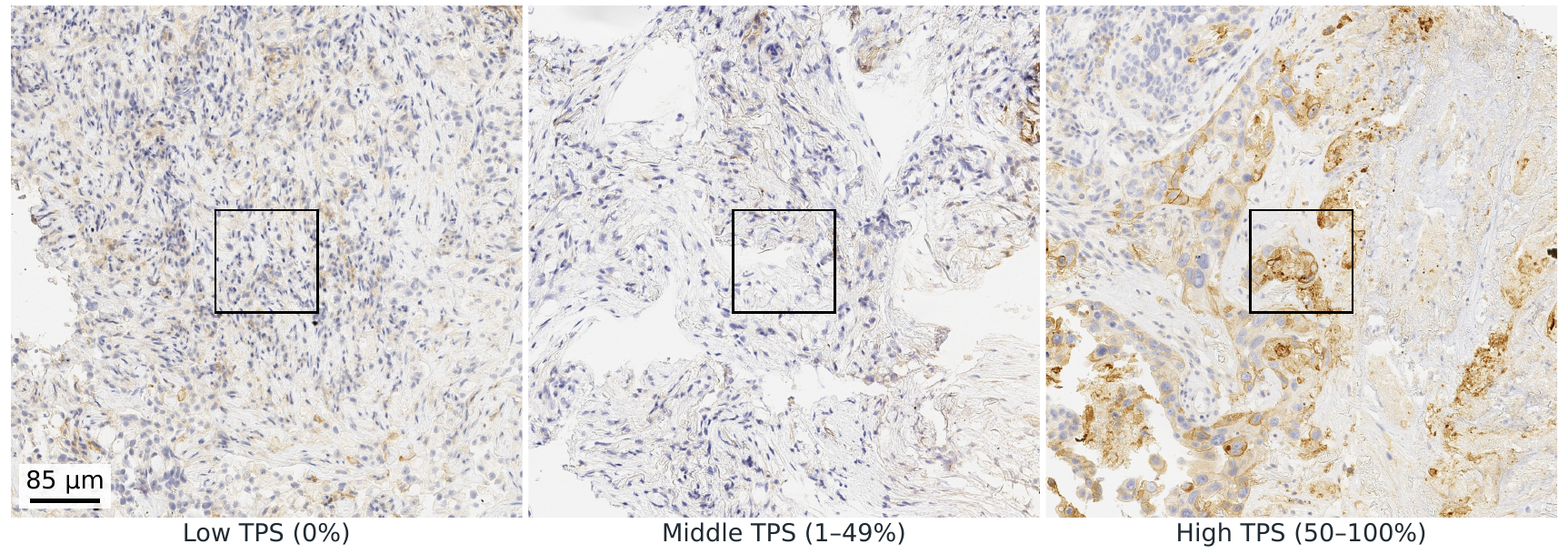}}\par}
\caption{MSK-Lung-PDL1: 5$\times$5 tile neighbourhoods with their centres outlined, from slides with low, middle and high PD-L1 TPS.}\label{fig:example-atlas-msk-lung-pdl1}
\end{figure}

\clearpage
\item[\dstarget{dlbcl-bcl2}{DLBCL-BCL2}~\hfdataset{wearewaiv/dlbcl_morph_tma}~\splitmanifest{data/in/dlbcl_morph_tma/splits_nested_bcl2.json}~\backtotable]\hfill\\*
DLBCL-BCL2 is a patient-level regression task predicting the BCL2 IHC percentage of positive cells in diffuse large B-cell lymphoma, with the same head and loss as MSK-Lung-PDL1. The dataset is DLBCL-Morph \citep{vrabac2021dlbclmorph,fernandezpol2022dlbcl_data}: 209 Stanford patients with de novo DLBCL treated with R-CHOP or R-CHOP-like therapy, each represented by two 0.6\,mm cores on one of seven TMAs scanned on a Leica Aperio AT2 at 40\ensuremath{\times}. We keep the 184 patients with a BCL2 score and at least one BCL2 tile; their 7,504 tiles are cut at 0.5\umpx{} inside the pathologists' rectangles over the representative tumour and pooled per patient (40 tiles per patient at the median). We report Spearman correlation \citep{vrabac2021dlbclmorph}.

\paragraph*{Splits. }The nested folds were defined on 194 patients with a BCL2 or MYC tile, stratified by death event and BCL2 score category. Restricting them to the 184 eligible BCL2 patients gives \splitcounts{dlbcl_bcl2} per split. Both cores from a patient stay together. Cores from different patients can share a TMA slide and staining batch across partitions. The bootstrap resamples \testunits{dlbcl_bcl2} eligible patients across the five outer test folds.

\textbf{Task:} Slide regression. \textbf{Licence:} CC BY-NC 4.0. \textbf{Source data:} \href{https://doi.org/10.7937/NVA3-N783}{DOI}.

\begin{figure}[tbp]
\setlength{\linewidth}{\textwidth}{\centering\makebox[\linewidth][c]{\includegraphics[width=\linewidth,height=.92\textheight,keepaspectratio]{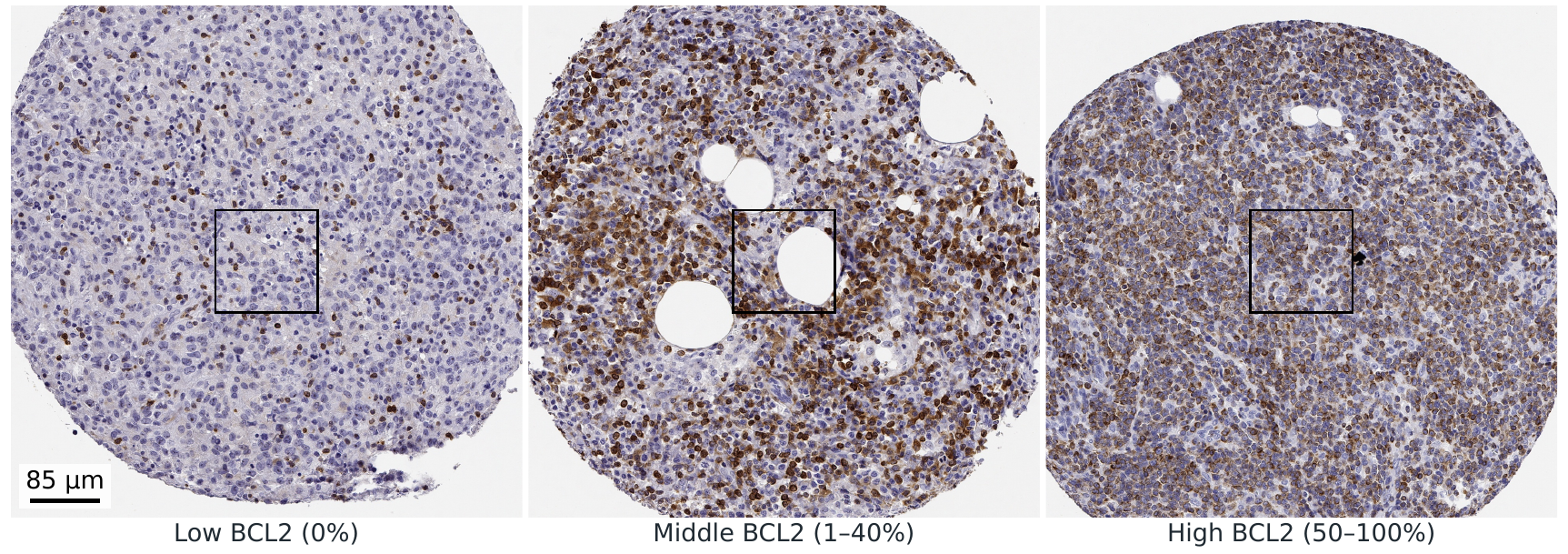}}\par}
\caption{DLBCL-BCL2: 5$\times$5 tile neighbourhoods with their centres outlined, from cases with low, middle and high BCL2 expression.}\label{fig:example-atlas-dlbcl-bcl2}
\end{figure}

\clearpage
\clearpage
\end{description}
\endgroup

\clearpage
\flushbottom
\section[Description of the foundation models supported in Sepia]{\mbox{Description of the foundation models supported in Sepia}}\label{app:models}\suppressfloats[t]
We provide below the complete list of the \boardmodels{} foundation models supported and benchmarked in \sepia{}.
\begin{longtable}{@{}>{\raggedright\arraybackslash}p{\dimexpr .225\linewidth-2.700\tabcolsep\relax}>{\raggedright\arraybackslash}p{\dimexpr .07\linewidth-0.840\tabcolsep\relax}>{\raggedright\arraybackslash}p{\dimexpr .12\linewidth-1.440\tabcolsep\relax}>{\raggedright\arraybackslash}p{\dimexpr .235\linewidth-2.820\tabcolsep\relax}>{\raggedright\arraybackslash}p{\dimexpr .115\linewidth-1.380\tabcolsep\relax}>{\raggedright\arraybackslash}p{\dimexpr .15\linewidth-1.800\tabcolsep\relax}>{\raggedright\arraybackslash}p{\dimexpr .085\linewidth-1.020\tabcolsep\relax}@{}}
\caption{Evaluated foundation models. Approximate parameter counts (millions) by ViT size: B (86), L (307), H (632) and g (1{,}100), except UNI2-h and Nemo-Open (681 each) and OMNI-L (330); the number after the slash is the patch size in pixels. GFLOPs: billions of floating-point operations per 256-pixel tile, including register tokens and extra encoder passes (three for GenBio-PathFM). Slides: pretraining slides of all stains (rounded or lower bounds for several), the largest of a model's own, base's and teachers' corpora. $^*$Private weights; described below the table. $^\ddagger$StainNet also uses special stains. $^\dagger$UNI2-h fully fine-tuned for IHC cell detection. \protect\backtomain{tab:models}}\label{tab:models}\\
\toprule Model & ViT & GFLOPs & Organisation & Method & Stains & Slides \\\midrule\endfirsthead
\multicolumn{7}{l}{\tablename~\thetable{} (continued)}\\
\toprule Model & ViT & GFLOPs & Organisation & Method & Stains & Slides \\\midrule\endhead
\bottomrule\endfoot
UNI & L/16 & 162.1 & Mahmood Lab & DINOv2 & H\&E & 100k \\
UNI2-h & H/14 & 469.5 & Mahmood Lab & DINOv2 & H\&E+IHC & 350k \\
Nemo-Open$^\dagger$ & H/14 & 469.5 & Octopath AI & -- & H\&E+IHC & 350k \\
CONCH v1.5 & L/16 & 162.9 & Mahmood Lab & CoCa & H\&E+IHC & 100k \\
Virchow & H/14 & 427.0 & Paige AI + MSR & DINOv2 & H\&E & 1.5M \\
Virchow2 & H/14 & 432.4 & Paige AI + MSR & DINOv2 & H\&E+IHC & 3.1M \\
Prov-GigaPath & g/16 & 598.9 & MSR + PH & DINOv2 & H\&E+IHC & 171k \\
H-optimus-0 & g/14 & 772.3 & Bioptimus & DINOv2 & H\&E & 500k \\
H-optimus-1 & g/14 & 772.3 & Bioptimus & -- & H\&E & 1M \\
Mettle & g/14 & 772.3 & Slideflow Labs & -- & H\&E & 500k \\
H0-mini & B/14 & 60.2 & Biop. + Owkin & Distill. & H\&E & 500k \\
Phikon-v2 & L/16 & 162.1 & Owkin & DINOv2 & H\&E & 58k \\
Hibou-L & L/14 & 210.0 & HistAI & DINOv2 & H\&E+IHC & 1.1M \\
Midnight-12k & g/14 & 762.6 & kaiko.ai & DINOv2 & H\&E & 12k \\
kaiko ViT-B/8 & B/8 & 213.1 & kaiko.ai & DINO & H\&E & 29k \\
GPFM & L/14 & 207.1 & HKUST & Distill. & H\&E & 100k \\
OMNI-L & L/14 & 180.2 & \citet{boutaj2026omni} & Distill. & H\&E & 3.1M \\
GenBio-PathFM & g/16 & 1824.3 & GenBio AI & JEDI & H\&E+IHC & 177k \\
Pathryoshka-B & B/14 & 60.2 & TUM & Distill. & H\&E & 3.1M \\
RudolfV-2 & g/8 & 2602.5 & Aignostics & DINOv2 & H\&E+IHC & 300k \\
StainNet-B & B/16 & 46.4 & SIGS/CU/NU & DINO & IHC$^\ddagger$ & 20k \\
Squall$^*$ & g/8 & 2591.4 & Waiv & DINOv2 & H\&E+IHC & 29k \\
\end{longtable}

Model sources: UNI/UNI2-h \citep{chen2024uni}; Nemo-Open\footnote{\url{https://huggingface.co/octopath-ai/Nemo-Open}}; CONCH v1.5
\citep{ding2025conch15}; Virchow/Virchow2
\citep{vorontsov2024virchow,zimmermann2024virchow2}; Prov-GigaPath
\citep{xu2024gigapath}; H-optimus-0\footnote{\url{https://huggingface.co/bioptimus/H-optimus-0}}, H-optimus-1 and H0-mini
\citep{scalbert2026hoptimus1,filiot2025h0mini};
Phikon-v2 \citep{filiot2024phikonv2}; Hibou
\citep{nechaev2024hibou}; Midnight and kaiko
\citep{karasikov2025midnight,aben2024kaiko}; GPFM, OMNI-L and
GenBio-PathFM \citep{ma2025gpfm,boutaj2026omni,genbio2026pathfm};
Pathryoshka \citep{pathryoshka2025}; RudolfV-2
\citep{rudolfv2}; StainNet \citep{stainnet2025}; Mettle\footnote{\url{https://huggingface.co/slideflow-labs/Mettle}}.

\paragraph*{Squall.} Squall is the only private-checkpoint model of \sepia{} and was developed by Waiv. It is a ViT-g/8 model with four registers, trained with DINOv2 \citep{oquab2024dinov2}, followed by 448$\times$448 high-resolution post-training and robustness fine-tuning \citep{finetuning2026}. Its training data is composed of TCGA and internal IHC slides that do not overlap with any benchmark dataset.

\section[Overall ranking]{\mbox{Overall ranking}\backtomainhead{tab:overall}}\label{app:overall}

\resultsoverall

\clearpage
\section[Rank correlations across tasks]{\mbox{Rank correlations across tasks}\backtomainhead{app:taskcorr}}\label{app:taskcorr}

\begin{figure}[h!]
\floatconts{fig:taskcorr}{\caption{Spearman correlations across the \boardmodels{} models. (a) Between the models' ranks on each of the 22 evaluation columns and on the four HER2 cross-scanner robustness ranks; columns are grouped by prediction level (coloured bars; outlined blocks). (b) Between the levels' mean ranks and the HER2 cross-scanner robustness mean rank. \protect\backtomain{fig:taskcorr}}}{\begin{minipage}{\linewidth}\centering
\includegraphics[width=.85\linewidth]{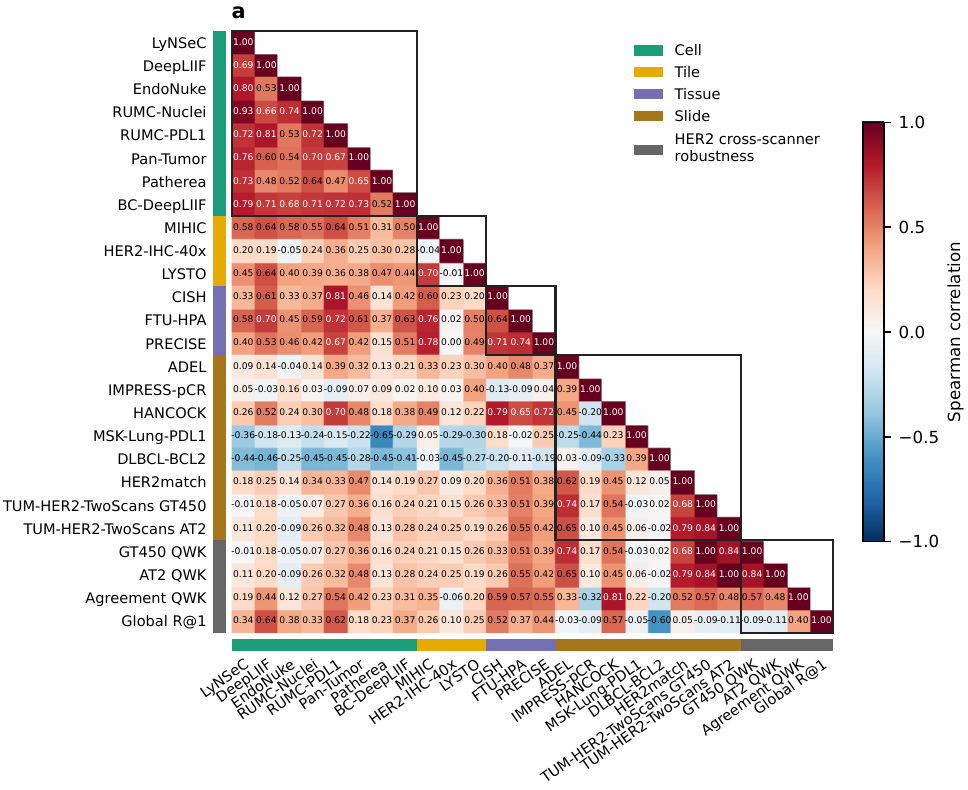}\\[2ex]
\includegraphics[width=.46\linewidth]{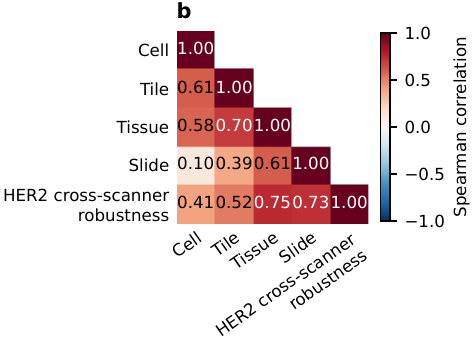}
\end{minipage}}
\end{figure}

\clearpage
\section[Pretraining corpus size]{\mbox{Pretraining corpus size}\backtomainhead{app:corpus}}\label{app:corpus}

\figureref{fig:rank-corpus-total} relates mean rank to documented pretraining counts (model cards, papers, blog posts). A distilled or fine-tuned model takes the largest of its own corpus, its base's and its teachers', never their sum, since one may contain another (conservative count). H0-mini thus takes H-optimus-0's 500k slides, OMNI-L and Pathryoshka-B take Virchow2's 3.1M, and GPFM and CONCH v1.5 take UNI's 100k. Four retained models document an IHC slide count, or an upper bound that also includes other stains: GenBio-PathFM (about 20{,}300 IHC slides among HistAI's 112k), Hibou-L (202{,}464 non-H\&E slides, IHC and other stains, an upper bound), StainNet-B (20{,}231 IHC and special-stain slides) and Squall (about 17{,}400 IHC slides among its 29k). RudolfV-2, UNI2-h, Virchow2 and Prov-GigaPath state that their corpora include IHC without giving exact numbers.

\begin{figure}[h!]
\floatconts{fig:rank-corpus-total}{\caption{Documented pretraining counts against normalised mean rank across the 22 benchmark columns, for the \boardcorpusdocumented{} models with a documented count.}}{\includegraphics[width=\linewidth,height=\textheight,keepaspectratio]{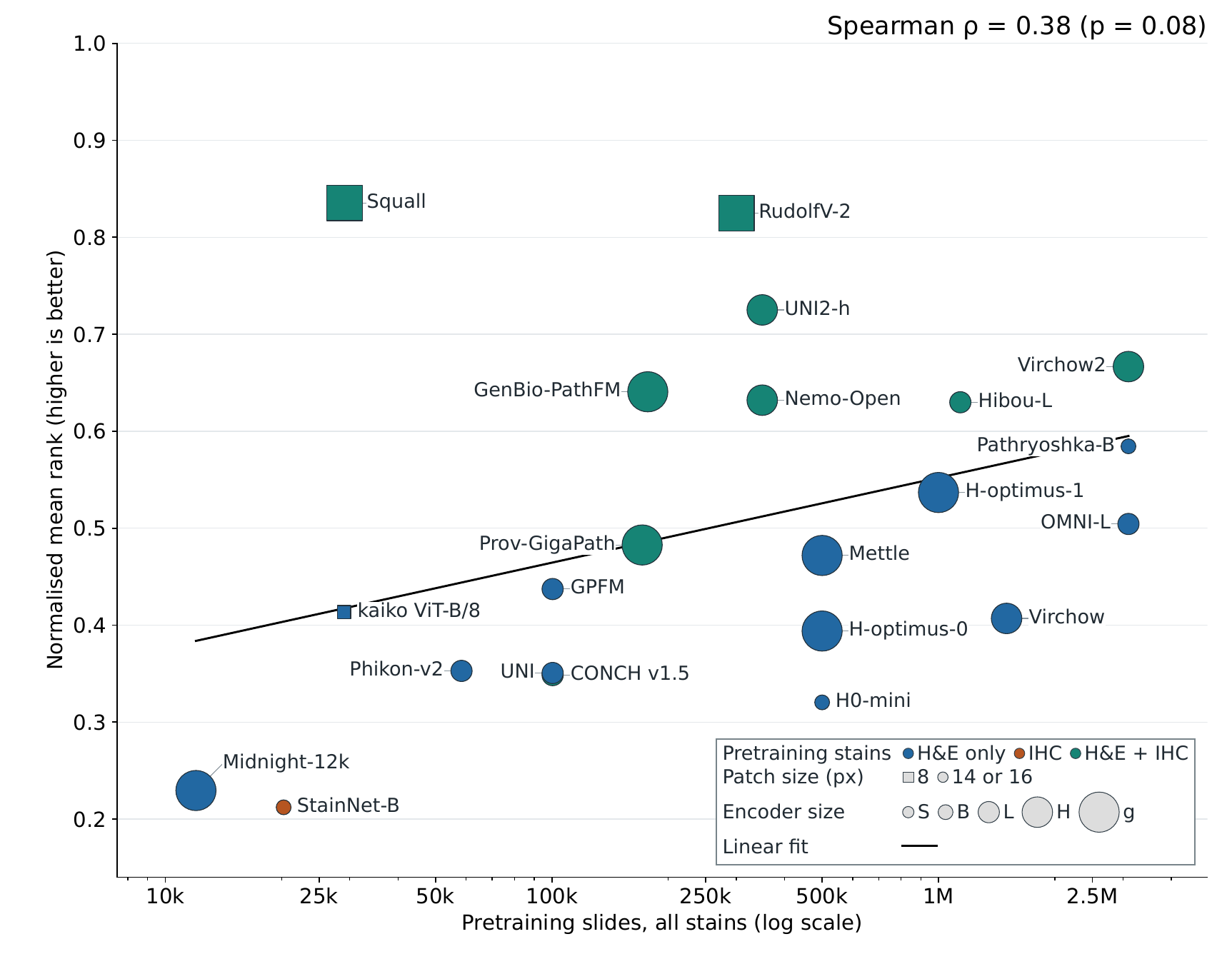}}
\end{figure}

\clearpage

\section[Implementation details]{\mbox{Implementation details}\backtomainhead{app:impl}}
\label{app:impl}\suppressfloats[t]

\paragraph{Feature extraction.}
Encoders run without gradients in half precision, using each model's
specified normalisation. Most tile embeddings are the final CLS token;
Virchow, Virchow2 and Midnight-12k concatenate CLS and mean patch tokens.
CONCH v1.5 uses attention pooling, GenBio-PathFM concatenates the CLS
outputs of its three channel passes, OMNI-L averages its ten teacher
tokens, and Mettle applies its CLS refinement head. Squall uses CLS.
Dense tasks read four evenly spaced transformer blocks without final
normalisation; the reassembly scales are 4, 2, 1 and $1/2$ times the
patch-grid resolution.
No slide or patient bag exceeds the 1{,}000-tile cap (the cap is applied once, at dataset build time). For TUM-HER2-TwoScans, where all matched tiles of a
slide are stored, the ten bags of up to 1{,}000 tiles per slide are drawn
at loading time from a fixed seed. Each bag is scored separately, without ensembling: every ADEL head predicts all 2{,}000 bags, and the bootstrap resamples a slide's ten bags together. A bag matches the at most 1{,}000 tiles per slide that the ADEL heads saw in training, and ten draws cover more of each slide (median 12{,}642 tiles).

\paragraph{Optimisation and semantic losses.}
Weight decay is zero for tile and dense heads and $10^{-3}$ for slide
heads. Tile heads have 500 warm-up steps. ADEL's exact rate grid is
$\{10^{-3},10^{-4},10^{-5},3\times10^{-6},10^{-6}\}$.
Trials use one fifth of the step budget, capped by the epoch limit;
warm-up and patience scale to the effective trial duration. The best
validation epoch scores each trial. Semantic segmentation weights
cross-entropy and soft Dice equally. Cross-entropy is binary except for
PRECISE's four classes; FTU-HPA omits
all-background tiles from the Dice term. Regression uses softplus outputs.

\paragraph{Dense heads.} The instance-segmentation losses are
$2(0.5\,\text{BCE}+0.5\,\text{Dice})$ on foreground,
$\text{MSE}+2\,\text{MSGE}$ (mean squared gradient error) on the distance maps and
$2(0.5\,\text{CE}+0.5\,\text{Dice})$ on the pixel class. Unlike HoVer-Net's,
our gradient term compares all four Sobel gradients (both axes of both
maps), with an unnormalised $3\times3$ kernel, and averages over all
pixels. The watershed follows HoVer-Net's post-processing with CellViT's
$11\times11$ Sobel kernel for $20\times$ images, a $3\times3$ marker
opening and a foreground threshold of 0.5; each instance takes the
majority class of its pixels.
Detection heatmaps are Gaussians with $\sigma=r/3$, trained with MSE on the
sigmoid output. Peaks come from $3\times3$ max-pool suppression, with
per-class thresholds calibrated on validation (grid 0.05--0.90) before
every validation scoring.

\paragraph{Augmentation.} Augmentations are applied for online tasks on the raw tile before normalisation: a rotation by a multiple of
90$^\circ$ and an optional flip, applied identically to masks, instance
maps, heatmaps and points; colour jitter (brightness, contrast and
saturation 0.1, hue 0.02; $p=0.5$) and Gaussian blur ($\sigma \in [0.1, 2]$; $p=0.3$).

\paragraph{Learning-rate trials.} As a share of the final run, a trial is
20\% on seven tasks, 23--66\% on seven, 91\% or 96\% on two, and
100\% on two (18 trained tasks total). The four tasks with the longest
trials are LyNSeC, HER2-IHC-40x, EndoNuke and RUMC-Nuclei.

\paragraph{Split integrity.} Every dataset constructor asserts, after any
split transform, that no sample identifier occurs in two partitions or
twice in one. Records preserve the run commit and split-identity hashes, and the
split-manifest SHA-256 where available: the MIHIC and HER2-IHC-40x authors did not provide one, and LYSTO's partition is stored in the \texttt{split} column of its Hub copy.

\clearpage
\section[Training and model selection]{\mbox{Training and model selection}\backtomainhead{app:training-protocol}}\label{app:training-protocol}

\begin{figure}[h!]
\floatconts{fig:training-protocol}{\caption{Training and model selection for one dataset--encoder pair.}}{\includegraphics[width=\linewidth,height=.66\textheight,keepaspectratio]{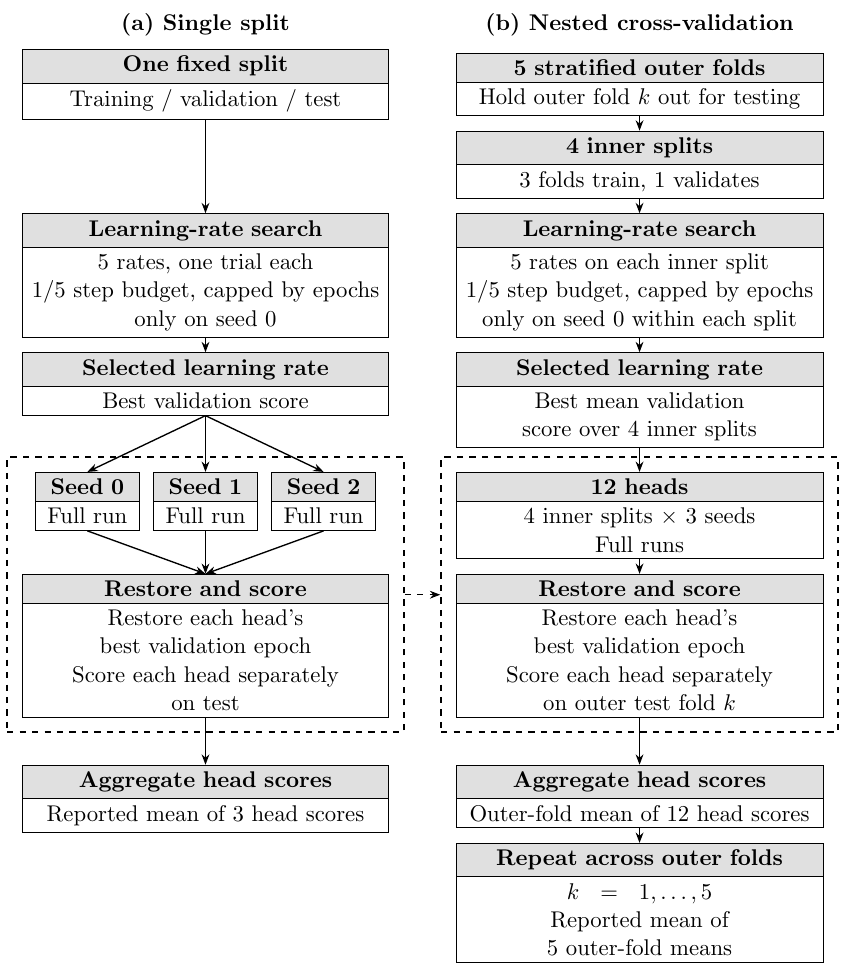}}
\end{figure}

\clearpage
\section[Training budgets]{\mbox{Training budgets}\backtomainhead{app:budgets}}
\label{app:budgets}\suppressfloats[t]

\begin{table}[htbp]
\floatconts{tab:budgets}{\caption{Per-task training budget. Training ends at whichever of the epoch and step budgets comes first. Patience is in epochs (-- means no early stopping).}}{
\begin{tabular}{@{}lrrrrll@{}}
\toprule
Task & Batch & Max epochs & Steps & Patience & Selection & Reported \\
\midrule
MIHIC & 256 & 100 & 12{,}500 & 10 & loss & BA \\
HER2-IHC-40x & 256 & 100 & 12{,}500 & 20 & loss & QWK \\
LYSTO & 256 & 100 & 12{,}500 & 20 & MAE & QWK \\
ADEL & 8 & 300 & 4{,}800 & 30 & loss & QWK \\
IMPRESS-pCR & 8 & 300 & 1{,}500 & 30 & loss & AUROC \\
MSK-Lung-PDL1 & 8 & 300 & 4{,}800 & 30 & MAE & $\rho$ \\
DLBCL-BCL2 & 8 & 300 & 4{,}800 & 30 & MAE & $\rho$ \\
HANCOCK & 8 & 300 & 11{,}100 & 30 & loss & AUROC \\
CISH & 16 & 100 & 12{,}500 & -- & loss & Dice \\
FTU-HPA & 8 & 40 & 30{,}000 & 15 & loss & Dice \\
PRECISE & 16 & 100 & 12{,}500 & -- & loss & mDice \\
LyNSeC & 8 & 100 & 15{,}000 & 20 & mPQ & mPQ \\
DeepLIIF & 8 & 45 & 10{,}000 & 20 & mPQ & mPQ \\
Detection (5 tasks) & 8 & 10 & 12{,}500 & -- & mF1 & mF1/F1 \\
\bottomrule
\end{tabular}}
\end{table}

\clearpage
\section[Released run records]{\mbox{Released run records}\backtomainhead{app:run-records}}\label{app:run-records}\suppressfloats[t]

The \href{https://github.com/wearewaiv/sepia/tree/main/data/out/results}{results directory}
contains one folder per encoder--task pair at
\path{data/out/results/<dataset>/<model>/}. The four external evaluation
columns are stored with their parent task runs: BC-DeepLIIF with DeepLIIF,
and HER2match, GT450 and AT2 with ADEL. Cross-scanner metrics are in \path{her2_scanner_tiles/}:
\path{retrieval_metrics_<model>.json} (Global R@1) and
\path{score_agreement_<model>.json} (agreement QWK, grade changes). The examples below use the released
\href{https://github.com/wearewaiv/sepia/tree/main/data/out/results/msk_lung_pdl1/hoptimus1}{H-optimus-1 run on MSK-Lung-PDL1}. \newline

\noindent\textbf{Training and validation curves.}
\path{train_metrics.csv} and \path{val_metrics.csv} record the epoch,
phase, timestamp, loss and task-specific metrics. Here, fold identifies the split and validation MAE selects the checkpoint.
Epoch-0 values are shown to three decimals.
\begin{lstlisting}[style=runrecord]
epoch,phase,fold,mae,spearman
0,train,0,32.942,-0.016
0,val,0,34.785,0.434
\end{lstlisting}

\noindent\textbf{Final scores and run settings.}
\path{final_results.json} records the run, GPU and aggregate metrics. Selected fields are shown below.
\begin{lstlisting}[style=runrecord]
{
  "run_timestamp": "20261118_021552",
  "gpu_class": "gh200",
  "metrics": {
    "test_spearman": 0.8519156011648098,
    "provenance": {"protocol_version": "2026-10-03"}
  }
}
\end{lstlisting}

\noindent\textbf{Reproducibility.} To repeat a training run, use the recorded code commit, configuration, split
file and package version. The record includes checksums for split manifests
and fingerprints for cached features (if applicable). The prediction manifest identifies
the per-sample files required to recompute test-set intervals. \newline

\noindent\textbf{Reconstructing a leaderboard score.}
The following code averages the held-out correlations of the heads within
each outer fold, then the five fold means.
\begin{lstlisting}[style=runrecord,language=Python]
import json
from pathlib import Path
from statistics import mean

m = json.loads(Path("final_results.json").read_text())["metrics"]
heads = next(s["entries"] for s in m["per_model_metrics"]
             if s["scope"] == "test_seed")
by_fold = [mean(h["metrics"]["spearman"] for h in heads
                if h["outer_fold"] == k) for k in range(5)]
print(round(mean(by_fold), 3))  # 0.852
\end{lstlisting}

\noindent The \texttt{make page} instruction allows rebuilding the leaderboard score from the released results on CPU (Git LFS required).

\clearpage
\section[Full results]{\mbox{Full results}\backtomainhead{app:results}}
\label{app:results}\suppressfloats[t]

The panels report all \boardcells{} scores with their test-set intervals. \textsuperscript{S} marks a dataset with fewer than 20 test resampling units, whose percentile interval may have poor coverage. \textsuperscript{U} marks a dataset whose identifiers do not establish that the resampling units are independent, so its interval may be too narrow. \appendixat{app:cohorts}{app:cohorts-descriptions} gives each dataset's unit and test-set count.

\begingroup\makeatletter\def\fps@table{htbp}\makeatother
\resultsboard
\endgroup

\clearpage
\section[HER2 cross-scanner robustness components]{\mbox{HER2 cross-scanner robustness components}}\label{app:her2-robustness}\suppressfloats[t]

\begingroup\makeatletter\def\fps@table{h!}\makeatother
\begin{table}
\setlength{\tabcolsep}{3pt}\floatconts{tab:her2-robustness}{\caption{HER2 cross-scanner robustness components: reference-grading QWK on the paired TUM-HER2-TwoScans views (GT450 QWK and AT2 QWK), Agreement QWK between paired predictions and own-slide Global R@1. Parentheses give ranks among the 22 models. The overall HER2 cross-scanner robustness rank is the equal-weight mean of the four ranks; lower mean rank is better. Agreement QWK brackets give percentile intervals from 1,000 case-level bootstrap replicates. The intervals of the two reference-grading columns, from 2,000 case-level bootstrap replicates, are given in Tables~\ref{tab:board1} and~\ref{tab:board2}. Global R@1 has no interval. Bold marks the best value per column. \protect\backtomain{tab:her2-robustness}}}{\begin{tabular}{@{}lllllr@{}}
\toprule
Model & \shortstack[l]{GT450\\QWK (rank)} & \shortstack[l]{AT2\\QWK (rank)} & \shortstack[l]{Agreement\\QWK (rank)} & \shortstack[l]{Global\\R@1 (rank)} & \shortstack[r]{Mean\\rank} \\
\midrule
GenBio-PathFM & 0.770 \phantom{0}(2) & 0.752 \phantom{0}(4) & 0.930 [0.914, 0.942] \phantom{0}(2) & 0.536 \phantom{0}(6) & \phantom{3.50}\llap{\textbf{3.50}} \\
RudolfV-2 & 0.743 \phantom{0}(7) & 0.739 \phantom{0}(7) & \rlap{\textbf{0.958} [0.948, 0.967]}\phantom{0.958 [0.948, 0.967]} \phantom{0}(1) & 0.843 \phantom{0}(3) & 4.50 \\
Virchow2 & \rlap{\textbf{0.805}}\phantom{0.805} \phantom{0}(1) & 0.769 \phantom{0}(2) & 0.915 [0.898, 0.928] \phantom{0}(3) & 0.249 (16) & 5.50 \\
Squall & 0.738 \phantom{0}(8) & 0.698 \phantom{0}(9) & 0.896 [0.876, 0.913] \phantom{0}(8) & \rlap{\textbf{0.867}}\phantom{0.867} \phantom{0}(1) & 6.50 \\
Nemo-Open & 0.754 \phantom{0}(5) & 0.756 \phantom{0}(3) & 0.900 [0.879, 0.917] \phantom{0}(6) & 0.404 (12) & 6.50 \\
Pathryoshka-B & 0.765 \phantom{0}(4) & 0.746 \phantom{0}(5) & 0.915 [0.899, 0.927] \phantom{0}(4) & 0.250 (15) & 7.00 \\
CONCH v1.5 & 0.770 \phantom{0}(3) & 0.743 \phantom{0}(6) & 0.819 [0.787, 0.845] (11) & 0.409 (11) & 7.75 \\
Prov-GigaPath & 0.702 (12) & 0.676 (11) & 0.897 [0.878, 0.912] \phantom{0}(7) & 0.535 \phantom{0}(7) & 9.25 \\
UNI2-h & 0.728 (10) & \rlap{\textbf{0.780}}\phantom{0.780} \phantom{0}(1) & 0.780 [0.731, 0.820] (18) & 0.414 (10) & 9.75 \\
Mettle & 0.540 (19) & 0.535 (17) & 0.911 [0.896, 0.923] \phantom{0}(5) & 0.857 \phantom{0}(2) & 10.75 \\
Hibou-L & 0.748 \phantom{0}(6) & 0.724 \phantom{0}(8) & 0.854 [0.823, 0.877] \phantom{0}(9) & 0.050 (22) & 11.25 \\
Phikon-v2 & 0.737 \phantom{0}(9) & 0.691 (10) & 0.799 [0.762, 0.831] (14) & 0.168 (18) & 12.75 \\
H-optimus-1 & 0.547 (17) & 0.542 (16) & 0.814 [0.787, 0.838] (12) & 0.505 \phantom{0}(8) & 13.25 \\
OMNI-L & 0.631 (13) & 0.482 (20) & 0.738 [0.696, 0.776] (20) & 0.603 \phantom{0}(4) & 14.25 \\
H0-mini & 0.252 (22) & 0.232 (22) & 0.844 [0.812, 0.872] (10) & 0.559 \phantom{0}(5) & 14.75 \\
Midnight-12k & 0.704 (11) & 0.597 (15) & 0.794 [0.761, 0.822] (15) & 0.116 (19) & 15.00 \\
UNI & 0.597 (15) & 0.529 (18) & 0.794 [0.760, 0.827] (16) & 0.280 (14) & 15.75 \\
H-optimus-0 & 0.301 (21) & 0.250 (21) & 0.801 [0.771, 0.827] (13) & 0.421 \phantom{0}(9) & 16.00 \\
Virchow & 0.592 (16) & 0.611 (12) & 0.794 [0.760, 0.824] (17) & 0.096 (20) & 16.25 \\
StainNet-B & 0.513 (20) & 0.606 (13) & 0.699 [0.659, 0.734] (21) & 0.297 (13) & 16.75 \\
GPFM & 0.606 (14) & 0.502 (19) & 0.748 [0.709, 0.784] (19) & 0.205 (17) & 17.25 \\
kaiko ViT-B/8 & 0.544 (18) & 0.605 (14) & 0.690 [0.649, 0.728] (22) & 0.075 (21) & 18.75 \\
\bottomrule
\end{tabular}}
\end{table}

\endgroup

\clearpage
\section[HER2 cross-scanner predictions]{\mbox{HER2 cross-scanner predictions}\backtomainhead{fig:her2-predictions}}\label{app:her2-predictions}

\figureref{fig:her2-retrieval} shows own-slide retrieval for a 3+ anchor: Squall and Virchow2 rank its AT2 counterpart first, UNI2-h 126th. With one anchor per HER2 grade (\figureref{fig:example-atlas-tum-her2-twoscans}), Squall ranks the counterpart first for all four, Virchow2 for one and UNI2-h for none.

\begin{figure}[h!]
\floatconts{fig:her2-retrieval}{\caption{Own-slide retrieval on TUM-HER2-TwoScans for one anchor tile of a 3+ slide. Top: the anchor's 7$\times$7 neighbourhood on both scans and the GT450 anchor tile. Below, for each model: cosine similarity between the anchor's embedding and every tile of the neighbourhood on GT450 (anchor in white) and AT2 (true counterpart outlined). Numbers mark the four most similar tiles of the neighbourhood, shown on the right with rank, scan and similarity. The vertical label gives the counterpart's rank in the full global pool of the slide (every other tile on both scans), the quantity behind Global R@1.}}{\includegraphics[width=\linewidth,height=.62\textheight,keepaspectratio]{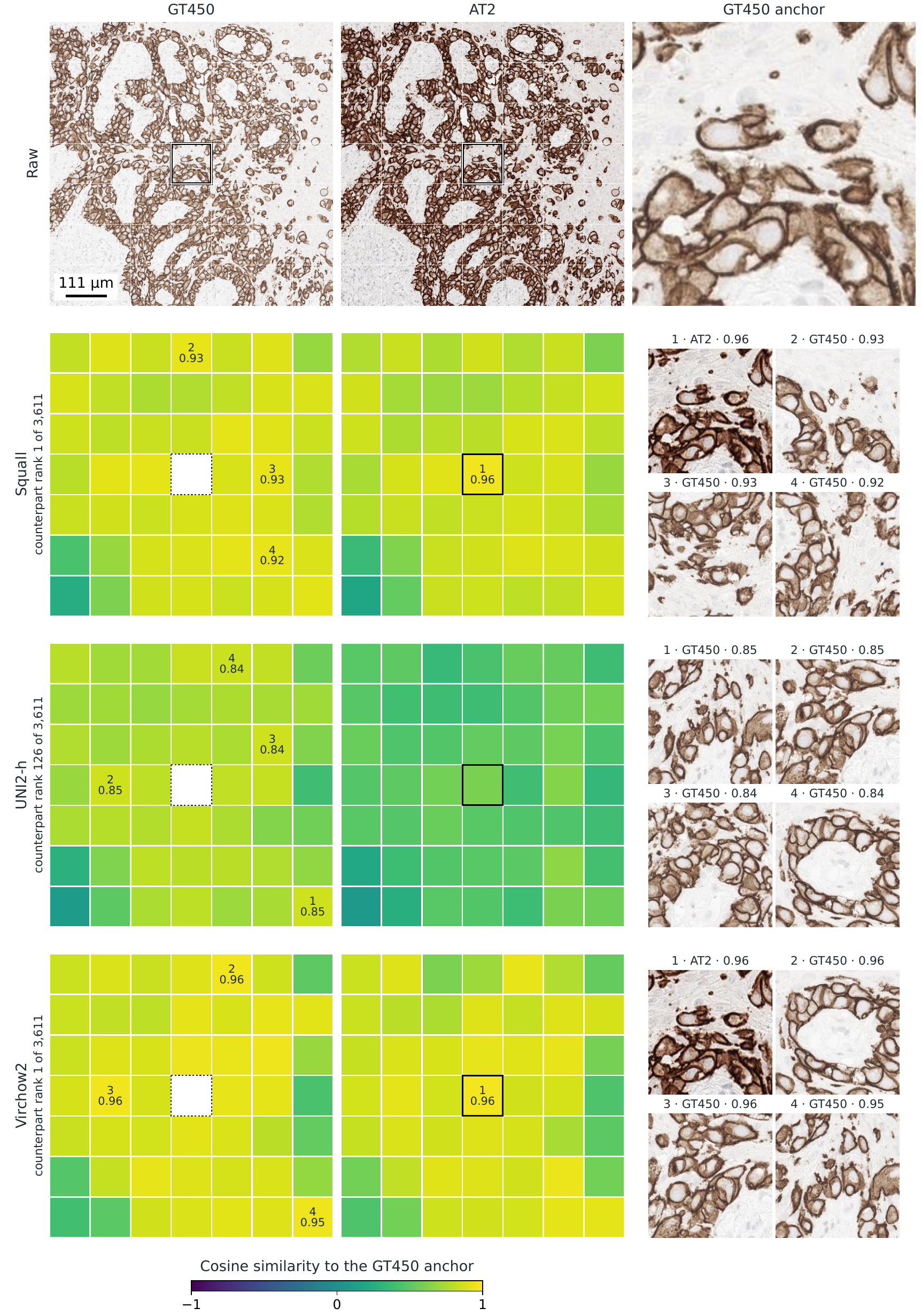}}
\end{figure}

\begin{figure}[p]
\floatconts{fig:her2-predictions}{\caption{Cross-scanner changes of the ADEL heads' HER2 grades on TUM-HER2-TwoScans (60 heads $\times$ 2,000 paired bags per model). (a) Share of paired bags whose predicted grade differs between GT450 and AT2, by reference grade; models in HER2 cross-scanner robustness order (\tableref{tab:her2-robustness}). (b) Mean shift of the probability-weighted expected score from GT450 to AT2, with its 95\% case-bootstrap interval (1,000 replicates). (c) Row-normalised confusion matrices against the reference on each scan, and GT450-to-AT2 transitions, for RudolfV-2 (highest agreement) and UNI2-h (best AT2 QWK), pooled over heads and bags.}}{\includegraphics[width=\linewidth,height=.78\textheight,keepaspectratio]{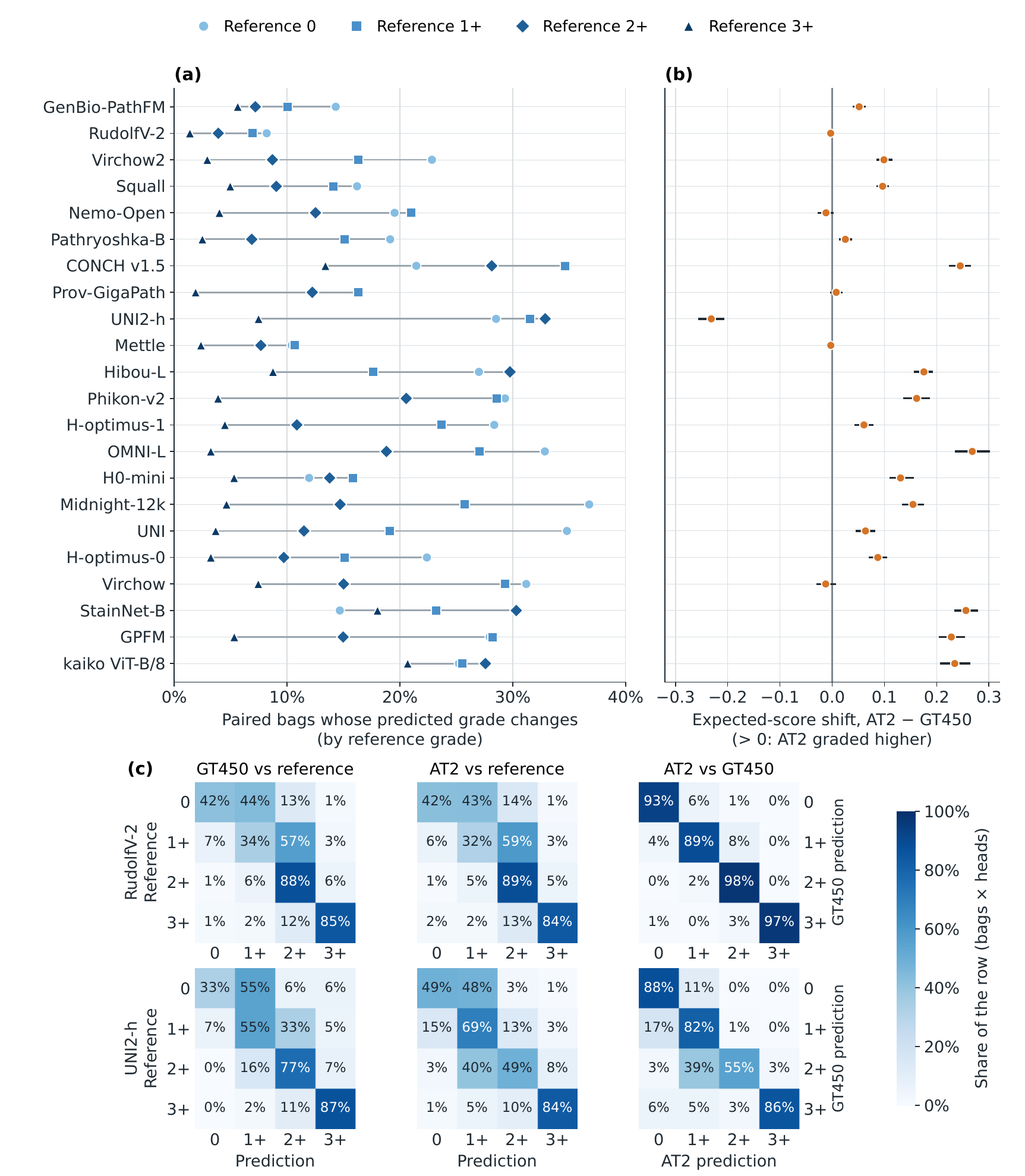}}
\end{figure}

\clearpage
\section[Qualitative predictions]{\mbox{Qualitative predictions}\backtomainhead{app:qualitative-layouts}}
\label{app:qualitative-layouts}\suppressfloats[t]

Each of the following figures displays four test images and their predictions for UNI2-h and
Virchow2. The four examples target high-to-low performance quantiles. White badges
report each prediction's per-image Dice, mDice, mPQ or mF1.
No slide-level predictions or attention maps are shown.

\begin{figure}[htbp]
\floatconts{fig:example-p1}{\caption{P1: CISH reference and predicted masks.}}{\makebox[\linewidth][c]{\includegraphics[width=\linewidth,height=.56\textheight,keepaspectratio]{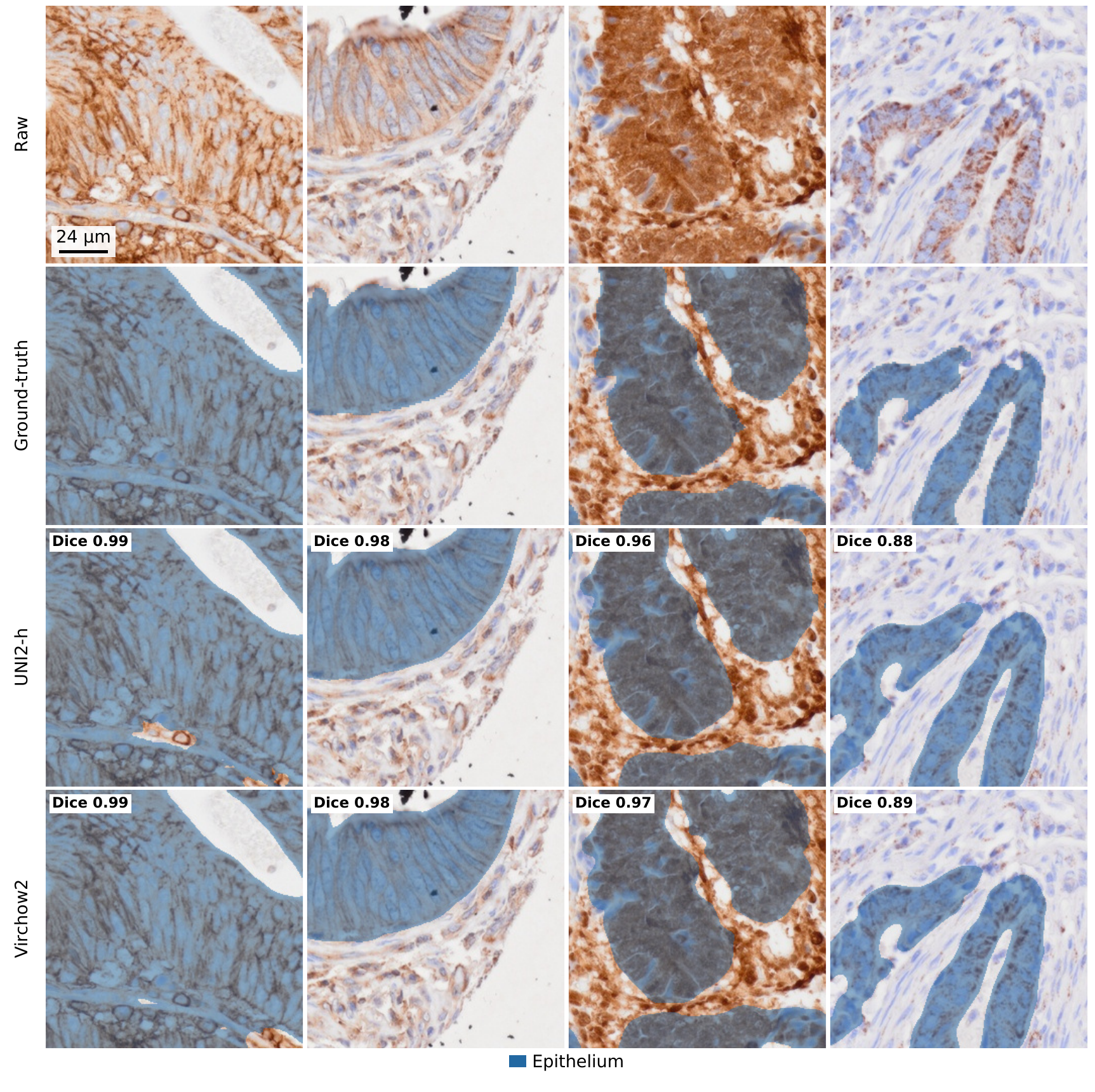}}}
\end{figure}
\clearpage
\begin{figure}[tbp]
\floatconts{fig:example-p2}{\caption{P2: FTU-HPA reference and predicted functional-unit masks.}}{\makebox[\linewidth][c]{\includegraphics[width=\linewidth,height=.92\textheight,keepaspectratio]{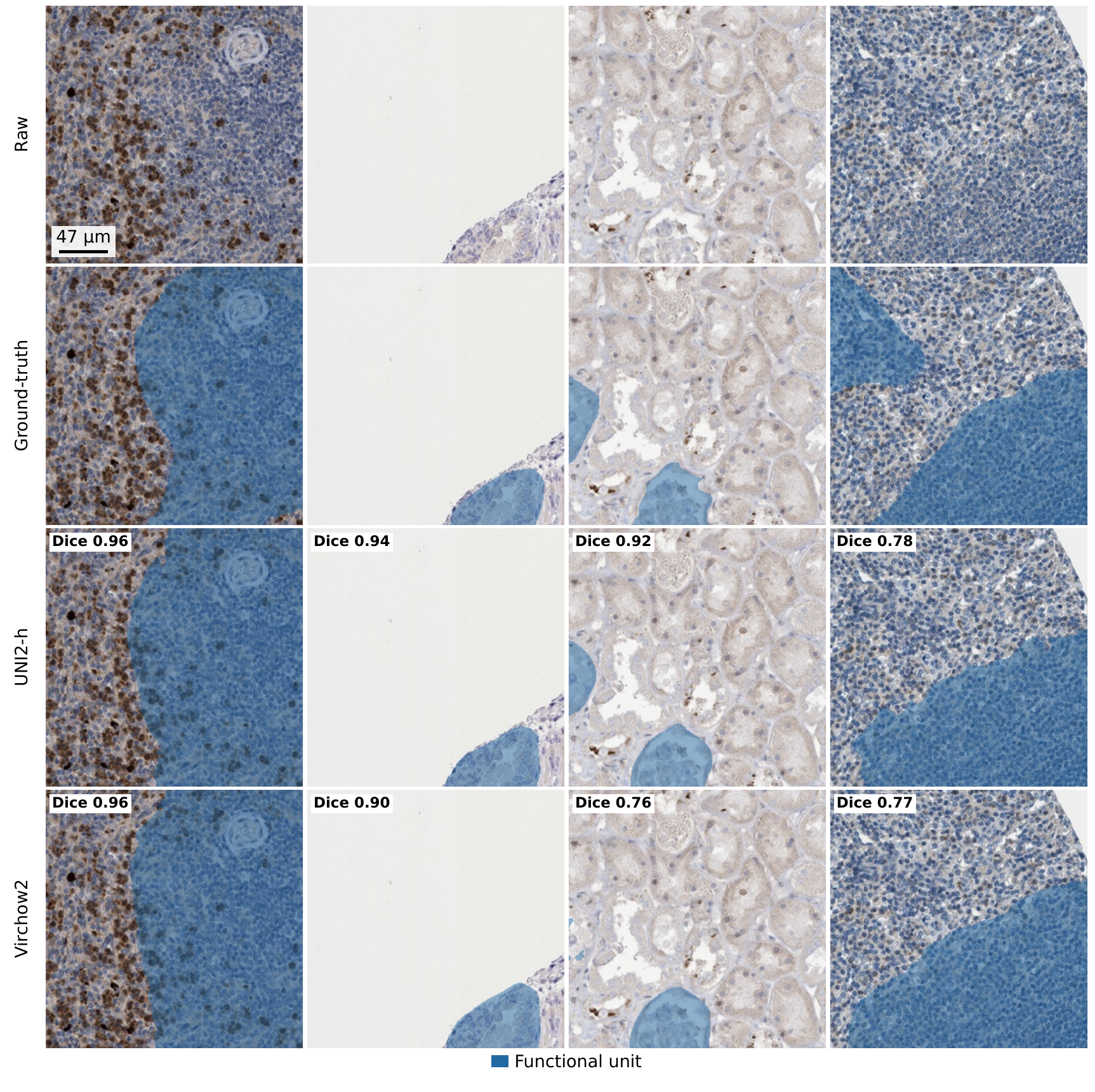}}}
\end{figure}
\clearpage
\begin{figure}[tbp]
\floatconts{fig:example-p3}{\caption{P3: PRECISE reference and predicted four-class masks.}}{\makebox[\linewidth][c]{\includegraphics[width=\linewidth,height=.92\textheight,keepaspectratio]{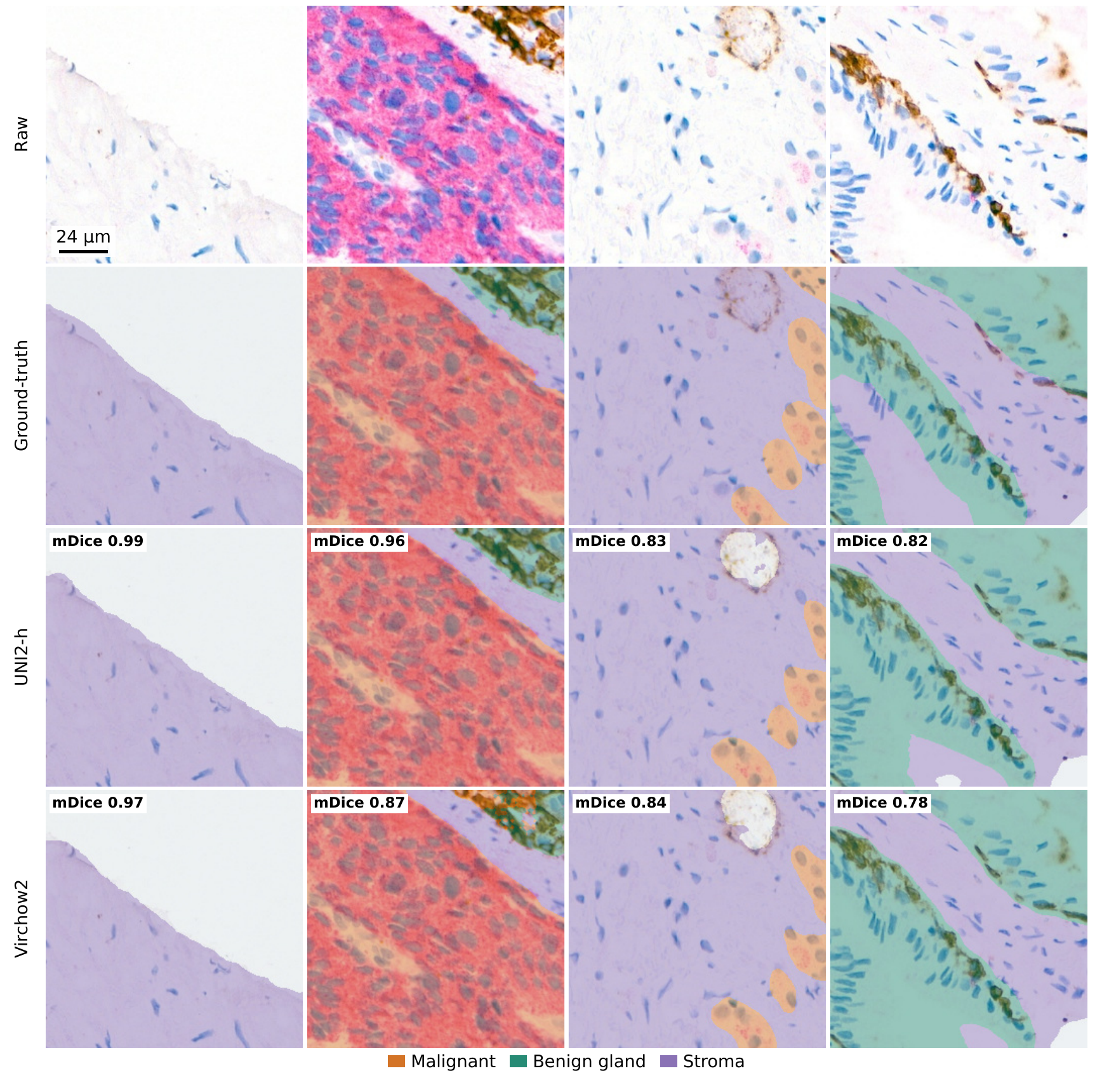}}}
\end{figure}
\clearpage
\begin{figure}[tbp]
\floatconts{fig:example-p4}{\caption{P4: LyNSeC reference and predicted instance outlines.}}{\makebox[\linewidth][c]{\includegraphics[width=\linewidth,height=.92\textheight,keepaspectratio]{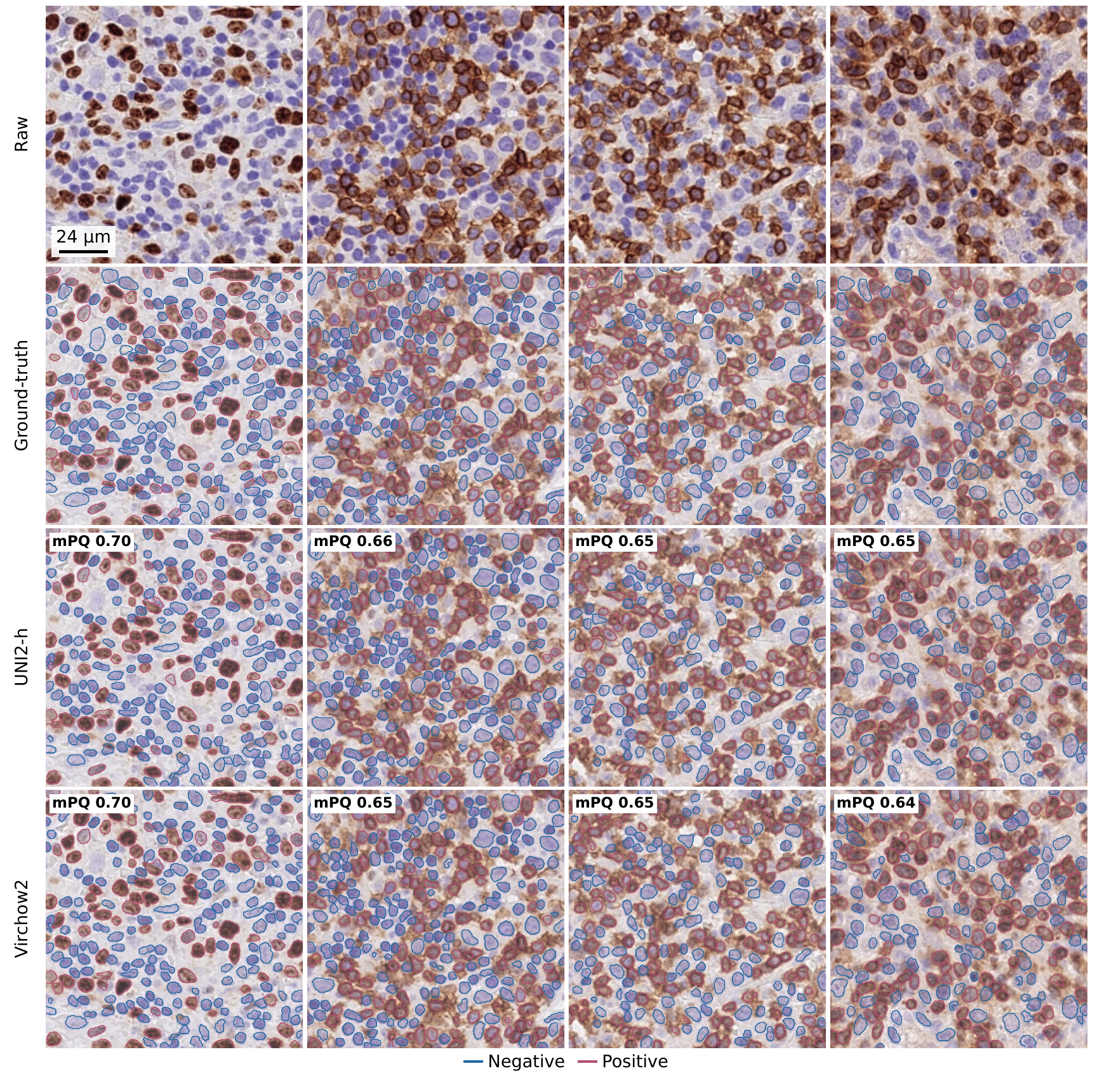}}}
\end{figure}
\clearpage
\begin{figure}[tbp]
\floatconts{fig:example-p5}{\caption{P5: DeepLIIF reference and predicted instance outlines.}}{\makebox[\linewidth][c]{\includegraphics[width=\linewidth,height=.92\textheight,keepaspectratio]{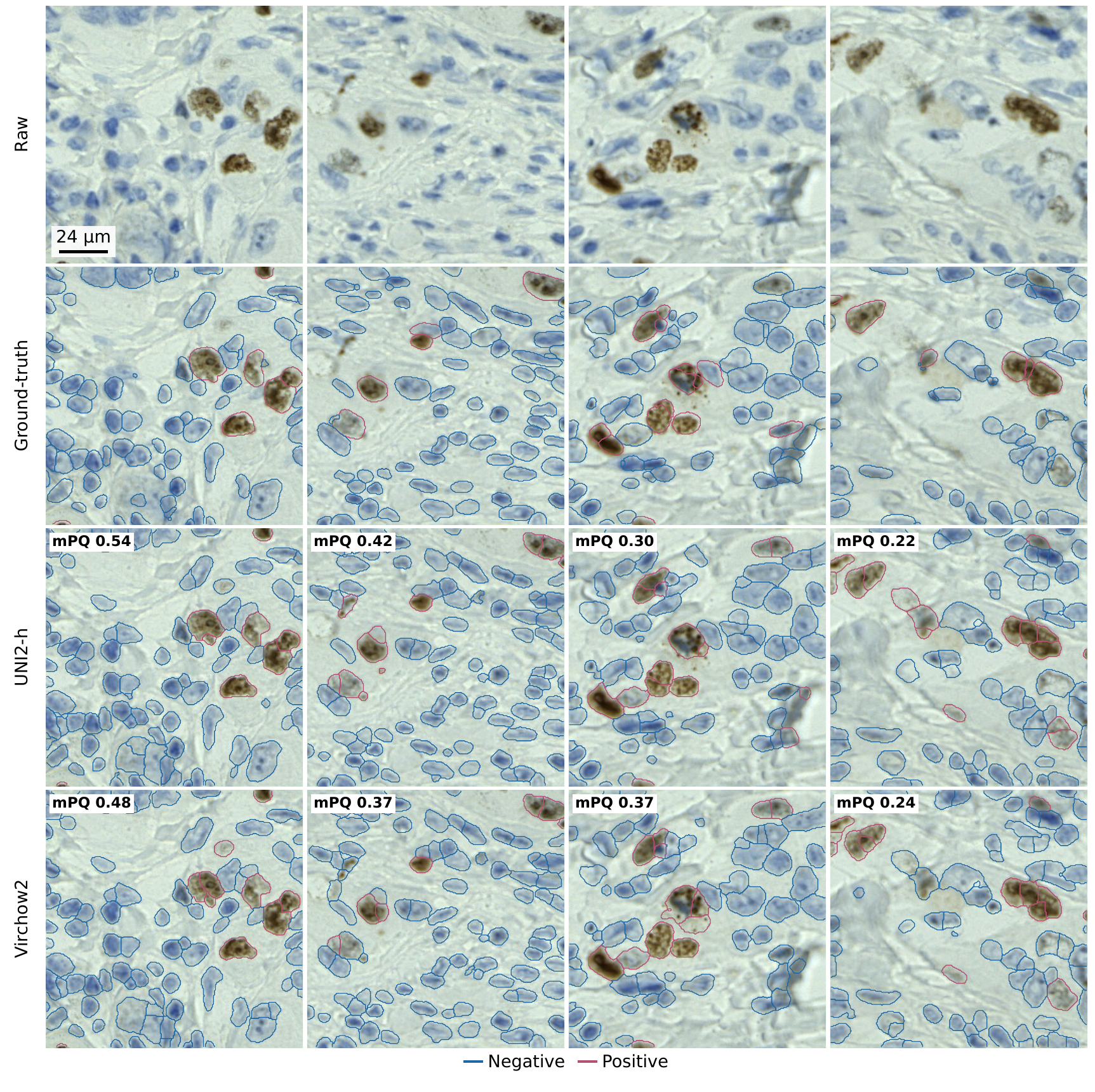}}}
\end{figure}
\clearpage
\begin{figure}[tbp]
\floatconts{fig:example-p6}{\caption{P6: external BC-DeepLIIF reference and predicted instance outlines.}}{\makebox[\linewidth][c]{\includegraphics[width=\linewidth,height=.92\textheight,keepaspectratio]{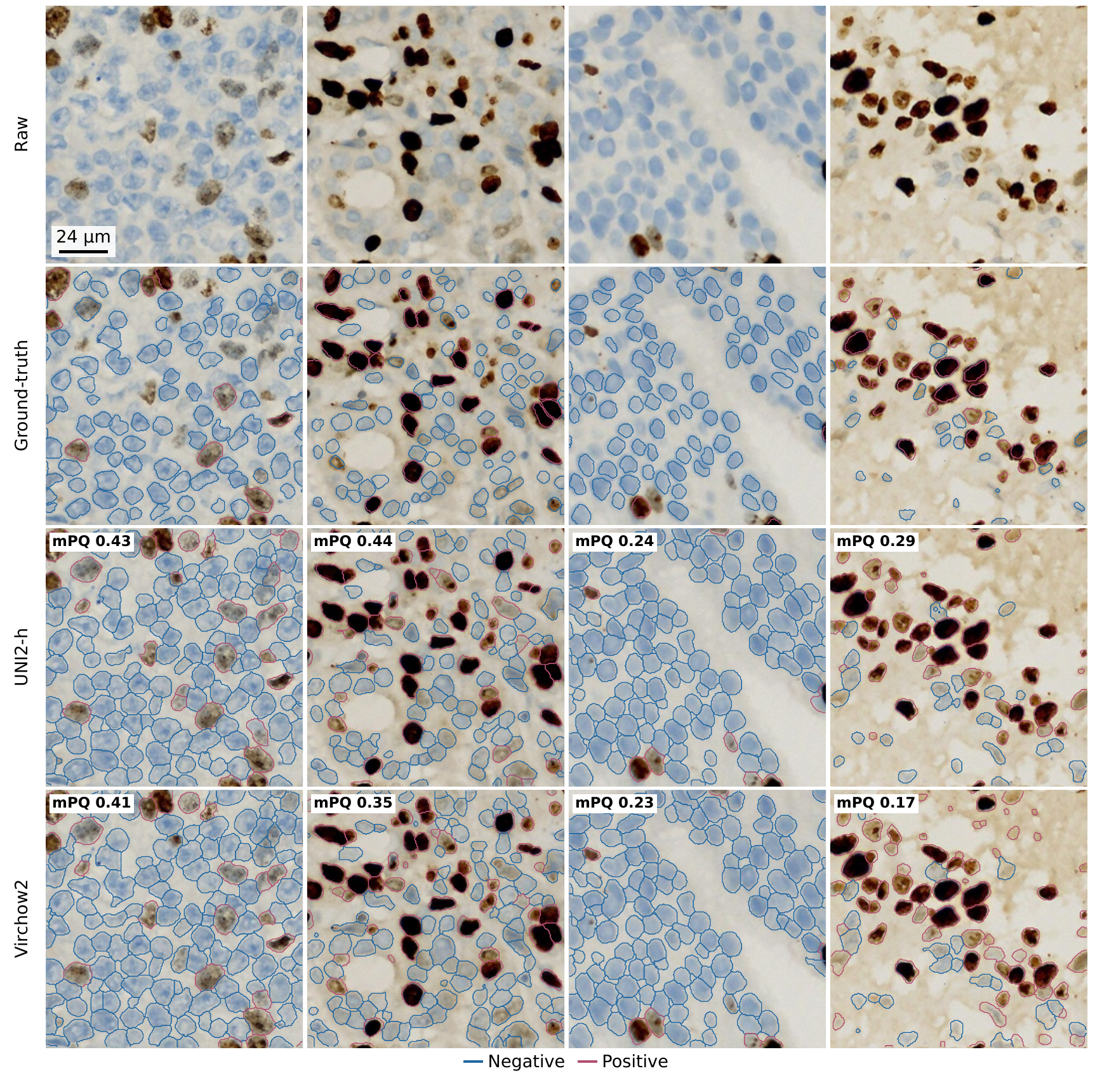}}}
\end{figure}
\clearpage
\begin{figure}[tbp]
\floatconts{fig:example-p7}{\caption{P7: EndoNuke reference and predicted nucleus centres.}}{\makebox[\linewidth][c]{\includegraphics[width=\linewidth,height=.92\textheight,keepaspectratio]{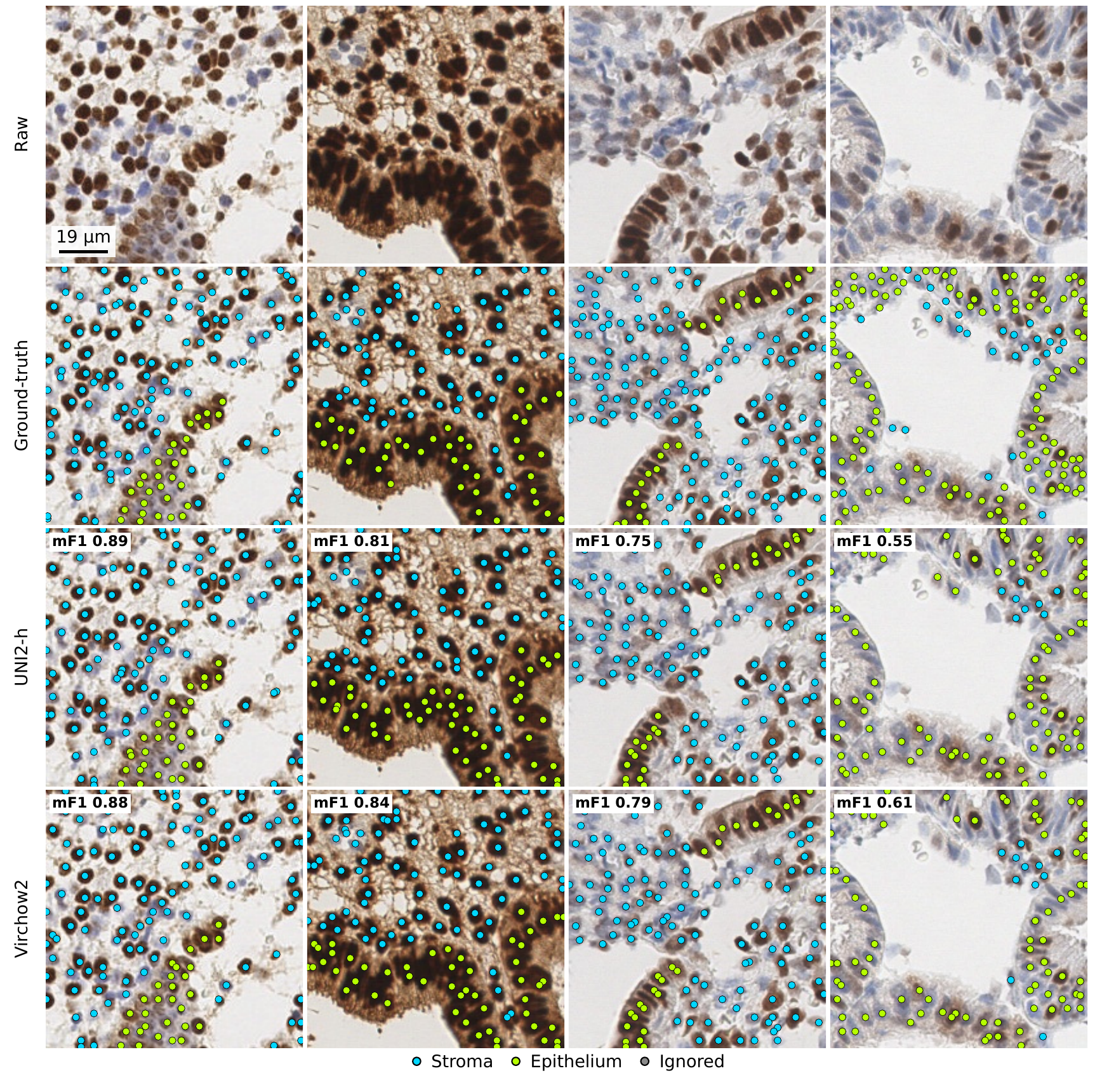}}}
\end{figure}
\clearpage
\begin{figure}[tbp]
\floatconts{fig:example-p8}{\caption{P8: RUMC-Nuclei reference and predicted nucleus centres.}}{\makebox[\linewidth][c]{\includegraphics[width=\linewidth,height=.92\textheight,keepaspectratio]{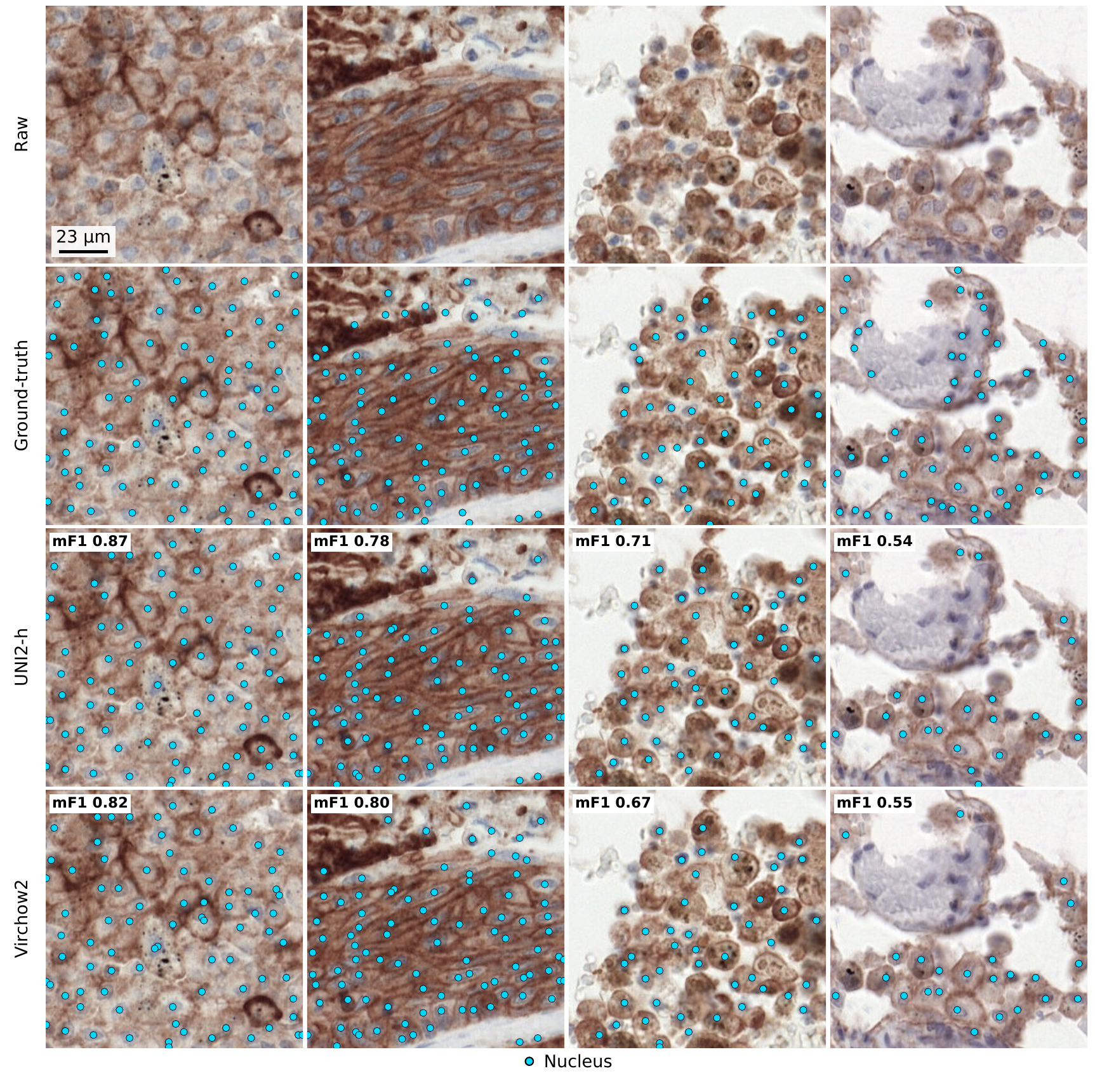}}}
\end{figure}
\clearpage
\begin{figure}[tbp]
\floatconts{fig:example-p9}{\caption{P9: RUMC-PDL1 reference and predicted cell centres.}}{\makebox[\linewidth][c]{\includegraphics[width=\linewidth,height=.92\textheight,keepaspectratio]{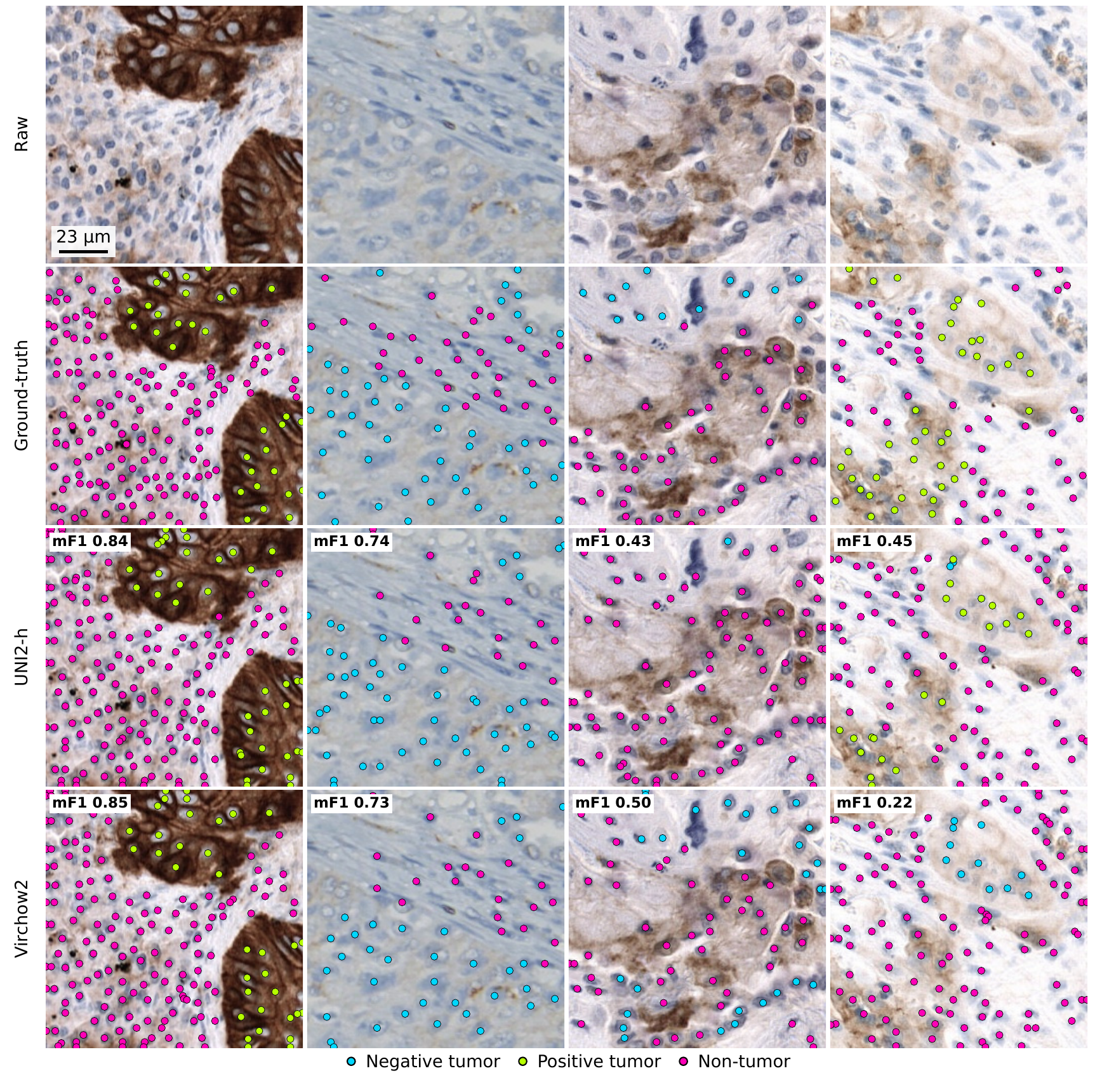}}}
\end{figure}
\clearpage
\begin{figure}[tbp]
\floatconts{fig:example-p10}{\caption{P10: Pan-Tumor reference and predicted cell centres.}}{\makebox[\linewidth][c]{\includegraphics[width=\linewidth,height=.92\textheight,keepaspectratio]{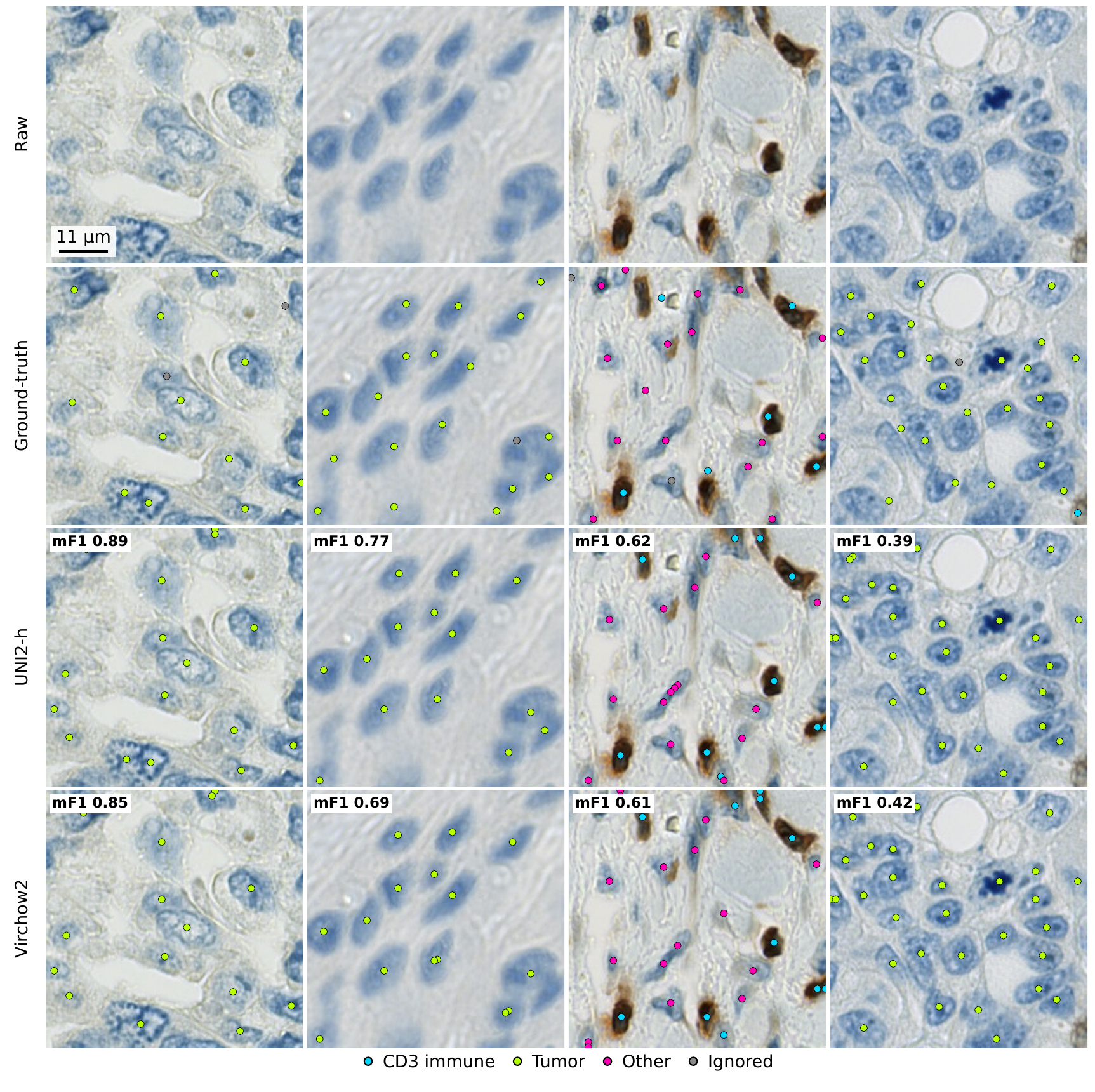}}}
\end{figure}
\clearpage
\begin{figure}[tbp]
\floatconts{fig:example-p11}{\caption{P11: Patherea reference and predicted nucleus centres.}}{\makebox[\linewidth][c]{\includegraphics[width=\linewidth,height=.92\textheight,keepaspectratio]{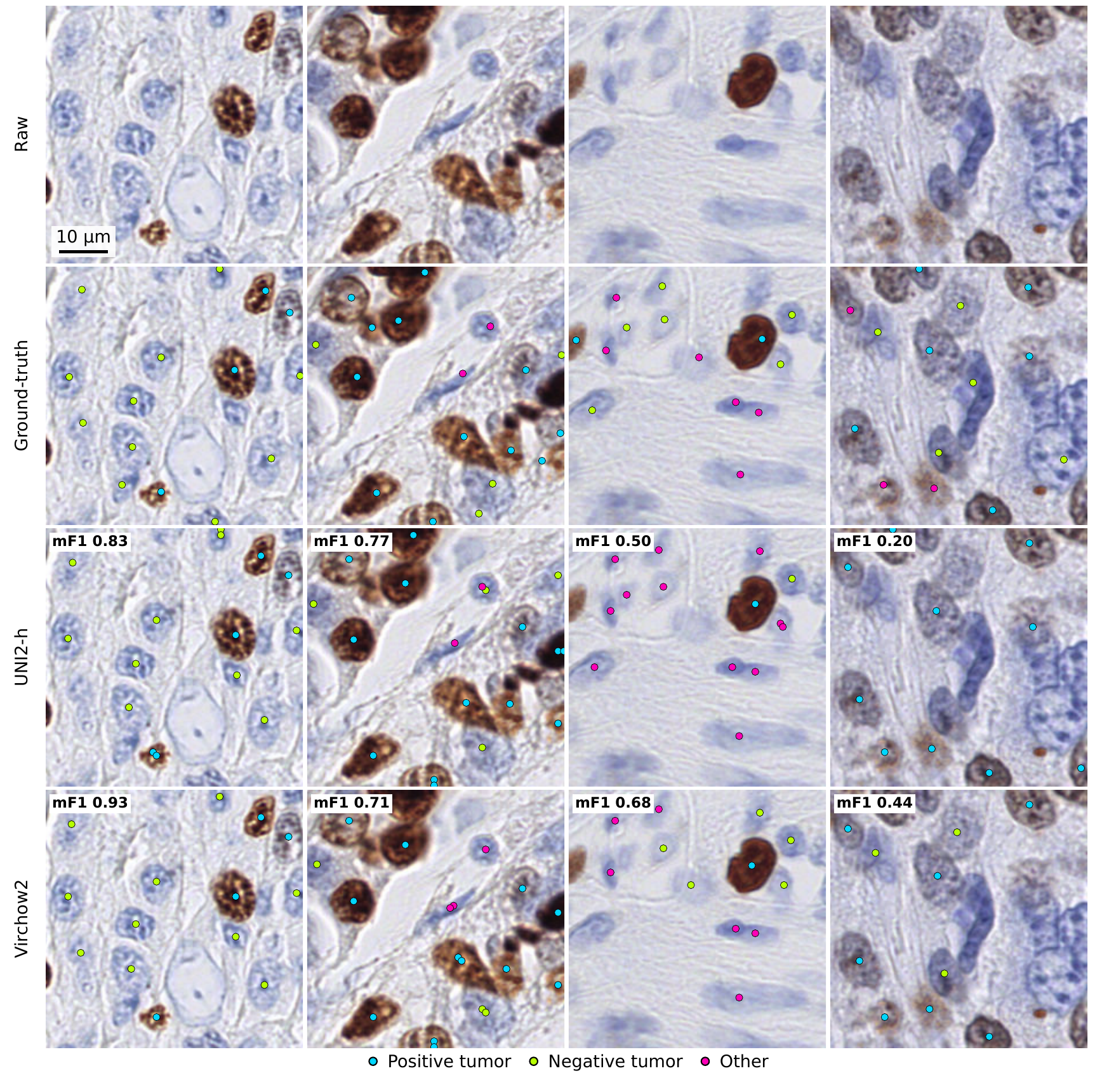}}}
\end{figure}

\end{document}